\ifdefined\eehaanonymous
\documentclass[a4paper,fleqn,doubleblind]{cas-dc}
\else
\documentclass[a4paper,fleqn]{cas-dc}
\fi

\usepackage{subcaption}
\usepackage{rotating}
\usepackage{tablefootnote}
\usepackage{makecell}
\usepackage{diagbox}
\usepackage{xcolor}
\usepackage{placeins}
\usepackage{lastpage}
\AtBeginDocument{}
\usepackage{tikz}
\usetikzlibrary{arrows.meta}

\definecolor{gBlue}{HTML}{0171BA}
\definecolor{gGreen}{HTML}{78B01C}
\definecolor{gYellow}{HTML}{F6AE2D}
\definecolor{gRed}{HTML}{F23535}
\definecolor{gPurple}{HTML}{A66497}
\definecolor{gGrey}{HTML}{769393}
\definecolor{gDarkGrey}{HTML}{2A2B2E}

\usepackage[numbers,sort&compress]{natbib}

\ifdefined\eehaanonymous\fi

\begin{document}
\let\WriteBookmarks\relax
\def\floatpagepagefraction{1}
\def\textpagefraction{.001}

\shorttitle{Impact of Variability on Neural Network Evaluation}

\title[mode = title]{The Impact of Performance Variability on Neural Network Evaluation and its Implications for Model Design}
{}
\shortauthors{Heredia-Aguado et al.}

\author[1]{Enrique Heredia-Aguado}[orcid=0009-0001-7717-1428]
\cormark[1]
\ead{e.heredia@umh.es}
\credit{Conceptualization, Data curation, Formal analysis, Investigation, Validation, Methodology, Software, Writing -- original draft, Writing -- review \& editing}

\author[2]{Alejandro Rujano}[orcid=0009-0000-7581-2378]
\ead{alerujano@eclipso.es}
\credit{Conceptualization, Data curation, Formal analysis, Investigation, Validation, Methodology, Software, Writing -- original draft, Writing -- review \& editing}

\author[1]{Mónica Ballesta}[orcid=0000-0002-8029-5085]
\ead{m.ballesta@umh.es}
\credit{Validation, Writing -- original draft, Writing -- review \& editing}

\author[1]{David Valiente}[orcid=0000-0002-2245-0542]
\ead{dvaliente@umh.es}
\credit{Conceptualization, Methodology, Supervision, Writing -- review \& editing}

\author[1]{Arturo Gil}[orcid=0000-0001-7811-8955]
\ead{arturo.gil@umh.es}
\credit{Conceptualization, Methodology, Supervision, Writing -- review \& editing, Funding acquisition, Project administration}

\cortext[1]{Corresponding author: e.heredia@umh.es}

\affiliation[1]{organization={Instituto de Investigación en Ingeniería de Elche (I3E), Universidad Miguel Hernández},
            addressline={Avda. de la Universidad s/n}, 
            city={Elche},
            postcode={03202}, 
            state={Alicante},
            country={Spain}}

\affiliation[2]{organization={Universidad Nacional de Educación a Distancia (UNED)},
            addressline={Bravo Murillo, 38}, 
            city={Madrid},
            postcode={28015}, 
            state={Madrid},
            country={Spain}}

\begin{abstract}[Abstract]
Randomness in neural network training, arising from initialization, data shuffling and stochastic optimization, leads to considerable variability in performance across runs. How often this variability leads to wrong decisions has seldom been measured. This study quantifies it for comparisons and design choices based on single runs. Drawing on measurement theory, it treats model evaluation as a process subject to uncertainty, where characterizing the distribution of outcomes is as important as point estimates.

More than 12,000 training runs are analyzed, in image classification (MNIST) and object detection with YOLOv8 (multispectral KAIST and LLVIP), with Monte Carlo and Bootstrap simulations, analyses of variance and reliability. Results show that: (1) sequential ablation studies based on single runs missed the best configuration in 33\% to 56\% of the simulations in both use cases, depending on the starting point; (2) the consistency of each seed across conditions is near zero, so sharing seeds hardly makes comparisons more precise; (3) overlapping performance distributions can lead to model misranking with probabilities of up to 31\% in the examples shown; and (4) when the same seeds are re-trained on different GPU architectures and software stacks, distribution-level statistics such as the 90th percentile are reproduced within 0.07 accuracy points, whereas single runs are not.

The 90th percentile of repeated runs is proposed as the reference for comparisons, with a reporting checklist: unlike the best result, it estimates a value that does not grow with the number of runs, and unlike the mean, it accounts for the spread.
{}
\end{abstract}

\begin{highlights}
\item Single-run sequential ablations missed the best configuration in up to 56\% of cases.
\item Using the same seed across conditions does not bring consistent performance results.
\item Single-run comparisons can misrank models with probabilities of up to 31\%.
\item On four GPU generations, the 90th percentile was reproduced; single runs were not.
\item We propose the 90th percentile as reference: it does not grow with the run count.
\end{highlights}


\maketitle

\tikzset{
  archblock/.style={draw=gDarkGrey, thick, rounded corners=2pt, minimum width=1.95cm,
                    minimum height=0.62cm, font=\scriptsize, align=center, inner sep=2pt},
  visblock/.style={archblock, fill=gBlue!30},
  thblock/.style={archblock, fill=gRed!25},
  fusblock/.style={archblock, fill=gGreen!35},
  inblock/.style={archblock, fill=gGrey!30, minimum width=0.92cm},
  auxblock/.style={archblock, fill=gGrey!30},
  ctrlblock/.style={archblock, fill=gYellow!45},
  storeblock/.style={archblock, dashed, fill=white},
  gateblock/.style={draw=gDarkGrey, thick, circle, fill=gYellow!45, inner sep=0.6pt,
                    font=\scriptsize, minimum size=0.42cm},
  archflow/.style={-{Stealth[length=2mm]}, thick, draw=gDarkGrey},
  ctrlflow/.style={archflow, dashed},
  archlbl/.style={font=\scriptsize, text=gDarkGrey, inner sep=1.5pt}
}

\section{Introduction}
\label{sec:introduction}
Evaluation of neural network performance is often treated as a straightforward process: train a model, measure its accuracy, and report the result. Reporting a single value without its uncertainty is known in research methodology as a point estimate, overlooking a fundamental aspect shared with many scientific disciplines: the act of measurement itself. It contrasts with an interval estimate, where the uncertainty in the estimate is reported along with the ``best guess'' \citep{baguley2012serious}. In measurement theory, a measurement result is considered incomplete without a statement of its uncertainty \citep{willink2013measurement, possolo2013five}, as the estimates vary from one sample to another \citep{krzywinski2013points}. Repeated measurements and the analysis of their variability are therefore a way to evaluate that uncertainty and to improve the dependability of the result. Experimental methodology states the same principle as the reliability of measures, which asks whether measuring a phenomenon twice gives the same outcome, and treats its lack as a threat to conclusion validity, that is, to whether an observed difference can be told apart from the variation of the measurement itself \citep[pp.~129--133]{wohlin2024experimentation}.

From this perspective, evaluating a neural network is itself a measurement process: the performance of a trained learning model is affected by random initialization, stochastic optimization, data shuffling, and even hardware or software differences. Thus, the performance metric obtained from one run is not a fixed property of the model, but rather a sample from a distribution of possible outcomes. This invites us to treat model evaluation not as the search for a single `true' value hidden behind measurement noise, but as the characterization of that distribution.

In practice, even when following the same experimental protocol, the behavior of a model can change from one execution to another, leading to different results. When attempting to replicate results from published articles by downloading and running public repositories, the outcomes can differ from those originally reported, even when following the exact same configuration. This discrepancy, often difficult to diagnose, is frequently related to the inherent variance in the training process and to uncontrolled factors such as library versions, hardware, operating system, data sampling, or subtle variations in the execution environment. These sources of variability have been documented in recent studies on reproducibility in machine learning \citep[e.g.,][]{semmelrock2025reproducibility}.

In addition, a number of studies do not report the information required to replicate the analysis, such as the code, the hyperparameter settings or the hardware specifications \citep{gundersen2018state}. Public benchmarks and collaborative platforms (e.g., Papers With Code, active until 2025) have helped the community compare results and improve transparency, but even these are subject to the same sources of variance. Explicitly reporting experimental variance would facilitate the identification and understanding of these differences, promoting greater transparency and reproducibility in research.

\begin{figure*}
\centering
\begin{subfigure}{0.48\textwidth}
  \centering
  \includegraphics[width=1\textwidth]{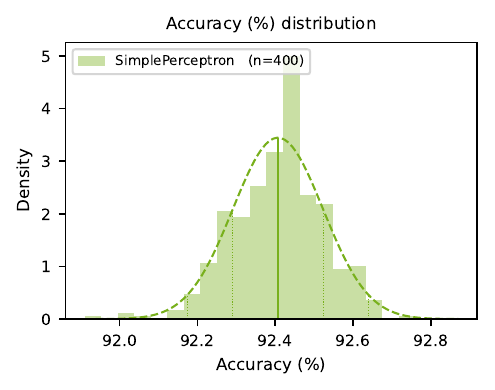}
  \subcaption{}
  \label{fig:introcuction:simpleperceptron-variance-accuracy}
\end{subfigure}
\begin{subfigure}{0.48\textwidth}
  \centering
  \includegraphics[width=1\textwidth]{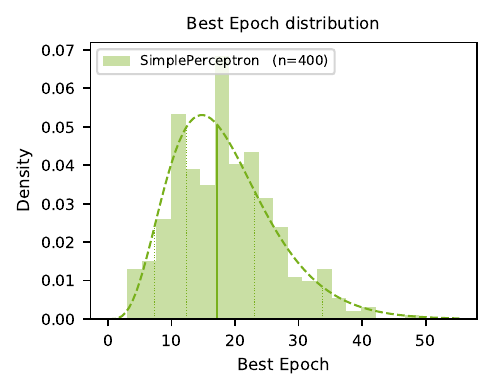}
  \subcaption{}
  \label{fig:introcuction:simpleperceptron-variance-traintime}
\end{subfigure}
\caption{Distribution of the results of 400 training runs of a Simple Perceptron model on the MNIST dataset, each with a different random seed.
\textbf{(a)} Histogram of the accuracy obtained in the 400 runs, along with its Gaussian distribution fit.
\textbf{(b)} Histogram of the epoch in which each run obtained its best result, along with its Gamma distribution fit.}
  \label{fig:introcuction:simpleperceptron-variance}
\end{figure*}

The variability in the results might be relevant even from the smallest models up to deep learning architectures. A small Simple Perceptron model \citep{rosenblatt1958perceptron} trained to classify handwritten characters from the MNIST dataset \citep{lecun1998mnist} can provide a wide range of results. Figure~\ref{fig:introcuction:simpleperceptron-variance-accuracy} shows the bell-shaped distribution of the accuracy values obtained in 400 training runs, all of them covering a range, or amplitude, of approximately 0.85 percentage points. An amplitude of 0.85 points in the accuracy distribution might seem negligible, but it can be a relevant difference in any ranking, potentially affecting the conclusions of a paper when comparing with other results. As an example, the review by \citet{app9153169} presents a collection of different models or approaches to solve the MNIST problem, all split into two groups, with or without data augmentation or preprocessing, with the restriction of reaching an error rate lower than 1\%. In particular, 44 results without data augmentation have error rates between 0.24\% and 0.95\% (a smaller amplitude than the variation of the Simple Perceptron training), and 31 results with data augmentation have error rates between 0.21\% and 0.9\%.

\begin{figure*}
\centering
\begin{subfigure}{0.48\textwidth}
\includegraphics[width=1\textwidth]{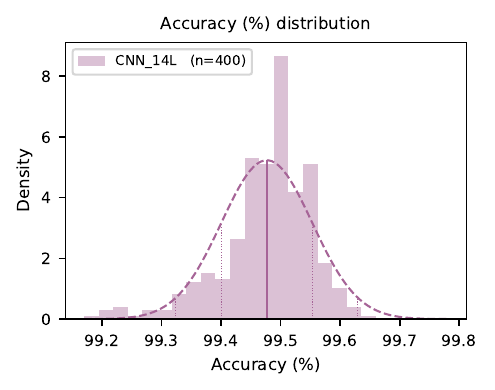}
\subcaption{}
\label{fig:introcuction:items_explained_model}
\end{subfigure}
\begin{subfigure}{0.48\textwidth}
\includegraphics[width=1\textwidth]{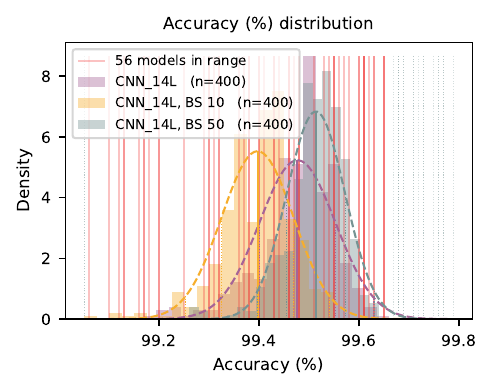}
\subcaption{}
\label{fig:introcuction:items_explained_ablation}
\end{subfigure}
\caption{Training results of the CNN\_14L convolutional model on the MNIST dataset, with 400 training runs per configuration.
\textbf{(a)} Histogram of the accuracy obtained in each run, along with its Gaussian distribution fit.
\textbf{(b)} Histograms of the same model with three batch size configurations, along with its Gaussian distributions fit, compared with the results of the review by \citet{app9153169}, depicted as vertical lines. Highlighted in red are the 56 models of the review whose results fall within the accuracy amplitude of these three configurations.
}
\label{fig:introduction:items_explained_both}
\end{figure*}

The same comparison can be made with a slightly larger model. Figure~\ref{fig:introcuction:items_explained_model} shows the accuracy of 400 training runs of the CNN\_14L model (described in Subsection~\ref{classification:models}), each with a different random seed. The range of these runs alone covers 48 of the 75 results collected in the review \citep{app9153169}. This number can increase just with small variations of the parametrization of the network. Figure~\ref{fig:introcuction:items_explained_ablation} depicts the histogram of accuracy values obtained with three different batch sizes of the same model. It can be observed that the results of these three configurations cover up to 56 of the models of the review (vertical red lines in the figure).

Training time is subject to the same variability, as can be seen in Figure~\ref{fig:introcuction:simpleperceptron-variance-traintime}, which represents the histogram of the epoch in which each run of the Simple Perceptron reached its best result. The total training time, which includes the early-stopping patience, varies by a factor of more than four between the fastest and the slowest run. This variability is not just a technical curiosity, as it can have practical implications for model selection, deployment and reproducibility.

\begin{figure*}
\centering
\begin{subfigure}{0.48\textwidth}
  \centering
  \includegraphics[width=1\textwidth]{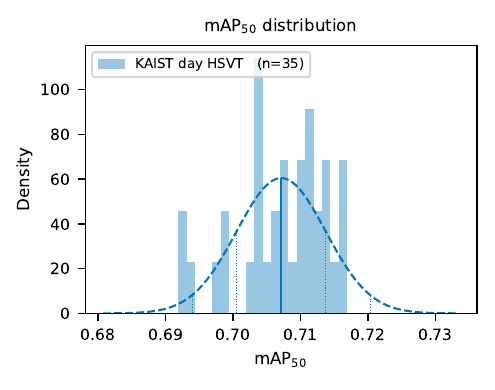}
  \subcaption{}
  \label{fig:introcuction:yolo-variance-map50}
\end{subfigure}
\begin{subfigure}{0.48\textwidth}
  \centering
  \includegraphics[width=1\textwidth]{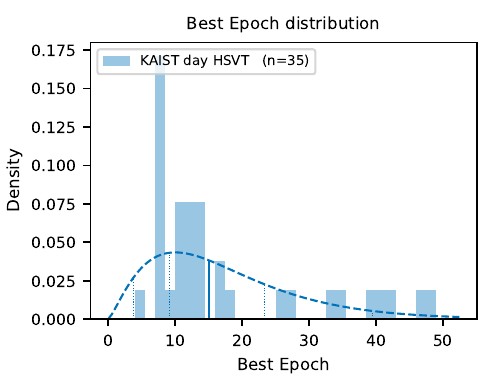}
  \subcaption{}
  \label{fig:introcuction:yolo-variance-traintime}
\end{subfigure}
\caption{Distribution of the results of 35 training runs of a YOLOv8 model~\citep{jocher2023yolov8} on the daylight images of the KAIST multispectral dataset, fused into three-channel images with the HSVT method~\citep{heredia2025staticfusion}. Each run uses a different random seed.
\textbf{(a)} Histogram of the mAP\textsubscript{50} obtained in the 35 runs, along with its Gaussian distribution fit.
\textbf{(b)} Histogram of the epoch in which each run obtained its best result, along with its Gamma distribution fit.}
  \label{fig:introcuction:yolo-variance}
\end{figure*}

These are small models, but this phenomenon can also be observed in larger models such as YOLOv8. Figure~\ref{fig:introcuction:yolo-variance-map50} shows an analogous histogram of the mean average precision at an intersection over union threshold of 0.5 (mAP\textsubscript{50}, Subsection~\ref{detection:performance_metrics}) for a detection use case with multispectral images, over 35 training runs. Figure~\ref{fig:introcuction:yolo-variance-traintime} depicts a similar variation in training time in terms of epochs. As can be observed, this situation also applies to state-of-the-art problems.

In the physical sciences, repeated observations of a quantity serve to average out the measurement error around its true value. A distribution of results like these is usually described in a similar way, by its mean and standard deviation, which in scientific reporting are crucial for assessing robustness, whereas in competitive benchmarks the best result is often the one highlighted. In model evaluation, however, the variability of the results is also part of what is characterized. When the goal is to maximize performance, the upper part of the distribution may be more informative than the mean, as its upper tail defines the best result we can realistically obtain and its spread determines how consistently we can reach it. While repeated measurements increase reliability, the selection of the best outcome can be justified when the process allows for multiple attempts and the application rewards peak performance.

Training several times and reporting the best result is a practice found even in introductory texts (for instance, several of the results in \citet{nielsen2015} are the best of three runs). However, this approach alone does not address the implications of variance or provide guidance on how to interpret or utilize the distribution of results. By explicitly modeling variance, it is possible to estimate how high the results can reach (for instance, from the upper percentiles of the runs or from a distribution fitted to them) and make more informed decisions about the number of repetitions required.

Modeling the variance also matters for the fairness of comparisons between research groups. A group with more computational resources can afford more runs, and the best of many runs tends to be higher than the best of a few, even for the same model. A statistic of the distribution of the runs, which does not grow with their number, compares the models rather than the number of runs that each group could afford, and additional runs only make its estimate more precise.

This article explores these ideas through empirical examples in two use cases, selected to combine experimental control and practical relevance: image classification on MNIST, with lightweight models that allow a large number of runs per condition, and multispectral pedestrian detection with YOLOv8 on the KAIST \citep{hwang2015multispectral} and LLVIP \citep{jia2021llvip} datasets, where each run is much more costly. The analyses combine Monte Carlo and Bootstrap resampling \citep{beasley2012bootstrapping, kulesa2015sampling}, analyses of variance and reliability analyses, such as Spearman's correlation and the intraclass correlation coefficient (ICC) \citep{liljequist2019intraclass, koo2016guideline}. These tools are well established in experimental sciences and have also been adapted to experimentation in software engineering \citep{wohlin2024experimentation}. Some of them have already been applied to compare machine learning algorithms \citep[e.g.,][]{colas2018many}. Here they are applied in their standard form. An established method that already fits the problem is preferable to a new one, as it makes the analyses easier to reproduce. The examples can be repeated and extended with the released code and data.

That results vary between runs is well known (Section~\ref{sec:related_work}), but single runs are still often used to compare and design models, and the cost of doing so has seldom been measured. What this study adds is that measurement: how often the decisions taken when neural networks are trained, compared and designed turn out to be wrong because of the variability between runs. This matters in any comparison, but it is particularly relevant in sequential ablation studies, where each choice conditions the following ones. The study also establishes what another group can expect to reproduce in the cases studied. Its main contributions are the following:

\begin{itemize}
    \item The first estimate, to the best of our knowledge, of the probability that a sequential ablation study, with one run per configuration, misses the best configuration, obtained in image classification and in object detection, together with an analysis of the role of the seed variance and of the interactions between hyperparameters in these errors.
    \item A measurement of the consistency of the seeds across the conditions of an ablation, which shows that comparing conditions trained with the same seeds brings little benefit in the case studied.
    \item A replication across machines, in which six of the MNIST conditions are re-trained with a common seed pool on four GPU architectures and three software stacks, which separates what is reproduced, the statistics of the distribution, from what is not: single runs do not transfer, and the order between seeds is largely lost.
    \item A reference statistic for comparisons, the 90th percentile of repeated runs, together with a short reporting checklist. Unlike the best result, the 90th percentile estimates a value that does not grow with the number of runs, and unlike the mean, it takes into account the spread of the results. It is compared with these alternatives on the runs of this study, and it was reproduced across the four GPU architectures.
\end{itemize}

These contributions are supported by a reproducible workflow to characterize the distribution of training outcomes, to estimate how often an observed advantage holds with new runs, and to decide how many runs to perform. The resulting suggestions can help to reduce some threats to conclusion validity. As the standard error of the mean decreases rapidly with the first runs, they can also be followed when each training run is costly.

The remainder of this paper is structured as follows. Section~\ref{sec:related_work} reviews the related work. Section~\ref{sec:Methodology} describes the datasets, models and statistical tools used in the analysis. Section~\ref{sec:results} presents the problems that uncontrolled variance can cause in neural network training and evaluation. Subsection~\ref{subsec:informed_training} presents variance-aware decisions that can guide the training process, Subsection~\ref{subsec:replication_comparison} addresses model comparison when the distributions overlap, Subsection~\ref{subsec:ablation_tests} discusses ablation tests and the problems that variance and parameter interactions can cause in the design process, and Subsection~\ref{subsec:cross_machine} examines which of these results transfer across machines. Section~\ref{sec:suggestions} turns these results into three practical suggestions: a statistic for standardizing comparisons (Subsection~\ref{subsec:standardizing_comparisons}), a way to decide the number of runs and to strengthen the conclusions (Subsection~\ref{subsec:strengthening_conclusions}), and a reporting checklist (Subsection~\ref{subsec:reporting_checklist}). Section~\ref{sec:discussion} discusses the implications of these issues and directions for future research, and Section~\ref{sec:conclusion} summarizes the conclusions and the limitations of the study.

\FloatBarrier

\section{Related work}
\label{sec:related_work}
The variability between training runs has been documented in several areas of machine learning. In sequence tagging, \citet{reimers2017reporting} showed that the random seed alone can lead to statistically significant differences between runs of the same system, and proposed to compare distributions of scores instead of single values. Similar problems have been described in deep reinforcement learning \citep{henderson2018deep}. In computer vision, \citet{picard2021seed} trained with up to $10^4$ seeds and found that, even when the variance is not very large, it is easy to find a seed that performs much better or much worse than the average. \citet{bouthillier2021accounting} modeled the whole benchmarking process and showed that data sampling, initialization and the choice of hyperparameters all have a marked impact on the results. More recently, \citet{coakley2026measuring} trained each of their configurations with 100 seeds in image classification and time series forecasting, and found that the distributions are often not Gaussian and that the mean alone is not enough to select a model.

Several tools have been proposed to compare models under this variability. \citet{colas2018many} analyzed the number of seeds needed to detect a difference in reinforcement learning, and \citet{bouthillier2021accounting} recommended the probability that one algorithm outperforms another as a criterion. \citet{agarwal2021deep} proposed interval estimates and performance profiles, from which any percentile of the scores can be read. As the best result depends on the number of attempts, \citet{dodge2019show} reported the expected performance of the best model found as a function of the computation budget. \citet{hagmann2023inferential} used linear mixed effects models to separate the sources of variance of an evaluation and to obtain a reliability coefficient. The use of quantiles has also been explored. \citet{lehmann2026beyond} studied the estimation of the quantiles of a performance metric and their confidence intervals with 10 to 25 runs, and \citet{turan2026generalization} recommended quantiles to compare classifiers trained with different samples of the data, as the three best models often changed with the statistic used. This study shares the view of evaluation as a measurement, and looks for a statistic that can be listed as a single value in a table of results and does not depend on the number of runs.

The effect of the seed on design decisions has been studied mainly in automated searches. In neural architecture search, \citet{dushatskiy2022heed} observed that the best architecture for one seed is not the best one for another, and that averaging several runs leads to better architectures. In reinforcement learning, \citet{eimer2023hyperparameters} found that hyperparameters tuned on a few seeds can perform considerably worse on new ones. \citet{rodriguez2026training} varied the seed across the hyperparameter configurations of several recommender systems, and found that the selection is less stable when the configurations have similar results. Ablation studies, where the decisions are often taken one after another, have received less attention. To the best of our knowledge, the probability that such a sequence of decisions misses the best configuration has not been estimated before from repeated training runs. A related question is whether a good seed is also good in other conditions. \citet{dodge2020fine} found weight initializations that performed well across several language tasks, and \citet{bouthillier2021accounting} recommended sharing the seeds between the algorithms compared. However, \citet{chen2026contour} compared several YOLO detectors with and without an attention module, and found almost no correlation between the runs that share a seed in most of them. The benefit of sharing the seeds depends on this consistency, which is measured here across the nine conditions of an ablation study.

Finally, the hardware and the software also introduce variability. \citet{pham2020problems} measured the variance due to the deep learning libraries among identical training runs on the same machine. \citet{zhuang2022randomness} extended the analysis to several types of accelerators, and found that the overall accuracy was hardly affected, whereas the accuracy of individual classes was more sensitive. \citet{coakley2022examining} ran three deterministic examples in 13 hardware and four software environments, and found differences of more than 6\% in accuracy due to the environment alone. In addition, two models trained on different types of GPU with the same seed and data order can learn different weights \citep{srivastava2024optimistic}. This study complements these works by examining what can be reproduced on another machine: the result of a given seed, the order between seeds, or the statistics of the distribution of the runs.

\section{Methodology}
\label{sec:Methodology}
To better illustrate the different contexts in which a variance analysis may be beneficial, two distinct use cases were considered. The first one, based on the MNIST dataset, represents a simpler problem involving small images and lightweight models that can be trained much faster. This allows a large number of training runs per condition and a statistically robust analysis of the various observed effects in a smaller and controlled \textit{playground}. Subsequently, the same methodology is applied to a more complex use case focused on object detection, with the KAIST and LLVIP multispectral datasets, to check whether the same conclusions hold in a realistic scenario, with greater computational demands, where conducting hundreds of training runs is not practically feasible.

\subsection{Laboratory use case: classification}
\label{use_case:classification}

\subsubsection{Dataset: MNIST}
\label{classification:MNIST}

\begin{figure*}
\centering
\begin{subfigure}{0.09\textwidth}\includegraphics[width=\linewidth]{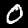}\end{subfigure}
\begin{subfigure}{0.09\textwidth}\includegraphics[width=\linewidth]{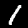}\end{subfigure}
\begin{subfigure}{0.09\textwidth}\includegraphics[width=\linewidth]{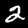}\end{subfigure}
\begin{subfigure}{0.09\textwidth}\includegraphics[width=\linewidth]{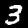}\end{subfigure}
\begin{subfigure}{0.09\textwidth}\includegraphics[width=\linewidth]{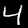}\end{subfigure}
\begin{subfigure}{0.09\textwidth}\includegraphics[width=\linewidth]{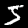}\end{subfigure}
\begin{subfigure}{0.09\textwidth}\includegraphics[width=\linewidth]{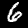}\end{subfigure}
\begin{subfigure}{0.09\textwidth}\includegraphics[width=\linewidth]{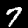}\end{subfigure}
\begin{subfigure}{0.09\textwidth}\includegraphics[width=\linewidth]{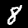}\end{subfigure}
\begin{subfigure}{0.09\textwidth}\includegraphics[width=\linewidth]{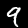}\end{subfigure}
\caption{Different samples from the MNIST dataset.}
\label{fig:methodology:mnist_samples}
\end{figure*}

The MNIST database is a classic dataset that includes a large set of images with labeled handwritten digits. It is a well-documented dataset that has been widely used and tested across numerous use cases and models, with many publications and processing methodologies based on it \citep{app9153169}. Some examples of the images contained in the dataset are depicted in Figure~\ref{fig:methodology:mnist_samples}.

The dataset includes a training set of 60,000 examples and a test set of 10,000 examples, all of them small images of 28~$\times$~28 pixels. In the tests that are presented in this research, the dataset has been used as provided, without any data augmentation. MNIST is distributed with training and test sets only, and both are used here as provided. The test set monitors the training, and each run is reported at its best epoch on that set (early stopping), with the same rule for all conditions. Appendix~\ref{sec:Appendix:sensitivity} gives the results at two other readouts, the last epoch of each run and the eleventh epoch, which all of them reach.

\subsubsection{Models}
\label{classification:models}

Apart from the Simple Perceptron and two fully connected networks (the Hidden Layer Perceptron and DNN\_6L), a set of lightweight convolutional models was employed to illustrate the methodology. All CNN models combine convolutional layers with Batch Normalization, ReLU activations and MaxPooling, except BatchNormMaxoutNetInNet, which uses maxout units and average pooling. The models presented here are representative rather than exact reproductions of prior work: CNN\_3L, CNN\_4L and CNN\_5L are inspired by the C1–C3 architectures in \citet{An2020AnEO}, and CNN\_14L follows the design principles in \citep{hasanpour2016lets}. Implementations are available in the released code of the project \citep{heredia2026code_mnist}. All models are trained with the Adam optimizer, a learning rate of 0.001 and a batch size of 64 images, except where stated otherwise, for at most 500 epochs with early stopping. Information about the different models can be checked in Table~\ref{tab:model_characteristics}, and the relation between the size of the models and the amplitude of their results is examined in Appendix~\ref{sec:Appendix:amplitude_deps}. More information about these models, and some extra, along with detailed architectural diagrams, can be checked in the MLV Tools viewer \citep{heredia2026mlv_tools}, which also reproduces the comparisons and simulations of this study.

\begin{table*}
\centering
\caption{Model summary and implementation details. Layers gives the number of convolutional and linear layers; memory is the size of the parameters in 32-bit floating point.}
{\footnotesize
\setlength{\tabcolsep}{4pt}
\begin{tabular}{lccc>{\raggedright\arraybackslash}p{0.27\textwidth}}
\hline
Model & \makecell{Layers\\(conv. / linear)} & Parameters & Memory & Notes \\
\hline
\hline
Simple Perceptron (SimplePerceptron) & 0 / 1 & 7.85k & < 0.1 MiB & Baseline \citep{rosenblatt1958perceptron} \\
Hidden Layer Perceptron (HiddenLayerPerceptron) & 0 / 2 & 636.0k & 2.4 MiB & One hidden layer of 800 units \\
DNN\_6L & 0 / 6 & 11.97M & 45.7 MiB & Six fully connected layers \\
CNN\_3L & 2 / 1 & 239.0k & 0.9 MiB & Inspired by C1 \citep{An2020AnEO} \\
CNN\_4L & 2 / 2 & 528.3k & 2.0 MiB & Inspired by C2 \citep{An2020AnEO} \\
CNN\_5L & 4 / 1 & 534.3k & 2.0 MiB & Inspired by C3 \citep{An2020AnEO} \\
CNN\_14L & 13 / 1 & 5.50M & 21.0 MiB & Inspired by \citep{hasanpour2016lets} \\
BatchNormMaxoutNetInNet & 15 / 0 & 425.2k & 1.6 MiB & Approximation of \citet{chang2015batchnormalized}, with dropout \\
\hline
\end{tabular}
}
\label{tab:model_characteristics}
\end{table*}

All models were selected according to their implementation simplicity, retaining those that facilitate the study and illustration of the different scenarios presented in this manuscript.
Furthermore, only repeatable mechanisms were incorporated, omitting those that could introduce additional variance (such as dropout), with the exception of BatchNormMaxoutNetInNet, which keeps the dropout of its reference design. This design decision was intentional for a tighter experimental control: by disabling stochastic regularization mechanisms, the observed variance stems from the random seed. The seed is varied across repetitions and sets the initialization of the weights and the order of the training data (only the initialization in the ablation runs, where the data order is fixed). When executed with the same random seed and environment, each model is expected to produce identical results: a repetition check on five of the models, on the workstation of the main runs (Subsection~\ref{subsec:Methodology:implementation}), gave bit-identical results (Appendix~\ref{sec:Appendix:cross_machine}).

Besides the random seed and the hyperparameters, factors such as differences between GPUs, library versions, or numerical precision may also influence the observed variance. Subsection~\ref{subsec:cross_machine} examines this question.

\subsubsection{Performance metrics}
\label{classification:performance_metrics}
For this classification use case, accuracy is used as the main evaluation metric due to its simplicity and interpretability. Since the error rate equals one minus the accuracy, both metrics convey the same overall trend. Moreover, the review by \citet{app9153169}, used here as a comparison baseline, reports several results in terms of test error rate. In addition, as noted in \citet{10.1007/978-3-031-35314-7_2}, accuracy, precision, recall, and F1-score are among the most widely used evaluation metrics, although they present limitations when considered in isolation. This work, however, does not aim to characterize the behavior of each model in detail, but the variation of its results, and accuracy is retained as an illustrative and easily interpretable metric that already allows this variation, and its impact on the study conclusions, to be effectively analyzed.

\subsection{Real-world use case: detection}
\label{use_case:detection}
\subsubsection{Datasets: KAIST and LLVIP}
\label{detection:KAIST_LLVIP}

The KAIST dataset \citep{hwang2015multispectral} comprises paired thermal (long-wave infrared) and visible images.
Specifically, the Multispectral Pedestrian Dataset contains approximately 95,000 color–thermal pairs (640~$\times$~512 pixels, 20~Hz) captured from a moving vehicle in day and night conditions. All image pairs are annotated with four labels: \textit{person} for an individual pedestrian, \textit{people} for a group whose individuals cannot be told apart, \textit{cyclist} for a person riding a two-wheeled vehicle, and \textit{person?} for a human-shaped object that cannot be clearly identified as a pedestrian, which is ignored in the evaluation of \citet{hwang2015multispectral}. They amount to 103,128 dense annotations and 1182 unique pedestrian instances suitable for detection tasks. However, the image pairs are not matched pixel to pixel because of the desynchronization of both cameras. The experiments of this study use the 80/20 train/test split of \citet{heredia2025staticfusion} and the border treatment proposed in the same study, which crops the image regions where the misalignment is most noticeable and fills the margins with a mosaic of the remaining image. The optical-flow alignment correction of that study is not applied.

The LLVIP dataset \citep{jia2021llvip} is another multispectral dataset of color-thermal image pairs with pedestrians manually labeled, captured with a static pair of cameras in 26 different locations between 6 and 10~p.m., most of them in very dark scenes. Its updated version includes 15,488 image pairs \citep{jia2023llvip}, released at 1280~$\times$~1024 pixels with an official split of 12,025 training and 3463 test pairs. With static cameras, a time offset between both modalities would only displace the moving pedestrians and not the whole scene, so LLVIP is much less exposed than KAIST to this problem, and a visual inspection of its pairs shows no noticeable misalignment. This dataset complements KAIST by providing a different set of challenges, such as low-light conditions and static camera perspectives. Including LLVIP extends the detection use case to a second real-world multispectral dataset, which helps to check how far the conclusions generalize beyond a single dataset, that is, their external validity \citep[pp.~129--130]{wohlin2024experimentation}.

\subsubsection{Models}
\label{detection:models}

To exploit existing three-channel detectors, such as YOLOv8~\citep{jocher2023yolov8}, used in both the KAIST and LLVIP experiments, we apply static early fusion methods that compress the four input channels (R,G,B,T) into a three-channel image. Following the implementations described in \citet{heredia2025staticfusion}, three fusion methods are used. HSVT combines the thermal channel with the brightness of the visible image in HSV encoding. VTHS and VT keep the visible brightness and the thermal channel, and use the third channel for the compressed hue and saturation (VTHS) or for the average of the visible brightness and the thermal channel (VT). These fixed, dataset-agnostic transformations differ in how much color information they keep (HSVT keeps hue and saturation, VTHS compresses them into one channel and VT discards them), and all of them remain compatible with off-the-shelf YOLO inputs.

HSVT and VTHS are applied to the daylight images of KAIST, and VT and VTHS to LLVIP. On LLVIP, each fusion method is also combined with an optional contrast limited adaptive histogram equalization (CLAHE) \citep{zuiderveld1994clahe} of the visible image, of the thermal image or of both (combined equalization), which gives eight conditions. Each condition is then evaluated with multiple independent training runs so we can characterize performance variability and compare robustness across fusion strategies. All runs share the same configuration: the medium-size variant of YOLOv8 with a three-channel input (\texttt{yoloCh3m} in the fork), trained from scratch (without pretrained weights), with SGD, an initial learning rate of 0.01, a batch size of 16, 640-pixel images, at most 500 epochs with a patience of 10, and the deterministic mode of the trainer. The training images are cached in memory, and with this cache a run is not exactly repeatable even in this mode: the order in which the cached images are loaded changes the images drawn for the mosaic augmentation. Each run uses a different random seed, which sets the initial weights and the random draws of the data loader and the augmentation. KAIST and LLVIP are also released with training and test sets only. For comparability, a common practice in visible--thermal detection is followed, in which the test set also acts as the validation set of the training. The authors of LLVIP validate their YOLOv5 baseline on it~\citep{llvip2023repository}, and other detectors evaluated on KAIST do the same~\citep{bao2023dualyolo, tian2024ivyolo}. In all conditions, the per-epoch validation that drives early stopping and the choice of the reported weights is thus computed on the test split, and the weights kept are those of the epoch with the highest weighted combination of mAP\textsubscript{50} (0.1) and mAP\textsubscript{50-95} (0.9).

\subsubsection{Performance metrics}
\label{detection:performance_metrics}

Different metrics can be used to evaluate deep learning models depending on the specific use case, and LAMR (Log Average Miss Rate) is commonly adopted in pedestrian detection benchmarks \citep{braun2019eurocity, hwang2015multispectral}, whereas the mean average precision is the usual metric of general object detection benchmarks such as COCO \citep{lin2014microsoft}. This study follows \citet{heredia2025staticfusion}, who used the mean average precision at an intersection over union (IoU) threshold of 0.5 (mAP\textsubscript{50}) and its average over IoU thresholds from 0.5 to 0.95 (mAP\textsubscript{50-95}) as general indicators to compare models and datasets, together with precision and recall.

In this study, we mainly report mAP\textsubscript{50} and mAP\textsubscript{50-95} (precision and recall are also included in the analysis of variance and in the reporting example of Subsection~\ref{subsec:reporting_checklist}), as they are sufficient to illustrate the variations in performance and their impact on the derived conclusions. Nevertheless, a more comprehensive evaluation would likely require additional metrics, since these are primarily designed for benchmarking and comparison purposes and may not fully capture all aspects of performance in a specific application context. For instance, a search and rescue application may favor operating points with a very high recall, even at the cost of reviewing more false positives.

\subsection{Data generation}
\label{sec:Methodology:data_generation}

For each model and hyperparameter combination we executed multiple independent training runs to characterize the empirical distribution of the results. For MNIST, each of the eight models of Table~\ref{tab:model_characteristics} was trained 400 times, with different random seeds, under the same training protocol (the code versions of these runs are given in Subsection~\ref{subsec:Methodology:implementation}).

To study the effect of the batch size, CNN\_14L was also trained 400 times with each of four other batch sizes (10, 25, 50 and 80). For the ablation study, CNN\_14L was trained with all the combinations of three batch sizes (10, 40 and 70) and three learning rates (0.001, 0.005 and 0.01), at most 100 epochs and with a fixed data order. The nine combinations share the seed of each repetition, and 300 of the 310 repetitions are complete for all nine (2780 runs in total). This design allows studying the interactions between parameters and how the seed variance and these interactions can affect the conclusions and the design process. The rest of the network and the training setup are kept unchanged to maximize the experimental control, as changes in the architecture, the dataset or other hyperparameters could add further interactions and hinder the isolation of the variables studied.

For YOLOv8, there are two conditions on KAIST and eight on LLVIP (Subsection~\ref{detection:models}), and each condition has between 19 and 39 runs. Only runs that finished their training with a final evaluation are used, each with a different seed within its condition, as runs with the same seed start from the same weights and would not be independent samples, an assumption of the statistical tests \citep[p.~131]{wohlin2024experimentation}. With 400 runs per model, the MNIST experiments can resolve differences of about 0.2 standard deviations between runs in a two-sample comparison at the 5\% level with a power of 80\% (Subsection~\ref{subsec:strengthening_conclusions}), whereas the YOLOv8 conditions resolve differences of about 0.6 to 0.9 standard deviations.

\subsection{Simulations based on Monte Carlo and Bootstrap resampling}
\label{sec:Methodology:resampling}

Two complementary approaches were used to estimate probabilities and sampling uncertainty.
\begin{itemize}
    \item Monte Carlo (parametric): we approximate the empirical distribution of accuracies with a Gaussian distribution (Subsection~\ref{subsec:Methodology:data_precheck}), using the empirical mean (\ensuremath{\hat{\mu}}) and standard deviation (\ensuremath{\hat{\sigma}}). Synthetic replicates are then drawn from the fitted \ensuremath{\mathcal{N}(\hat{\mu},\hat{\sigma})} to simulate repeated training outcomes under identical conditions. For a pairwise comparison between two conditions A and B, the Monte Carlo estimate of \ensuremath{P(A > B)} is computed as the fraction of synthetic draws where the sampled accuracy for A exceeds that for B. We use \ensuremath{4 \times 10^4} samples based on an empirical convergence analysis (see Appendix~\ref{sec:Appendix:bmc_repetitions}), which shows that with this value the estimation error of the mean and the standard deviation is negligible, at a small computational cost.
    \item Bootstrap (non-parametric): for each condition, we resample with replacement from the observed accuracies, without assuming a known distribution, to generate bootstrap replicates of the same sample size and compute the statistic of interest (e.g., mean, percentile, or pairwise win indicator). Comparisons are strict, so a tie is neither a win nor a change of order. This procedure is repeated \ensuremath{4 \times 10^4} times to obtain an empirical distribution of the statistic. The convergence study in Appendix~\ref{sec:Appendix:bmc_repetitions} shows the same negligible error for the bootstrap estimates of the mean and the standard deviation, without practical computational overhead.
\end{itemize}

Both are easy to interpret. Monte Carlo is efficient, while Bootstrap is robust to deviations from the parametric assumption. Both are reported, and both can be reproduced exactly with the repository scripts.

\subsection{Statistical analyses}

All statistical analyses described here were carried out in R version 4.5.2.

\subsubsection{Analyses of variance}
An analysis of variance (ANOVA) splits the variability of an outcome into the parts explained by each factor, by their interactions and by the residual, and tests whether each of these parts is larger than chance alone would produce.
For the YOLOv8 runs on LLVIP, the effect of the fusion method (VT or VTHS), the visible (RGB) channel equalization (none or CLAHE) and the thermal channel equalization (none or CLAHE) was analyzed with a three-way between-subjects ANOVA, as each run has its own seed. The ANOVA model was fitted with type 3 sums of squares.

In the MNIST dataset, the effect of using different seeds, learning rates and batch sizes was analyzed with a two-way
repeated-measures ANOVA. This choice was due to the fact that the same seed was tested against different hyperparameterization combinations, hence the repeated measures. The random seed is included as a blocking variable, but its interactions with the hyperparameters are not modeled. The rationale is that the seed is treated as a nuisance variable: its purpose is to account for baseline variability due to the seed and to identify each model used. The focus thus remains on the effects and interactions of batch size and learning rate, while the seed simply absorbs random variation related to the estimates for the factors of interest. A repeated-measures ANOVA relies on the sphericity assumption, which is checked in Subsection~\ref{subsec:Methodology:data_precheck}. The ANOVA model was fitted with type 3 sums of squares.

To estimate the effect size that each variable has on the performance metric of the models, the $\eta^2$ statistic was calculated. For the LLVIP runs, the partial $\eta^2$ ($\eta^2_p$) is reported. The $\eta^2_p$ of each predictor variable (i.e., hyperparameters and their interaction) relates the variance of the outcome variable (i.e., the performance metric) that the predictor explains to the sum of that variance and the residual one, $\eta^2_p = SS_{\text{effect}}/(SS_{\text{effect}} + SS_{\text{error}})$, where $SS$ denotes a sum of squares \citep[p.~918]{pierce2004cautionary}. The variance explained by the other predictors is thus left out of each value (Appendix~\ref{sec:Appendix:effect_sizes}). For the MNIST runs, the generalized $\eta^2$ ($\eta^2_G$) is reported instead, as its interpretation is more intuitive in a repeated-measures design: the variance between seeds is kept in the denominator, so the values are comparable to those of a design without repeated measures \citep{olejnik2003generalized, bakeman2005recommended}. For more information about ANOVA techniques, a good reference is \citet{baguley2012serious}.

\subsubsection{Reliability analyses}

Spearman's correlation coefficients, as well as the intraclass correlation coefficient (ICC), were estimated to assess the agreement of the seeds across the combinations of batch size and learning rate.
The former is a measure of the degree to which a high or low accuracy on one condition (say, a batch size of 10 combined with a learning rate of 0.001) tends to go with a high or low accuracy on another (say, a batch size of 10 combined with a learning rate of 0.005). The latter is a measure of the consistency between results and a widely used reliability index in test-retest and inter-rater analyses \citep{koo2016guideline}. Several formulas for calculating an ICC exist, and the one used in the current study is the following:

\begin{equation}
ICC = \frac{MS_b-MS_e}{MS_b+(k-1)\cdot MS_e}
\end{equation}

also known as ICC(3,1) \citep{koo2016guideline}, where $MS_b$ is the mean square between seeds and $MS_e$ is the residual mean square of the repeated-measures ANOVA. Additionally, $k$ refers to the number of conditions. This intraclass correlation coefficient shows the consistency of results among the different combinations of learning rates and batch sizes \citep[see][for a discussion]{liljequist2019intraclass}. Conceptually the ICC is a proportion of variance and cannot be negative, although mathematically its estimator and the limits of its interval can fall slightly below zero. Such values are rounded to zero and marked with an asterisk ($0.000^{*}$).

For the ICC(3,1) to be calculated, a repeated-measures design is required. Thus, it was only calculated for the MNIST ablation, where the same seeds are shared by all the combinations; in the YOLOv8 runs each run has its own seed.

\subsection{Data pre-check}
\label{subsec:Methodology:data_precheck}

A repeated-measures ANOVA model makes two main assumptions: (1) the response variable follows a Gaussian distribution and (2) the variances of the differences between the levels of each within-subject factor are equal or, in the more general form that also covers the interaction, the normalized orthogonal contrasts have equal variances and are uncorrelated. This is called the sphericity assumption \citep{lane2016sphericity}. The Monte Carlo simulations also assume a normal distribution of the results, and violated assumptions of the statistical tests can lead to wrong conclusions, a threat to conclusion validity \citep[p.~131]{wohlin2024experimentation}. Apart from a qualitative inspection based on the resulting histograms, a quantitative analysis can be performed in two different ways:

\begin{itemize}
    \item A Gaussian distribution is symmetrical and has an excess kurtosis of zero.
    \item A Shapiro--Wilk test, which can reject the normality assumption of the data.
\end{itemize}

The Shapiro--Wilk test rejects normality for the eight models of the main runs, for three of them only because of the ties of the discrete accuracy (Table~\ref{tab:accuracy_normality_test}). With 400 runs per model, the test has so much power that it rejects nearly any deviation regardless of its practical impact, so it is not used to decide whether the normal approximation can be kept. The deviations are mainly a lower tail, with negative skewness in six of the eight models. Up to the 90th percentile, the fitted normal distribution follows the data: its 90th percentile differs from the empirical one by at most 0.02 accuracy points, less than a fifth of the standard deviation between runs, and the fraction of runs above it is close to the expected 10\% (Appendix~\ref{sec:Appendix:data_precheck}).

Further into the upper tail, the lower tail widens the fitted distribution beyond the data, which matters for the best result of several runs (Subsection~\ref{subsec:replication_comparison}). The fitted normal distribution is therefore used as an approximation in the Monte Carlo simulations. The Bootstrap, which does not depend on it, is reported next to it, and a disagreement between both is treated as a warning about the fitted distribution.

The nine conditions of the ablation, on which the repeated-measures ANOVA is computed, also reject normality, and not only because of the ties: their deviations are also a lower tail, most marked with a batch size of 70 (Appendix~\ref{sec:Appendix:data_precheck}). The sphericity assumption can be formally tested with Mauchly's sphericity test. If sphericity is rejected, the degrees of freedom must be corrected for the terms where it is violated. Table~\ref{tab:sphericity_tests} shows that sphericity was violated for two of the three terms of the ANOVA model. The Greenhouse--Geisser correction was applied to the three terms, which leaves the term where sphericity holds practically unchanged (Appendix~\ref{sec:Appendix:data_precheck}). With 300 seeds, the sample is large enough for this correction to remain dependable under these departures from normality \citep{blanca2024proceed}.

The residuals of the three-way ANOVA of the LLVIP runs also depart from normality, with a lower tail, and the cells have between 19 and 30 runs, so its $p$-values are approximate. The conclusions drawn from it rest on the terms that remain significant after a Bonferroni correction over all its tests, and the rest are taken only as indications (Subsection~\ref{subsec:ablation_tests}).

\subsection{Implementation details and reproducibility}
\label{subsec:Methodology:implementation}

All experiments were implemented in Python 3.10 with PyTorch 2.2.0 (CUDA 12.1, cuDNN 8.9.2). Training was performed on a workstation equipped with an NVIDIA GeForce RTX 4090 GPU (the machines of the cross-machine study are described in Appendix~\ref{sec:Appendix:cross_machine}). In the MNIST experiments, three to five processes were run in parallel on the same GPU to reduce the total training time. The YOLOv8 runs on KAIST and LLVIP each required the whole GPU and were run one at a time. The cost of a run differs by more than an order of magnitude between both use cases, which explains the different number of runs. The median training time is between 226 and 574~s for the MNIST models (with the parallel processes sharing the GPU) and between 85 and 240~min for the YOLOv8 conditions (Appendix~\ref{sec:Appendix:training_times}).

Both MNIST and multispectral experiments used early stopping with a patience of 10 epochs without improvement. For the YOLOv8 runs, this is the setting of the code released with \citet{heredia2025staticfusion}, chosen to limit the training time. The effect of a shorter patience, emulated on the stored per-epoch curves, is given in Appendix~\ref{sec:Appendix:sensitivity}.

The source code, the configuration files and the per-run results of this study are publicly available (see the Data availability statement). The YOLOv8 model is based on the Ultralytics implementation (version 8.0.112), through a public fork. Random seeds were set for all runs, and all hyperparameter settings are documented in the repositories. For seven of the MNIST models, 350 of the 400 runs predate two changes in the code: the seed of each run started to be logged, so the seeds of those runs are not available, and the biases of the CNN models went from the PyTorch default to zero. The per-epoch curves are also stored only for the runs with the final code. Between the two groups, the mean accuracy only differs for CNN\_14L (0.025 points, $p = 0.016$ in Welch's test, not significant after correcting for the seven comparisons). BatchNormMaxoutNetInNet and the runs with other batch sizes only exist with the final code.
\FloatBarrier

\section{Results}
\label{sec:results}
This section examines how seed variance affects the main stages of an experimental workflow: deciding how many runs to perform, comparing models, running ablation studies and replicating results on other machines.

\subsection{Informed training}
\label{subsec:informed_training}
In practice, deciding the number of training runs to perform is a common challenge in machine learning. While some guidelines exist \citep[e.g.,][]{colas2018many}, the optimal number of runs often depends on the observed variance and the distribution of results. Rather than relying solely on fixed rules, a data-driven approach, using graphical and statistical analysis, can provide more informed decisions on whether to stop or to continue with new runs.

\begin{figure*}
\centering
\begin{subfigure}{0.48\linewidth}
  \centering
  \includegraphics[width=1\linewidth]{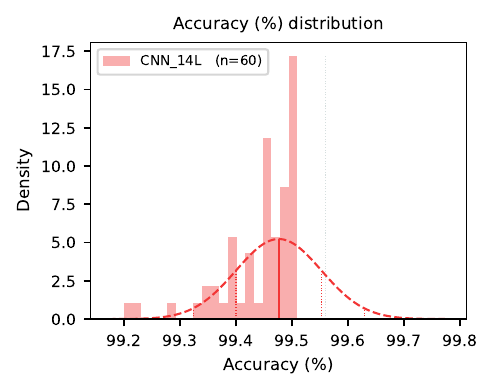}
  \subcaption{}
  \label{fig:informed_training:example_distributions:red}
\end{subfigure}
\begin{subfigure}{0.48\linewidth}
  \centering
  \includegraphics[width=1\linewidth]{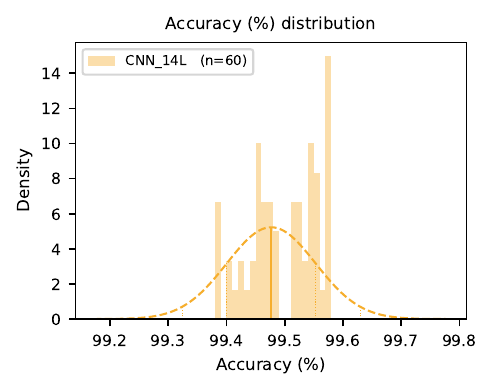}
  \subcaption{}
  \label{fig:informed_training:example_distributions:yellow}
\end{subfigure}
\begin{subfigure}{0.48\linewidth}
  \centering
  \includegraphics[width=1\linewidth]{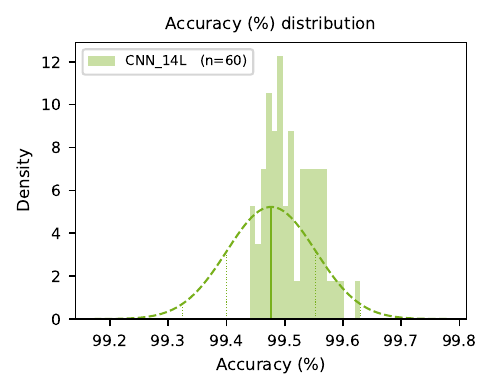}
  \subcaption{}
  \label{fig:informed_training:example_distributions:green}
\end{subfigure}
\caption{Three illustrative cases, each with a subset of 60 training runs of the CNN\_14L model selected from a different part of its distribution (histogram), compared with the normal distribution fitted to all its 400 runs (curve).
\textbf{(a)} Runs to the left of the normal distribution.
\textbf{(b)} Runs centered on it.
\textbf{(c)} Runs to the right of it. All three have the accuracy in the X axis and the density for the histogram in the Y axis.}
  \label{fig:informed_training:example_distributions}
\end{figure*}

The graphical information already helps to make this decision. Figure~\ref{fig:informed_training:example_distributions} shows three illustrative cases, each with a subset of 60 runs of CNN\_14L selected on purpose from the lower, the central or the upper part of its 400 runs, compared with the normal distribution fitted to all of them. Using the fitted normal distribution as a reference, it seems reasonable to perform additional runs in the situation depicted in Figure~\ref{fig:informed_training:example_distributions:red}, where the runs lie to the left of the normal distribution, so better results can still be expected. The situation shown in Figure~\ref{fig:informed_training:example_distributions:yellow} is more ambiguous, as the runs are centered on the normal distribution. Depending on the resources available, a few more runs could be performed, as some better results could potentially still be obtained. In the case depicted in Figure~\ref{fig:informed_training:example_distributions:green}, the runs lie to the right of the normal distribution and already reach its upper tail, so additional runs bring little benefit, as the probability of getting a better result than the ones already obtained is low.

Based on the distribution of the results, it is possible to estimate the number of runs
required to reach a target accuracy. For example, the 400 runs of the CNN\_14L model have an empirical 90th percentile ($P_{90}$) of 99.56\% accuracy (vertical gray dotted line in Figure~\ref{fig:informed_training:example_distributions:red}). The expected number of runs before the first one above 99.56\% (mean $\pm$ standard deviation) is:

\begin{itemize}
    \item $6.3 \pm 6.7$ runs, based on a Monte Carlo simulation from the fitted normal distribution (Subsection~\ref{sec:Methodology:resampling}).
    \item $11.1 \pm 11.6$ runs, based on a Bootstrap simulation from the collected data. This estimate is higher for two reasons: the accuracy takes discrete values, and only 8.25\% of the runs exceed 99.56\% strictly, as 4\% are exactly at that value; and the fitted normal distribution, widened by the lower tail of CNN\_14L, places 13.8\% of its probability above 99.56\%, more than the 12.25\% of the runs that reach it (Subsection~\ref{subsec:Methodology:data_precheck}).
\end{itemize}

These estimates provide actionable guidance for resource allocation and experiment planning,
especially when computational resources are limited. With a median of 472~s per run of CNN\_14L (Appendix~\ref{sec:Appendix:training_times}), they amount to roughly one to one and a half hours of training. The standard error of these estimates decreases rapidly with the number of runs (Subsection~\ref{subsec:strengthening_conclusions}).

\subsection{Model comparison}
\label{subsec:replication_comparison}
Comparison of models is a critical step in machine learning research, especially
when performance differences are subtle. When several models are compared, the distributions of their results may overlap, and the order obtained with a few runs may change with new ones.

\begin{figure*}
\centering
\begin{subfigure}{0.49\linewidth}
  \centering
  \includegraphics[width=1\linewidth]{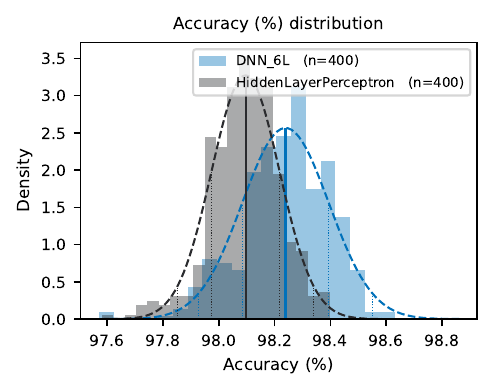}
  \subcaption{}
  \label{fig:replication_comparison:two_model_comparison}
\end{subfigure}
\begin{subfigure}{0.49\linewidth}
  \centering
  \includegraphics[width=1\linewidth]{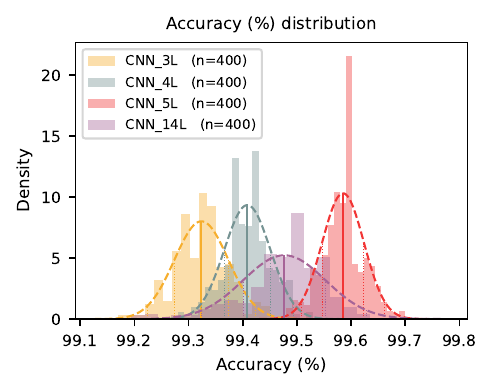}
  \subcaption{}
  \label{fig:replication_comparison:four_model_comparison}
\end{subfigure}
\caption{Comparison of accuracy distributions for different models.
\textbf{(a)} DNN\_6L \textit{vs.}~the Hidden Layer Perceptron.
\textbf{(b)} CNN\_3L \textit{vs.}~CNN\_4L \textit{vs.}~CNN\_5L \textit{vs.}~CNN\_14L.
The overlap between distributions illustrates the risk of misranking models based on single runs.}
\label{fig:replication_comparison:model_comparison}
\end{figure*}

Figure~\ref{fig:replication_comparison:model_comparison} illustrates this situation. Figure~\ref{fig:replication_comparison:two_model_comparison} shows a strong overlap between DNN\_6L and the Hidden Layer Perceptron, and Figure~\ref{fig:replication_comparison:four_model_comparison} shows a considerable overlap between the accuracy distributions of the four CNN models (CNN\_3L, CNN\_4L, CNN\_5L and CNN\_14L). As a result, due to training randomness, a model that is generally superior may perform worse in a particular run, and single-run comparisons may be misleading. The probability of choosing the wrong model for different sample sizes can be seen in Table~\ref{tab:switched_probability_-_combined_-_hiddenlayerperceptron_vs_dnn_6l}, for the first situation displayed in Figure~\ref{fig:replication_comparison:two_model_comparison}. With just one run per model, the probability of getting a better result from the Hidden Layer Perceptron than from DNN\_6L is higher than 20\% in both Monte Carlo and Bootstrap simulations. It can be seen how this probability is reduced while increasing the sample size, that is, the number of training runs of each model, both when each model is represented by the best result of its runs and when it is represented by their mean.

This situation gets worse when more than two models are compared: for the four models of Figure~\ref{fig:replication_comparison:four_model_comparison}, the probability of getting a different order while trying to assess which model is better can reach 31\% with just one training run in the Bootstrap simulation (Table~\ref{tab:switched_probability_-_combined_-_cnn_3l_vs_cnn_4l_vs_cnn_5l_vs_cnn_14l}). This risk is reduced to half or less with five runs per model when each model is represented by its best result, and to about 5\% when it is represented by the mean of its runs. The Monte Carlo estimate is higher, 40.1\% with one run and 19.1\% against 9.4\% for the best of five runs, whereas for the mean of several runs both estimates are close. The difference comes from the ties of the discrete accuracy, which the Bootstrap keeps, and from the lower tail of CNN\_14L, which widens its fitted normal distribution and, with it, the overlap with the other models: when CNN\_14L is drawn from its own runs, both estimates agree. In this comparison the Bootstrap is therefore the more dependable estimate, and the Monte Carlo one overestimates the risk.

\begin{table}
\centering
{\footnotesize
\begin{tabular}{ccccc}
\hline
 & \multicolumn{2}{c}{\textbf{Best of N runs}} & \multicolumn{2}{c}{\textbf{Mean of N runs}} \\
   \textbf{N} & \makecell{\textbf{Monte}\\\textbf{Carlo}} & \textbf{Bootstrap} & \makecell{\textbf{Monte}\\\textbf{Carlo}} & \textbf{Bootstrap} \\
\hline
\hline
  1 & 23.3 & 21.6 & 23.3 & 21.6 \\
  2 & 15.9 & 12.8 & 15.2 & 14.5 \\
  3 & 12.1 & 8.7 & 10.5 & 10.1 \\
  4 & 10.2 & 6.4 & 7.4 & 7.0 \\
  5 & 8.2 & 5.1 & 5.2 & 5.1 \\
\hline
\end{tabular}
}
\captionsetup{justification=centering}
\caption{Probability (\%) of wrongly choosing one model as better than the other and how this probability is reduced based on the number of training runs N of each model, when each model is represented by the best result of its N runs or by their mean, based on the results obtained with the Hidden Layer Perceptron and DNN\_6L.}
\label{tab:switched_probability_-_combined_-_hiddenlayerperceptron_vs_dnn_6l}
\end{table}

\begin{table}
\centering
{\footnotesize
\begin{tabular}{ccccc}
\hline
 & \multicolumn{2}{c}{\textbf{Best of N runs}} & \multicolumn{2}{c}{\textbf{Mean of N runs}} \\
   \textbf{N} & \makecell{\textbf{Monte}\\\textbf{Carlo}} & \textbf{Bootstrap} & \makecell{\textbf{Monte}\\\textbf{Carlo}} & \textbf{Bootstrap} \\
\hline
\hline
  1 & 40.1 & 30.6 & 40.1 & 30.6 \\
  2 & 28.0 & 17.2 & 20.1 & 17.7 \\
  3 & 23.1 & 12.6 & 11.2 & 10.7 \\
  4 & 20.7 & 10.5 & 6.9 & 7.0 \\
  5 & 19.1 & 9.4 & 4.4 & 5.0 \\
\hline
\end{tabular}
}
\captionsetup{justification=centering}
\caption{Probability (\%) of getting a wrong order of the models based on the number of training runs N of each model, when each model is represented by the best result of its N runs or by their mean, based on the results obtained with CNN\_3L, CNN\_4L, CNN\_5L and CNN\_14L models.}
\label{tab:switched_probability_-_combined_-_cnn_3l_vs_cnn_4l_vs_cnn_5l_vs_cnn_14l}
\end{table}

\begin{figure*}
\centering
\begin{subfigure}{0.49\linewidth}
  \centering
  \includegraphics[width=1\linewidth]{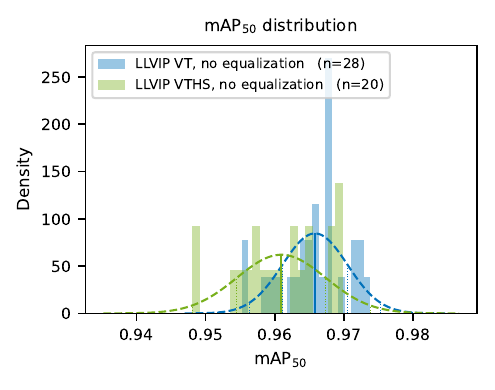}
  \subcaption{}
  \label{fig:replication_comparison:llvip_fusion_map50}
\end{subfigure}
\begin{subfigure}{0.49\linewidth}
  \centering
  \includegraphics[width=1\linewidth]{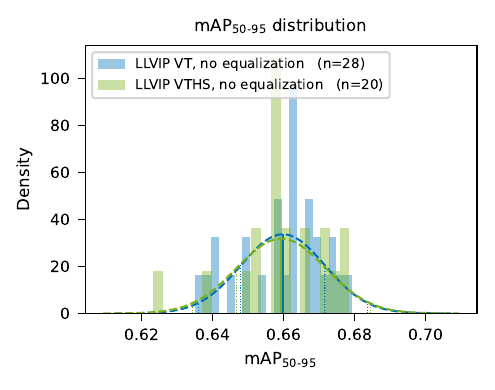}
  \subcaption{}
  \label{fig:replication_comparison:llvip_fusion_map50_95}
\end{subfigure}
\caption{Distribution of training results for YOLOv8 on the LLVIP dataset with the VT and VTHS static early fusion methods from \citet{heredia2025staticfusion}, without equalization.
\textbf{(a)} mAP\textsubscript{50} distributions.
\textbf{(b)} mAP\textsubscript{50-95} distributions.}
\label{fig:replication_comparison:llvip_fusion}
\end{figure*}

The same phenomenon can be observed in the more complex scenario of multispectral pedestrian
detection with YOLOv8.
Figure~\ref{fig:replication_comparison:llvip_fusion} shows the distribution of mAP\textsubscript{50} and mAP\textsubscript{50-95}
across independent training runs for the VT and VTHS fusion methods on the LLVIP dataset, without
equalization. Despite the greater computational cost that limits the number of repetitions, the
overlap between distributions is also clearly visible in this real-world detection task. With a single training run per method, the
probability of obtaining a better mAP\textsubscript{50} with VTHS than with VT is 27\% in the Monte Carlo simulation
and 29\% in the Bootstrap one, and it is close to 50\% for mAP\textsubscript{50-95}, where both methods have nearly the same mean and the comparison has no clear right order.

Increasing the number of runs can reduce this risk, but how much depends on whether each method is represented by the mean of its runs or by its best result. Table~\ref{tab:switched_probability_llvip_vt_vths} repeats the
previous analysis for VT and VTHS. When each method is represented by the mean of its runs, the
probability of choosing the wrong method decreases to 8\% (Monte Carlo) and 9\% (Bootstrap) with
five runs. When it is represented by its best result, the probability does not decrease in the same
way, and it remains between 24\% and 29\% after five runs. The reason is that VTHS has a lower mean
than VT but a larger dispersion (standard deviation of 0.66 against 0.48 points), and the best result
of several runs grows faster for the more dispersed distribution. In the MNIST example the better
model, DNN\_6L, is also the more dispersed one, so both summaries agree and the risk decreases in
both cases. As the relative dispersion of the models is not known before training, the best result alone may not be a reliable
reference for comparison. The mean reduces the risk quickly, but it leaves out the dispersion of the
results, which matters when the goal is to reach the highest possible performance. This point is
taken up again in Subsection~\ref{subsec:standardizing_comparisons}.

\begin{table}
\centering
{\footnotesize
\begin{tabular}{ccccc}
\hline
 & \multicolumn{2}{c}{\textbf{Best of N runs}} & \multicolumn{2}{c}{\textbf{Mean of N runs}} \\
   \textbf{N} & \makecell{\textbf{Monte}\\\textbf{Carlo}} & \textbf{Bootstrap} & \makecell{\textbf{Monte}\\\textbf{Carlo}} & \textbf{Bootstrap} \\
\hline
\hline
  1 & 26.8 & 29.3 & 26.8 & 29.3 \\
  2 & 27.9 & 29.3 & 19.5 & 20.0 \\
  3 & 28.1 & 28.4 & 14.7 & 14.8 \\
  4 & 28.2 & 26.6 & 10.9 & 11.3 \\
  5 & 28.5 & 24.1 & 8.4 & 8.7 \\
\hline
\end{tabular}
}
\captionsetup{justification=centering}
\caption{Probability (\%) of wrongly choosing one fusion method as better than the other based on the number of training runs N of each method, when each method is represented by the best mAP\textsubscript{50} of its N runs or by their mean, based on the results obtained with the VT and VTHS fusion methods on LLVIP, without equalization.}
\label{tab:switched_probability_llvip_vt_vths}
\end{table}

\begin{figure*}
\centering
\begin{subfigure}{0.49\linewidth}
  \centering
  \includegraphics[width=1\linewidth]{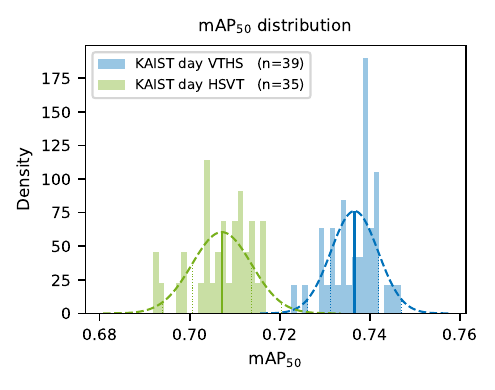}
  \subcaption{}
  \label{fig:replication_comparison:kaist_day_map50}
\end{subfigure}
\begin{subfigure}{0.49\linewidth}
  \centering
  \includegraphics[width=1\linewidth]{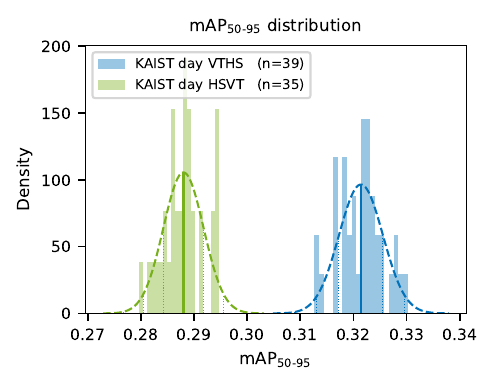}
  \subcaption{}
  \label{fig:replication_comparison:kaist_day_map50_95}
\end{subfigure}
\caption{Distribution of training results for YOLOv8 on the KAIST dataset (daylight images) with the HSVT and VTHS static early fusion methods from \citet{heredia2025staticfusion}.
\textbf{(a)} mAP\textsubscript{50} distributions.
\textbf{(b)} mAP\textsubscript{50-95} distributions.}
\label{fig:replication_comparison:kaist_day}
\end{figure*}

Overlap is not always present, and the distribution of the runs also reveals this.
Figure~\ref{fig:replication_comparison:kaist_day} compares the HSVT and VTHS fusion methods on the
daylight images of KAIST: all the VTHS runs outperform all the HSVT runs in both metrics, so in this case
a single run would have been enough to rank both methods, although not to estimate how well each of them performs. Since this cannot be known before
training, only the distribution obtained from several runs tells both situations apart.

These results, and the comparisons between the rest of the models, can be explored with the MLV Tools viewer \citep{heredia2026mlv_tools}.

\subsection{Ablation tests}
\label{subsec:ablation_tests}
Ablation tests are a fundamental tool in machine learning for understanding the contribution and
interaction of different model components and hyperparameters. Ablation studies allow us to isolate the effects of individual changes and are normally aimed at obtaining a neural network with better performance indicators.

An ablation test usually varies one factor while the others are kept fixed, often under the implicit assumption that its results would hold in any other condition, and thus that there is no interaction between the variables being modified (that is, that the best value of one of them does not depend on the value of the others), nor with the randomness of the different runs. However, as shown in this
section, interactions and randomness can considerably affect the outcomes and interpretation of ablation studies.

\begin{figure*}
\centering
\begin{subfigure}{0.49\textwidth}
    \includegraphics[width=1\textwidth]{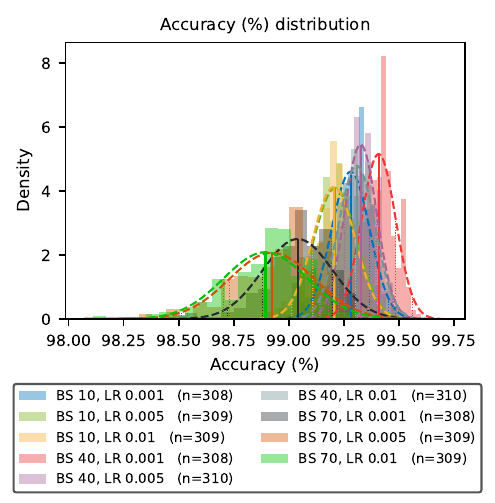}
    \subcaption{}
    \label{fig:ablation_test:plot_accuracy:all}
\end{subfigure}
\begin{subfigure}{0.49\textwidth}
    \includegraphics[width=1\textwidth]{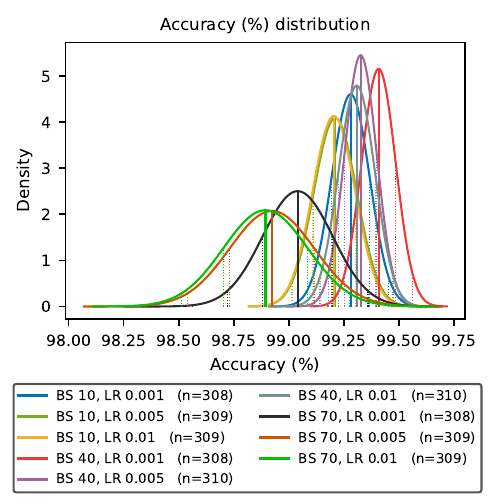}
    \subcaption{}
    \label{fig:ablation_test:plot_accuracy:only_distribution}
\end{subfigure}
\caption{Accuracy histograms of the different variations of learning rate and batch size based on CNN\_14L model, trained with the same seed for each combination of hyperparameters (all the runs of each combination, from 308 to 310). \textbf{(a)} All histograms with their fitted distributions for all variations involved in the ablation tests. \textbf{(b)} Same distributions without the histograms for a clearer view.}
\label{fig:ablation_test:plot_accuracy}
\end{figure*}

To test the influence of the seed variance and the interaction between hyperparameters in an ablation test, CNN\_14L was trained under the nine combinations of batch size and learning rate of Subsection~\ref{sec:Methodology:data_generation}, with the same initialization and the same order of the training data for each seed. Figure~\ref{fig:ablation_test:plot_accuracy} depicts the histogram and normal approximation of each of these cases.

\subsubsection{Error probability in sequential ablation decisions}

A typical ablation study starts by fixing all hyperparameters to just modify one of them. Based on the results, a decision is made on the tested hyperparameter. Then, the ablation study continues by varying a different hyperparameter.
After some steps, the best combination of parameters is expected to be found. In this specific
example, the best combination, batch size 40 and learning rate 0.001, which has both the highest mean accuracy and the best single result (Figure~\ref{fig:ablation_test:plot_accuracy}), should be reached. This greedy approach may lead to suboptimal
conclusions.

To quantify this risk, we simulated the ablation decision process using Monte Carlo and Bootstrap resampling, with one sampled run for each combination. Specifically, the process begins by fixing one parameter (e.g., batch size) to a starting value and evaluating all possible values for the other parameter (e.g., learning rate). The value that yields the best sampled result is then fixed, and the process is repeated to find the best value for the initially fixed parameter.

\begin{figure*}
\centering
\begin{subfigure}{0.49\textwidth}
    \centering
    \begin{tikzpicture}[
  treenode/.style={archblock, thin, minimum width=1.5cm, minimum height=0pt, inner sep=1.5pt,
                   fill=white},
  treebest/.style={treenode, thick, fill=gGreen!35},
  treestart/.style={treenode, thick, fill=gYellow!45},
  treeedge/.style={draw=gGrey, line width=0.5pt},
  treebestedge/.style={draw=gDarkGrey, line width=1pt}]
  \node[treestart, anchor=east] (n1) at (0.00,-4.200) {\textbf{Batch size}\\\textbf{10}};
  \node[treebest, anchor=west] (n2) at (0.34,-1.050) {\textbf{LR 0.001}\\MC=56.1\,\%\\BS=59.6\,\%};
  \draw[treebestedge] (n1.east) -| (0.18,-1.050) -- (n2.west);
  \node[treenode, anchor=west] (n3) at (2.34,0.000) {\textbf{Batch 10}\\MC=11.5\,\%\\BS=12.3\,\%};
  \draw[treeedge] (n2.east) -| (2.18,0.000) -- (n3.west);
  \node[treebest, anchor=west] (n4) at (2.34,-1.050) {\textbf{Batch 40}\\MC=43.8\,\%\\BS=47.2\,\%};
  \draw[treebestedge] (n2.east) -| (2.18,-1.050) -- (n4.west);
  \node[treenode, anchor=west] (n5) at (2.34,-2.100) {\textbf{Batch 70}\\MC=0.8\,\%\\BS=$<$0.1\,\%};
  \draw[treeedge] (n2.east) -| (2.18,-2.100) -- (n5.west);
  \node[treenode, anchor=west] (n6) at (0.34,-4.200) {\textbf{LR 0.005}\\MC=22.9\,\%\\BS=22.1\,\%};
  \draw[treeedge] (n1.east) -| (0.18,-4.200) -- (n6.west);
  \node[treenode, anchor=west] (n7) at (2.34,-3.150) {\textbf{Batch 10}\\MC=10.1\,\%\\BS=9.7\,\%};
  \draw[treeedge] (n6.east) -| (2.18,-3.150) -- (n7.west);
  \node[treenode, anchor=west] (n8) at (2.34,-4.200) {\textbf{Batch 40}\\MC=12.5\,\%\\BS=12.3\,\%};
  \draw[treeedge] (n6.east) -| (2.18,-4.200) -- (n8.west);
  \node[treenode, anchor=west] (n9) at (2.34,-5.250) {\textbf{Batch 70}\\MC=0.4\,\%\\BS=$<$0.1\,\%};
  \draw[treeedge] (n6.east) -| (2.18,-5.250) -- (n9.west);
  \node[treenode, anchor=west] (n10) at (0.34,-7.350) {\textbf{LR 0.01}\\MC=21.0\,\%\\BS=18.3\,\%};
  \draw[treeedge] (n1.east) -| (0.18,-7.350) -- (n10.west);
  \node[treenode, anchor=west] (n11) at (2.34,-6.300) {\textbf{Batch 10}\\MC=10.5\,\%\\BS=8.6\,\%};
  \draw[treeedge] (n10.east) -| (2.18,-6.300) -- (n11.west);
  \node[treenode, anchor=west] (n12) at (2.34,-7.350) {\textbf{Batch 40}\\MC=10.3\,\%\\BS=9.7\,\%};
  \draw[treeedge] (n10.east) -| (2.18,-7.350) -- (n12.west);
  \node[treenode, anchor=west] (n13) at (2.34,-8.400) {\textbf{Batch 70}\\MC=0.3\,\%\\BS=$<$0.1\,\%};
  \draw[treeedge] (n10.east) -| (2.18,-8.400) -- (n13.west);
\end{tikzpicture}
{}
    \subcaption{}
    \label{fig:ablation_test:tree_search:batch}
\end{subfigure}
\begin{subfigure}{0.49\textwidth}
    \centering
    \begin{tikzpicture}[
  treenode/.style={archblock, thin, minimum width=1.5cm, minimum height=0pt, inner sep=1.5pt,
                   fill=white},
  treebest/.style={treenode, thick, fill=gGreen!35},
  treestart/.style={treenode, thick, fill=gYellow!45},
  treeedge/.style={draw=gGrey, line width=0.5pt},
  treebestedge/.style={draw=gDarkGrey, line width=1pt}]
  \node[treestart, anchor=east] (n1) at (0.00,-4.200) {\textbf{Learning rate}\\\textbf{0.001}};
  \node[treenode, anchor=west] (n2) at (0.34,-1.050) {\textbf{Batch 10}\\MC=13.0\,\%\\BS=14.0\,\%};
  \draw[treeedge] (n1.east) -| (0.18,-1.050) -- (n2.west);
  \node[treenode, anchor=west] (n3) at (2.34,0.000) {\textbf{LR 0.001}\\MC=11.5\,\%\\BS=12.3\,\%};
  \draw[treeedge] (n2.east) -| (2.18,0.000) -- (n3.west);
  \node[treenode, anchor=west] (n4) at (2.34,-1.050) {\textbf{LR 0.005}\\MC=0.9\,\%\\BS=0.9\,\%};
  \draw[treeedge] (n2.east) -| (2.18,-1.050) -- (n4.west);
  \node[treenode, anchor=west] (n5) at (2.34,-2.100) {\textbf{LR 0.01}\\MC=0.7\,\%\\BS=0.8\,\%};
  \draw[treeedge] (n2.east) -| (2.18,-2.100) -- (n5.west);
  \node[treebest, anchor=west] (n6) at (0.34,-4.200) {\textbf{Batch 40}\\MC=85.4\,\%\\BS=85.7\,\%};
  \draw[treebestedge] (n1.east) -| (0.18,-4.200) -- (n6.west);
  \node[treebest, anchor=west] (n7) at (2.34,-3.150) {\textbf{LR 0.001}\\MC=62.6\,\%\\BS=67.4\,\%};
  \draw[treebestedge] (n6.east) -| (2.18,-3.150) -- (n7.west);
  \node[treenode, anchor=west] (n8) at (2.34,-4.200) {\textbf{LR 0.005}\\MC=12.2\,\%\\BS=10.5\,\%};
  \draw[treeedge] (n6.east) -| (2.18,-4.200) -- (n8.west);
  \node[treenode, anchor=west] (n9) at (2.34,-5.250) {\textbf{LR 0.01}\\MC=10.6\,\%\\BS=7.9\,\%};
  \draw[treeedge] (n6.east) -| (2.18,-5.250) -- (n9.west);
  \node[treenode, anchor=west] (n10) at (0.34,-7.350) {\textbf{Batch 70}\\MC=1.6\,\%\\BS=0.2\,\%};
  \draw[treeedge] (n1.east) -| (0.18,-7.350) -- (n10.west);
  \node[treenode, anchor=west] (n11) at (2.34,-6.300) {\textbf{LR 0.001}\\MC=1.6\,\%\\BS=0.2\,\%};
  \draw[treeedge] (n10.east) -| (2.18,-6.300) -- (n11.west);
  \node[treenode, anchor=west] (n12) at (2.34,-7.350) {\textbf{LR 0.005}\\MC=$<$0.1\,\%\\BS=$<$0.1\,\%};
  \draw[treeedge] (n10.east) -| (2.18,-7.350) -- (n12.west);
  \node[treenode, anchor=west] (n13) at (2.34,-8.400) {\textbf{LR 0.01}\\MC=$<$0.1\,\%\\BS=$<$0.1\,\%};
  \draw[treeedge] (n10.east) -| (2.18,-8.400) -- (n13.west);
\end{tikzpicture}
{}
    \subcaption{}
    \label{fig:ablation_test:tree_search:lr}
\end{subfigure}
\caption{Tree search example of a typical ablation study path. Starting from a fixed value of one hyperparameter (yellow), the other hyperparameter is chosen with one run per combination, and then the starting hyperparameter is chosen again. Each node gives the percentage of simulated ablation paths that pass through it, estimated by Monte Carlo (MC) and Bootstrap (BS) resampling ($4\times10^{4}$ paths each, with the simulation of the viewer in \citep{heredia2026mlv_tools}); the green route leads to the best combination (batch size 40, learning rate 0.001). Note that the probabilities vary with the starting point (Table~\ref{tab:ablation_tests:ablation_decision_error_probability}). \textbf{(a)} Starting from a batch size of 10. \textbf{(b)} Starting from a learning rate of 0.001.}
\label{fig:ablation_test:tree-search}
\end{figure*}
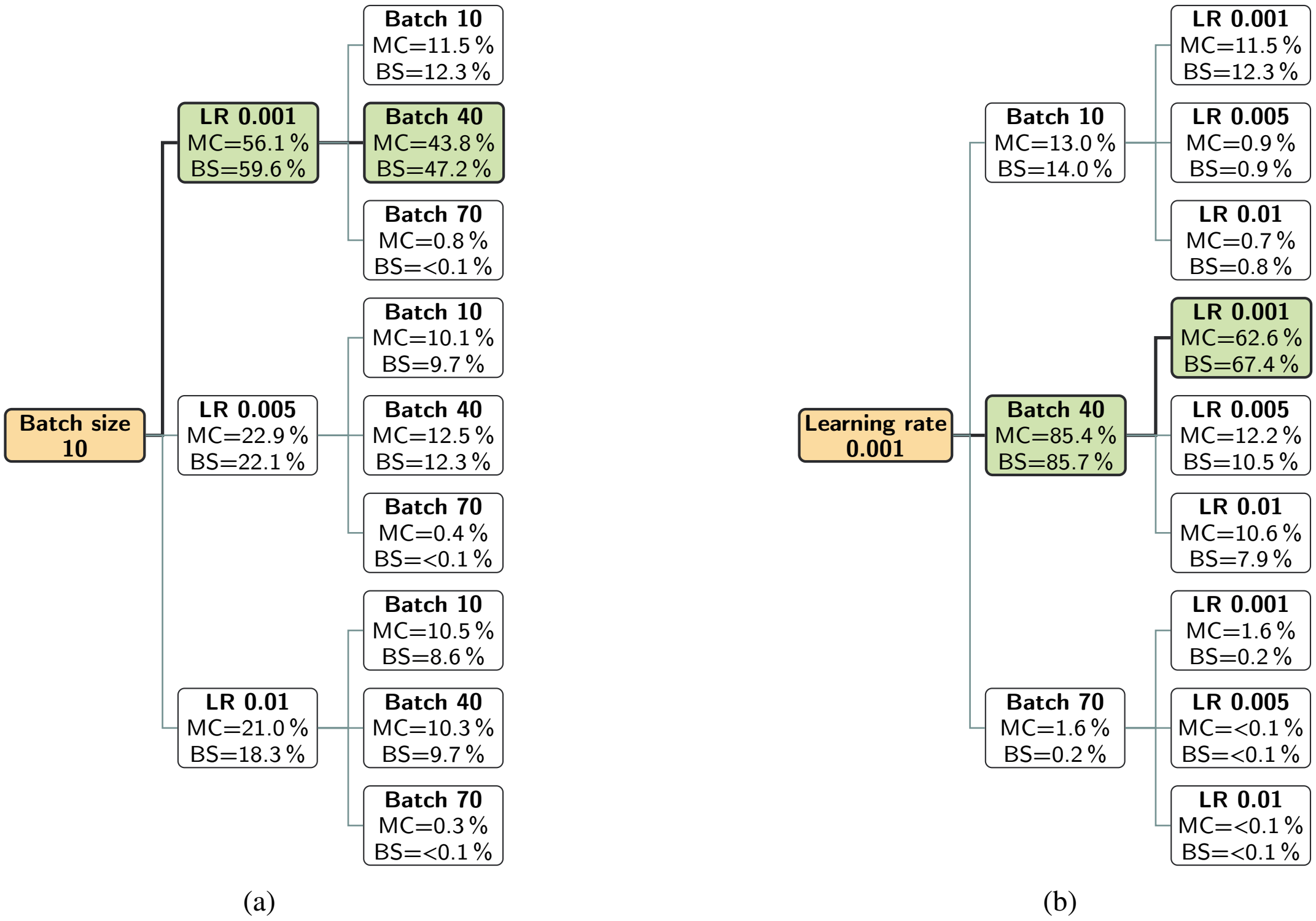

As can be observed in Figure~\ref{fig:ablation_test:tree-search}, reaching the best solution is far from certain. Starting with batch size 10 (Figure~\ref{fig:ablation_test:tree_search:batch}), the probabilities of not reaching the best combination are above 50\%. If the starting point switches to a learning rate of 0.001, as in Figure~\ref{fig:ablation_test:tree_search:lr}, the probabilities of not reaching the best combination are between 33\% and 37\%. Table~\ref{tab:ablation_tests:ablation_decision_error_probability} shows the probability of reaching the optimal configuration from each starting point. The probabilities of reaching the global optimum range from 43.8\% to 67.4\% depending on the starting point (implying error rates between 33\% and 56\%), indicating that single-run ablation studies have a considerable risk of leading to incorrect conclusions. In the rest of this section, the impact of seed variance and the interaction between hyperparameters in this specific case are studied to show where these errors come from.

\begin{table}
\centering
{\footnotesize
\begin{tabular}{lccc}
\hline
 \textbf{Fixed Param}   &   \textbf{Start Value} &   \makecell{\textbf{Monte Carlo}\\\textbf{(\%)}} &   \makecell{\textbf{Bootstrap}\\\textbf{(\%)}} \\
\hline
\hline
 Batch Size & 10 & 43.8 & 47.2 \\
 Batch Size & 40 & \textbf{62.6} & \textbf{67.4} \\
 Batch Size & 70 & 45.4 & 50.6 \\
\hline
 Learning Rate & 0.001 & \textbf{62.6} & \textbf{67.4} \\
 Learning Rate & 0.005 & 52.6 & 56.5 \\
 Learning Rate & 0.01 & 50.6 & 55.0 \\
\hline
\end{tabular}
}
\caption{Probability of reaching the optimal hyperparameter configuration when following a sequential ablation strategy starting with a fixed value. The values represent the fraction of simulated ablation paths that converged to the global optimum ($4\times10^{4}$ paths for each method).}
\label{tab:ablation_tests:ablation_decision_error_probability}
\end{table}

\subsubsection{Impact of randomness on ablation conclusions}

In this example, the risk of the previous subsection comes from the seed variance of single runs: applied to the mean accuracy of each combination, the same sequential procedure reaches the best combination from every starting point. In other settings, further sources of variability, such as the order of the training data, which is fixed in this ablation, or data augmentation, would add to it. The following analyses examine how the seed influences the outcomes of the ablation. If no interaction existed between conditions, the relative ranking of each seed
across conditions would remain consistent: a seed that performs well in one condition should perform
well in others. To test this hypothesis, we computed the Spearman correlation coefficients between the
percentile positions of each seed across different conditions. The results, shown in
Table~\ref{tab:ablation_tests:percentile_correlation}, reveal very low correlations (scatterplot examples are given in Appendix~\ref{sec:Appendix:reliability_analyses}). The median correlation between conditions within each batch size, shown in Table~\ref{tab:ablation_tests:percentile_correlation_batch}, or within each learning rate, shown in Table~\ref{tab:ablation_tests:percentile_correlation_lr}, is not higher, which indicates that the relative performance of seeds
does not transfer across conditions. This finding is further confirmed by the intraclass correlation
coefficient, ICC(3,1) = $0.000^{*}$ (95\% CI from $0.000^{*}$ to $0.017$), which indicates that the consistency between conditions is practically null. In the repeated-measures design, the seed thus explains almost none of the variance, and comparing two conditions trained with the same seed is hardly more precise than comparing them with different seeds.

This result has a practical side, as sharing the seeds between the conditions compared, or pairing, is recommended to increase the statistical power of a comparison \citep[Appendix~C.2]{bouthillier2021accounting}. For two conditions with variances $\sigma_1^2$ and $\sigma_2^2$, the variance of the difference between two paired runs is $\sigma_1^2+\sigma_2^2-2\rho\sigma_1\sigma_2$, where $\rho$ is the correlation between the runs that share a seed. This expression simplifies to $2\sigma^2(1-\rho)$ when both conditions have a similar variance $\sigma^2$. The benefit of pairing thus depends on the consistency of the seeds, as it reduces the variance by at most a fraction $\rho$, which is reached when the two variances are equal. Even with the upper limit of the interval of the ICC, 0.017, pairing would reduce this variance by less than 2\% on average. Note that in this ablation the seed only controls the initialization, while the order of the training data and the test set are fixed. Pairing other sources of variation, such as the data splits, which the recommendation also covers, may bring a larger benefit. A similar result has been reported for object detection, where the seed also controlled the data order and the augmentation: the correlation between paired runs could not be distinguished from zero in six of seven YOLO architectures \citep{chen2026contour}. The consistency of the seeds may nevertheless differ in other settings, as some initializations performed well across tasks when fine-tuning a language model \citep{dodge2020fine}. It is therefore worth measuring it before relying on shared seeds to reduce the number of runs.

\begin{table*}
\centering
{\footnotesize
\begin{tabular}{cccccccccc}
\hline
C. & 0 & 1 & 2 & 3 & 4 & 5 & 6 & 7 & 8 \\
\hline
\hline
0 & 1  & -0.0430 & -0.0389 & 0.0205 & -0.0166 & 0.0480 & 0.0031 & -0.0216 & -0.1114 \\
1 &   & 1  & -0.0058 & 0.0130 & -0.0440 & 0.0498 & 0.0346 & -0.0765 & -0.0024 \\
2 &   &   & 1  & 0.0797 & 0.0384 & -0.1253 & -0.0218 & -0.0327 & -0.0653 \\
3 &   &   &   & 1  & 0.0140 & 0.0144 & 0.1175 & -0.0595 & 0.0117 \\
4 &   &   &   &   & 1  & -0.0316 & 0.0224 & 0.0406 & 0.0466 \\
5 &   &   &   &   &   & 1  & -0.0544 & -0.0851 & 0.0465 \\
6 &   &   &   &   &   &   & 1  & -0.0264 & 0.0170 \\
7 &   &   &   &   &   &   &   & 1  & -0.0035 \\
8 &   &   &   &   &   &   &   &   & 1  \\
\hline
\end{tabular}
}
\caption{Percentile correlation matrix by seed between the different conditions. Conditions are indexed in the same order as in Figure~\ref{fig:ablation_test:plot_accuracy}, or as: 0: batch size 10 and learning rate 0.001; 1: batch size 10 and learning rate 0.005; 2: batch size 10 and learning rate 0.01; 3: batch size 40 and learning rate 0.001; 4: batch size 40 and learning rate 0.005; 5: batch size 40 and learning rate 0.01; 6: batch size 70 and learning rate 0.001; 7: batch size 70 and learning rate 0.005; 8: batch size 70 and learning rate 0.01.}
\label{tab:ablation_tests:percentile_correlation}
\end{table*}

\begin{table*}
\centering
{\footnotesize
\begin{tabular}{lccccccccc}
\hline
\diagbox[width=3.5em, height=2.6em]{BS}{C} & 0 & 1 & 2 & 3 & 4 & 5 & 6 & 7 & 8 \\
\hline
\hline
10 & -0.0409 & -0.0244 & -0.0223 & 0.0205 & -0.0166 & 0.0480 & 0.0031 & -0.0327 & -0.0653 \\
40 & 0.0205 & 0.0130 & 0.0384 & 0.0142 & -0.0088 & -0.0086 & 0.0224 & -0.0595 & 0.0465 \\
70 & -0.0216 & -0.0024 & -0.0327 & 0.0117 & 0.0406 & -0.0544 & -0.0047 & -0.0149 & 0.0068 \\
\hline
\end{tabular}
}
\caption{Median of percentile correlation by batch size value. Each cell gives the median of the correlations between the condition of the column and the conditions with the batch size of the row, excluding the correlation of a condition with itself. Condition is indexed as in Table~\ref{tab:ablation_tests:percentile_correlation}.}
\label{tab:ablation_tests:percentile_correlation_batch}
\end{table*}

\begin{table*}
\centering
{\footnotesize
\begin{tabular}{lccccccccc}
\hline
\diagbox[width=3.5em, height=2.6em]{LR}{C} & 0 & 1 & 2 & 3 & 4 & 5 & 6 & 7 & 8 \\
\hline
\hline
0.001 & 0.0118 & 0.0130 & -0.0218 & 0.0690 & 0.0140 & 0.0144 & 0.0603 & -0.0264 & 0.0117 \\
0.005 & -0.0216 & -0.0602 & -0.0058 & 0.0130 & -0.0017 & -0.0316 & 0.0224 & -0.0179 & -0.0024 \\
0.01 & -0.0389 & -0.0024 & -0.0953 & 0.0144 & 0.0384 & -0.0394 & -0.0218 & -0.0327 & -0.0094 \\
\hline
\end{tabular}
}
\caption{Median of percentile correlation by learning rate value. Each cell gives the median of the correlations between the condition of the column and the conditions with the learning rate of the row, excluding the correlation of a condition with itself. Condition is indexed as in Table~\ref{tab:ablation_tests:percentile_correlation}.}
\label{tab:ablation_tests:percentile_correlation_lr}
\end{table*}

\begin{figure}
\centering
\includegraphics[width=.95\linewidth]{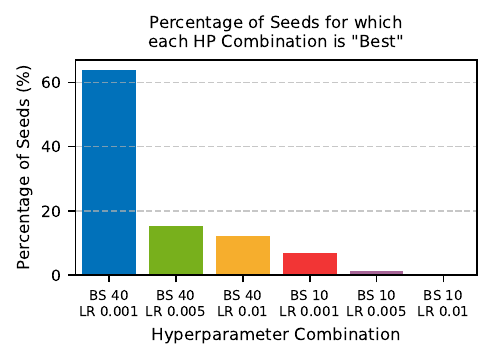}
\caption{Percentage of seeds for which each combination of hyperparameters gives the best result.}
\label{fig:ablation_test:best_seed_percent}
\end{figure}

Depending on the seed, the best condition may differ from the overall best one. For instance, the best result achieved across the 2700 runs of the complete repetitions is 99.60\% accuracy, with a batch size of 40 images and a learning rate of 0.001. However, when the best condition is identified seed by seed, less than 65\% of the seeds support this conclusion, as shown in Table~\ref{tab:ablation_tests:best_seed_percent}, information that is also depicted in Figure~\ref{fig:ablation_test:best_seed_percent}. This means that there is up to a 36\% probability that a wrong conclusion might be extracted, with the wrong design decision taken, based on this specific case and data.

\begin{table}
\centering
{\footnotesize
\begin{tabular}{cccc}
\hline
\textbf{Batch Size} & \textbf{Learning Rate} & \textbf{Count} & \textbf{Percentage} \\
\hline
\hline
40 & 0.001 & 191.5 & 63.833 \\
40 & 0.005 & 45.8 & 15.278 \\
40 & 0.010 & 36.8 & 12.278 \\
10 & 0.001 & 20.8 & 6.944 \\
10 & 0.005 & 4 & 1.333 \\
10 & 0.010 & 1 & 0.333 \\
\hline
\end{tabular}
}
\caption{Distribution of best hyperparameter combinations across different random seeds. Although batch size 40 with learning rate 0.001 is the most frequent optimal configuration (63.8\%), other combinations appear as best in over 36\% of seeds. Conditions tied for the best result of a seed share it equally, so the counts can be fractional.}\label{tab:ablation_tests:best_seed_percent}
\end{table}

\subsubsection{Main effects and interactions}

Another factor that can lead a sequential ablation away from the optimum is the interaction between hyperparameters, which can be tested formally with an ANOVA. A \emph{main effect} refers to the independent impact of a single variable (such as batch size or learning rate) on the outcome variable.
An \emph{interaction effect} occurs when the effect of one predictor (here, one of the hyperparameters being varied) on the outcome varies across the levels of another predictor.
For example, a significant interaction between batch size and learning rate means that the influence of batch size on accuracy is not the same across all the values of learning rate, and vice versa.

\begin{table}
\centering
{\footnotesize
\begin{tabular}{lccr}
 \hline
 \textbf{predictor} & \textbf{\textit{p}} & \textbf{$\eta^2_G$} & \textbf{Interpretation} \\
 \hline
 \hline
batch size (BS) & $7.332 \times 10^{-213}$ & .632 & Highly significant\\
learning rate (LR) & $4.954 \times 10^{-61}$ & .119 & Highly significant \\
$BS \times LR$ & $3.599 \times 10^{-4}$ & .009 & Highly significant \\
\hline
\end{tabular}
}
\caption{Repeated-measures ANOVA results for MNIST dataset runs. All main effects and the interaction term are highly significant. $BS \times LR$ refers to the interaction between batch size and learning rate. The $p$-values refer to the probability of obtaining these results were the null hypothesis of no influence of each predictor on the outcome to be true; they include the Greenhouse--Geisser correction (Appendix~\ref{sec:Appendix:data_precheck}).}
\label{tab:ablation_tests:MNIST}
\end{table}

\begin{figure*}
\centering
\begin{subfigure}{.49\linewidth}
    \centering
    \includegraphics[width=1\linewidth]{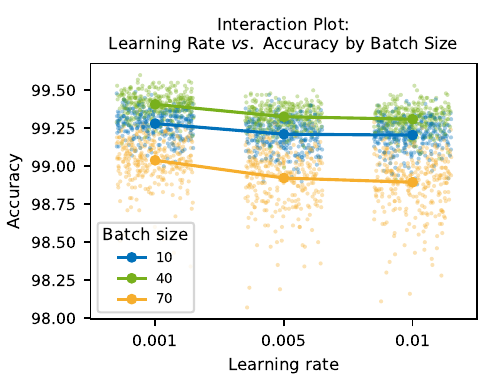}
    \subcaption{}
    \label{fig:ablation_tests:anova_results:accuracy_lr}
\end{subfigure}
\begin{subfigure}{.49\linewidth}
    \centering
    \includegraphics[width=1\linewidth]{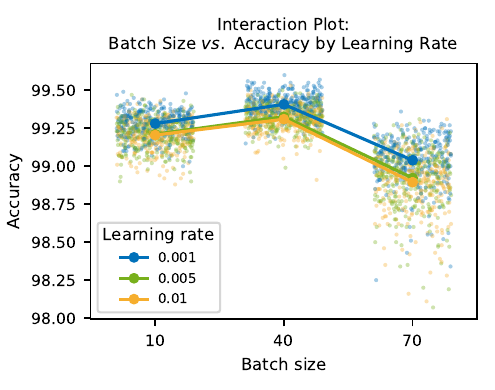}
    \subcaption{}
    \label{fig:ablation_tests:anova_results:accuracy_bs}
\end{subfigure}
\caption{Effect of different hyperparameter values on model accuracy for the MNIST dataset runs. Each point is a run (jittered for visual presentation) and each line joins the mean accuracies; the non-parallel lines indicate the presence of interaction effects between batch size and learning rate.
\textbf{(a)} Accuracy and learning rate grouped by batch size.
\textbf{(b)} Accuracy and batch size by learning rate.}
\label{fig:ablation_tests:anova_results}
\end{figure*}

Based on this interaction model, Table~\ref{tab:ablation_tests:MNIST} summarizes the results for the MNIST dataset runs, showing the influence that each hyperparameter alone (batch size, learning rate) and their interaction has on the performance outcome. As expected, both individual hyperparameters have highly significant effects on accuracy. In addition, the interaction term is also significant, indicating that the effect of batch size depends on the learning rate (and vice versa). This implies that optimizing one hyperparameter while holding others fixed, as in the sequential procedure of Figure~\ref{fig:ablation_test:tree-search}, may lead to suboptimal conclusions if interactions are not considered. As for the effect that each variable has on the outcome (the performance metric), the largest effect corresponds to the batch size (an $\eta^2_G$ of .632), followed by the learning rate (.119). In contrast, the interaction between both variables has a small effect on the performance metric, small enough for the sequential procedure applied to the mean accuracy to reach the best combination, although larger interactions could mislead it even without seed variance. These results are also depicted in Figure~\ref{fig:ablation_tests:anova_results}, in two complementary views: in Figure~\ref{fig:ablation_tests:anova_results:accuracy_lr} the accuracy is plotted against the learning rate, with one line for each batch size, and in Figure~\ref{fig:ablation_tests:anova_results:accuracy_bs} against the batch size, with one line for each learning rate. Each point is a run, shifted horizontally at random so that the dispersion of the runs can be seen, and each line joins the mean accuracies of the runs that share the value of the other hyperparameter. Without interaction, the lines would be parallel. Here they are close to parallel and do not cross, so the best value of each hyperparameter is the same for every value of the other. The interaction only shows as gaps between the lines that change from one value to another: for instance, the advantage of a batch size of 40 over a batch size of 70 grows from 0.37 points with a learning rate of 0.001 to 0.42 points with 0.01.

\subsubsection{Equalization ablation on LLVIP}
\begin{figure*}
\centering
\begin{subfigure}{0.49\linewidth}
  \centering
  \includegraphics[width=1\linewidth]{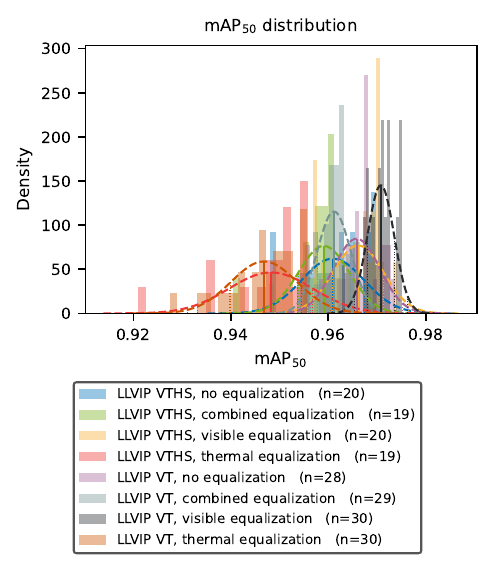}
  \subcaption{}
  \label{fig:ablation_tests:llvip_equalization_map50}
\end{subfigure}
\begin{subfigure}{0.49\linewidth}
  \centering
  \includegraphics[width=1\linewidth]{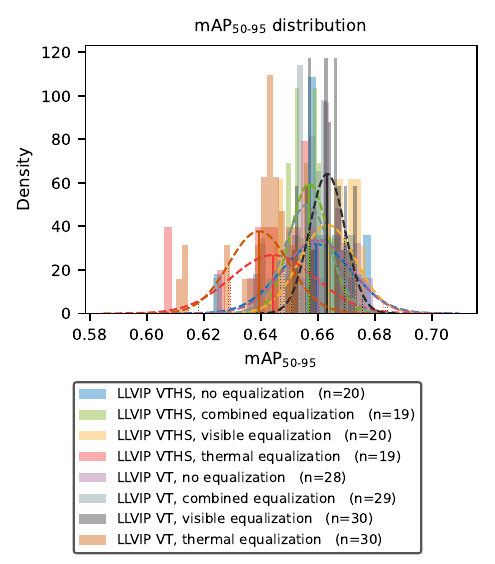}
  \subcaption{}
  \label{fig:ablation_tests:llvip_equalization_map50_95}
\end{subfigure}
\caption{Distribution of YOLOv8 training results on the LLVIP dataset for different equalization strategies, with the VT and VTHS fusion methods.
\textbf{(a)} mAP\textsubscript{50} distributions per equalization variant.
\textbf{(b)} mAP\textsubscript{50-95} distributions per equalization variant.}
\label{fig:ablation_tests:llvip_equalization}
\end{figure*}

Interaction and variance effects similar to those of the MNIST ablation can also be found in real-world multispectral scenarios. In this case an interaction between the equalizations is to be expected, as every fusion method combines the visible and the thermal images into the same three-channel input, so the effect of equalizing one of them can depend on whether the other is also equalized. Figure~\ref{fig:ablation_tests:llvip_equalization} shows the distribution of mAP\textsubscript{50} and mAP\textsubscript{50-95} across different equalization strategies evaluated on the LLVIP dataset with YOLOv8, with the VT and VTHS fusion methods. As in the comparison of Subsection~\ref{subsec:replication_comparison}, the distributions of the conditions overlap despite the smaller number of repetitions. Table~\ref{tab:ablation_tests:LLVIP} summarizes the results of the analyses for the effect that each factor, as well as their interactions, has on each performance metric. For all performance metrics considered (recall, precision, mAP\textsubscript{50} and mAP\textsubscript{50-95}), the greatest effect is observed for the thermal equalization, with an $\eta^2_p$ between .256 and .539 (each term has its own denominator, so the $\eta^2_p$ of a metric can add up to more than one; Appendix~\ref{sec:Appendix:effect_sizes}). The interaction between both equalizations is significant for all metrics, so the effect of one equalization depends on the other, as the batch size and the learning rate did in the MNIST ablation. The interactions with the fusion method are small ($\eta^2_p$ of .038 or less), and only the one with the thermal equalization is significant, for recall and mAP\textsubscript{50}.

Table~\ref{tab:ablation_tests:LLVIP} gathers 28 tests, seven terms for each of the four metrics, and the probability that some of them are statistically significant by chance alone grows with their number, a threat to conclusion validity \citep[pp.~132--133]{wohlin2024experimentation}. With a Bonferroni correction over the 28 tests, the main effects of both equalizations remain significant for all metrics, and their interaction for precision, mAP\textsubscript{50} and mAP\textsubscript{50-95}. The other significant terms, with $p$-values between .002 and .044, among them all those that involve the fusion method, are only indicative.
\begin{table*}
\centering
{\footnotesize
\begin{tabular}{lccr}
 \hline
  & \textbf{\textit{p}} & \textbf{$\eta^2_p$} & \textbf{Interpretation} \\
 \hline
 \hline

 \textbf{Recall} &  &  &  \\
 \hline
 \hline
fusion & .010 & .035 & Significant \\
visible equalization (RGB) & $1.96 \times 10^{-17}$ & .321 & Highly significant \\
thermal equalization (TH) & $2.52 \times 10^{-27}$ & .467 & Highly significant \\
$fusion \times RGB$ & .225 & .008 & Non-significant \\
$fusion \times TH$ & .044 & .021 & Significant \\
$RGB \times TH$ & .007 & .039 & Significant \\
$fusion \times RGB \times TH$ & .395 & .004 & Non-significant \\
\hline
\hline

\textbf{Precision} &  &  &  \\
\hline
\hline
fusion & .679 & .001 & Non-significant \\
visible equalization (RGB) & $1.27 \times 10^{-4}$ & .076 & Highly significant \\
thermal equalization (TH) & $1.13 \times 10^{-13}$ & .256 & Highly significant \\
$fusion \times RGB$ & .910 & < .001 & Non-significant \\
$fusion \times TH$ & .691 & .001 & Non-significant \\
$RGB \times TH$ & $3.95 \times 10^{-6}$ & .108 & Highly significant \\
$fusion \times RGB \times TH$ & .093 & .015 & Marginally significant \\
\hline
\hline

\textbf{mAP\textsubscript{50}} &  &  &  \\
\hline
\hline
fusion & .002 & .049 & Significant \\
visible equalization (RGB) & $1.89 \times 10^{-21}$ & .384 & Highly significant \\
thermal equalization (TH) & $3.03 \times 10^{-33}$ & .539 & Highly significant \\
$fusion \times RGB$ & .317 & .005 & Non-significant \\
$fusion \times TH$ & .007 & .038 & Significant \\
$RGB \times TH$ & $7.83 \times 10^{-6}$ & .102 & Highly significant \\
$fusion \times RGB \times TH$ & .254 & .007 & Non-significant \\
\hline
\hline

\textbf{mAP\textsubscript{50-95}} &  &  &  \\
\hline
\hline
fusion & .383 & .004 & Non-significant \\
visible equalization (RGB) & $8.77 \times 10^{-9}$ & .163 & Highly significant \\
thermal equalization (TH) & $8.80 \times 10^{-14}$ & .258 & Highly significant \\
$fusion \times RGB$ & .556 & .002 & Non-significant \\
$fusion \times TH$ & .331 & .005 & Non-significant \\
$RGB \times TH$ & $3.67 \times 10^{-4}$ & .066 & Highly significant \\
$fusion \times RGB \times TH$ & .417 & .004 & Non-significant \\
\hline

\end{tabular}
}
\caption{ANOVA results for the LLVIP dataset runs. Both equalizations and their interaction are significant for all outcomes (their interaction for recall only without a correction for the 28 tests), while the interactions with the fusion method are small or non-significant. The $p$-values refer to the probability of obtaining these results were the null hypothesis of no influence of each predictor on the outcome to be true, and they are not corrected for multiple tests.}
\label{tab:ablation_tests:LLVIP}
\end{table*}

The sequential decision analysis was repeated on this ablation, with one sampled run for each of the eight conditions (Appendix~\ref{sec:Appendix:llvip_ablation_trees}). The best configuration is missed in 33\% to 56\% of the simulated paths, depending on the starting point. This is the same range as in the MNIST ablation, although the task, the model, the metric and the factors studied are different. The risk of single-run ablations is therefore not specific to the laboratory use case.

\subsection{Replication across machines}
\label{subsec:cross_machine}
All the results reported so far come from a single workstation. This subsection examines which kinds of results another group can expect to reproduce when it re-runs the released code with the same seeds on different hardware or software. Six of the MNIST conditions (the Simple Perceptron, the Hidden Layer Perceptron, DNN\_6L, CNN\_3L, CNN\_14L and CNN\_14L with a batch size of 10) were re-trained with a common pool of seeds on seven cells, CNN\_14L with a batch size of 10 only on three of them. Each cell is a GPU architecture with a software stack, and together they cover four NVIDIA generations (Pascal, Turing, Ada and Blackwell) and three combinations of \texttt{torch} and CUDA versions, for 5050 runs in total. The weights are initialized on the CPU, so a given seed starts from the same weights in every cell, and training uses deterministic algorithms. The design, the controls and the detailed results are given in Appendix~\ref{sec:Appendix:cross_machine}.

Individual runs do not transfer. Between two different cells, the final weights obtained with the same seed differ in all cases except one: on the T4 GPU, changing the software stack keeps the fully connected models bit-identical. The order between seeds is also lost. For the models other than the Simple Perceptron, the median Spearman correlation between the accuracies of the same seeds in two cells is between 0.04 and 0.19. In addition, between 43\% and 48\% of the pairs of seeds swap their order, close to the 50\% of a random ordering (Table~\ref{tab:cross_machine:summary}). Even with the highest median correlation, 0.19, a seed in the upper half of the runs in one cell falls in the upper half in another with a probability of about 56\% under a normal approximation. As a consequence, the seed that gives the best run is not the same in every cell. The Simple Perceptron marks the limit of this effect: its final weights also differ between architectures, but its accuracy is identical in all the cells.

Distribution-level results do transfer. Across the cells, the mean and the median of every model move by at most 0.05 accuracy points, and its empirical $P_{90}$, the target of Subsection~\ref{subsec:informed_training}, by at most 0.07 points, less than the standard deviation between seeds. For all models except the Hidden Layer Perceptron, these differences between cells are within what seed sampling alone would produce; for the Hidden Layer Perceptron the difference in $P_{90}$ is detectable with 200 seeds per cell, but it stays at 0.07 points. The best run is the least stable of these statistics, with differences of up to 0.12 points between cells. These results agree with the small effect of the type of accelerator on the overall accuracy reported by \citet{zhuang2022randomness}, and extend the analysis to the $P_{90}$ and to the order between seeds. Comparisons through statistics of the distribution of the runs, such as the mean or the $P_{90}$, therefore carry over to other machines, whereas comparisons of single runs or of best results are tied to the environment that produced them. Section~\ref{sec:suggestions} builds on this result when it proposes a statistic for comparisons.

\begin{table*}
\centering
{\footnotesize
\begin{tabular}{lcccccccc}
\hline
 & & & & \multicolumn{3}{c}{\textbf{Range between cells (points)}} & \multicolumn{2}{c}{\textbf{Seed order between cells}} \\
\textbf{Model} & \textbf{Cells} & \textbf{Seeds} & \makecell{\textbf{Seed std.}\\\textbf{dev. (points)}} & \textbf{Mean} & \textbf{$P_{90}$} & \textbf{Best} & \makecell{\textbf{Median}\\\textbf{Spearman}} & \makecell{\textbf{Inverted}\\\textbf{pairs (\%)}} \\
\hline
\hline
Simple Perceptron & 7 & 200 & 0.12 & 0.00 & 0.00 & 0.00 & 1.00 & 0 \\
Hidden Layer Perceptron & 7 & 200 & 0.12 & 0.02 & 0.07 & 0.08 & 0.08 & 47 \\
CNN\_3L & 7 & 100 & 0.04 & 0.01 & 0.02 & 0.05 & 0.19 & 43 \\
DNN\_6L & 7 & 100 & 0.16 & 0.05 & 0.04 & 0.12 & 0.05 & 48 \\
CNN\_14L & 7 & 100 & 0.08 & 0.02 & 0.02 & 0.09 & 0.05 & 48 \\
CNN\_14L (batch size 10) & 3 & 50 & 0.07 & 0.01 & 0.01 & 0.03 & 0.04 & 48 \\
\hline
\end{tabular}
}
\caption{Replication across machines: range between cells of the mean, the empirical $P_{90}$ and the best run of the test accuracy (in percentage points), compared with the standard deviation between seeds within a cell, and agreement of the seed order between cells (median over the pairs of cells of the Spearman correlation, and percentage of pairs of seeds whose order is inverted). Only the seeds trained in every cell are used.}
\label{tab:cross_machine:summary}
\end{table*}

\section{Suggestions}
\label{sec:suggestions}
This section turns these results into three practical suggestions: a statistic for comparing models across studies, a way to decide the number of runs and to strengthen the conclusions drawn from them, and a checklist for reporting the results.
\subsection{Standardizing comparisons}
\label{subsec:standardizing_comparisons}

Comparing models or configurations through a single run, or through the best of a number of runs that differs from one study to another, makes the result of the comparison depend on the runs that happened to be performed. A statistic of the distribution of the runs can offer a standardized basis for comparison that accounts for the inherent variability in training and makes the comparison conditions explicit.

The choice of a statistic to determine the performance of a model should ideally satisfy three conditions: a) it should allow fair comparisons between researchers to develop and test their models, b) it should take into account the variability of the performance metric, and c) it should be simple to calculate and interpret. The first condition refers to the fact that not all teams have the same financial or computational resources to run, say, more than 1000 training runs. The second condition refers to the fact that one distribution may have a smaller mean than another, while at the same time having a greater variability, so great that it can potentially achieve a better performance. The third condition states that such a statistic should be as simple to calculate and interpret as possible.

The percentile is one statistic that satisfies all three conditions: the value it estimates does not depend on the number of runs, so teams with different resources estimate the same quantity, although with a precision that grows with the number of runs (Subsection~\ref{subsec:strengthening_conclusions}), and with few runs a fitted distribution approximates it better than the empirical percentile (Table~\ref{tab:standardizing:statistics}); it takes into account the performance variability; and it is easy to calculate and interpret. The percentile recommended is the 90th ($P_{90}$), as it is strict enough to be a demanding target, and lenient enough to be feasible to obtain. It thus plays two roles: as a statistic, it is estimated from the runs of each model and used to compare them, and as a target, it is the value that a new run exceeds with a probability of 10\%. The $P_{90}$ can be estimated from the observed runs (empirical percentile) or from a normal distribution fitted to them; with the sample sizes of this study both give close values (99.56\% and 99.57\% for CNN\_14L), and the fraction of runs above the fitted one is close to 10\% in the MNIST configurations (Appendix~\ref{sec:Appendix:data_precheck}). Each table and figure states which one it uses.

This connects with the comparison of VT and VTHS without equalization in Subsection~\ref{subsec:replication_comparison}. As shown there, the best result of a set of runs grows with the number of runs, and faster for models with a larger dispersion, so a comparison based on it changes with the resources of each team, whereas the mean leaves out the dispersion. One way to address the first problem is to report the expected best result as a function of the budget \citep{dodge2019show}, which gives a curve for each model. The $P_{90}$ offers a simpler alternative, with a single value that can be listed in a table. The value that the $P_{90}$ estimates, like that of the mean, does not depend on the number of runs, and it takes into account both the central value and the dispersion of the distribution. In that example, the larger dispersion of VTHS narrows its gap with VT from 0.49 points in the mean to 0.26 points in the $P_{90}$ (96.94\% against 97.20\%), and VT remains the better option. In the LLVIP ablation of Figure~\ref{fig:ablation_tests:llvip_equalization_map50}, the $P_{90}$ even changes the order given by the mean: VTHS without equalization has a slightly lower mean mAP\textsubscript{50} than VT with combined equalization (96.09\% against 96.12\%) but a larger standard deviation (0.66 against 0.35 points). As a result, it reaches a higher $P_{90}$ (96.94\% against 96.57\%) and a higher best result (96.98\% against 96.84\%). A ranking based on the mean would place VT first, even though VTHS is the one that can reach higher.

Table~\ref{tab:standardizing:statistics} compares these statistics on the runs of this study. From 3 to 50 runs, the expected best result grows by 1.23 standard deviations, whereas the $P_{90}$ of a fitted normal distribution changes by 0.16. The best result depends on the dispersion, but it does not measure it, as the percentile at which it falls is neither fixed nor known. The best of $N$ runs lies on average at the percentile $100N/(N+1)$, the 75th with three runs and the 98th with 50, and with three runs it can fall anywhere between the 37th and the 98th (90\% of the cases). The consequence can be seen when two groups have different resources. On LLVIP without equalization, where VT is the better option, a group with three runs of each method would place VTHS ahead in 29\% of the cases according to the best result. If VTHS is given 20 runs and VT keeps three, this happens in 54\% of the cases, only because of the additional runs. With the fitted $P_{90}$, the percentage stays at 33\% and 30\%. The empirical $P_{90}$ still changes with the number of runs when there are few of them. The fitted one changes less, although its standard error is somewhat larger (0.57 against 0.51 with five runs). The mean is the most precise of these statistics and remains the natural choice to decide which model is better on average, which is why the checklist of Subsection~\ref{subsec:reporting_checklist} asks for both. The $P_{90}$ answers a different question, how high a model can be expected to reach, without rewarding the number of attempts.

\begin{table}
\centering
{\footnotesize
\setlength{\tabcolsep}{2pt}
\begin{tabular}{lccccc}
\hline
\textbf{Statistic} & \textbf{Spread} & \textbf{Percentile} & \makecell{\textbf{Change}\\\textbf{(3 to 50)}} & \makecell{\textbf{SE}\\\textbf{(5 runs)}} & \makecell{\textbf{VTHS}\\\textbf{ahead (\%)}} \\
\hline
\hline
Mean & No & Center & 0.00 & 0.45 & 15 / 6 \\
Best result & No & 75th--98th & 1.23 & 0.60 & 29 / 54 \\
Empirical $P_{90}$ & Yes & 90th & 0.51 & 0.51 & 22 / 48 \\
Fitted $P_{90}$ & Yes & 90th & 0.16 & 0.57 & 33 / 30 \\
\hline
\end{tabular}
}
\caption{Comparison of statistics to summarize the runs of a model, estimated via Bootstrap: whether it takes into account the spread of the runs, position of the distribution that it estimates (for the best result, its average percentile with 3 and with 50 runs), change of its expected value from 3 to 50 runs and standard error (SE) with five runs (both in standard deviations between runs, averaged over the eight MNIST models), and percentage of cases in which VTHS is placed ahead of VT on LLVIP when VTHS has 3 / 20 runs and VT has three.}
\label{tab:standardizing:statistics}
\end{table}

\begin{figure}
\centering
  \centering
  \includegraphics[width=.99\linewidth]{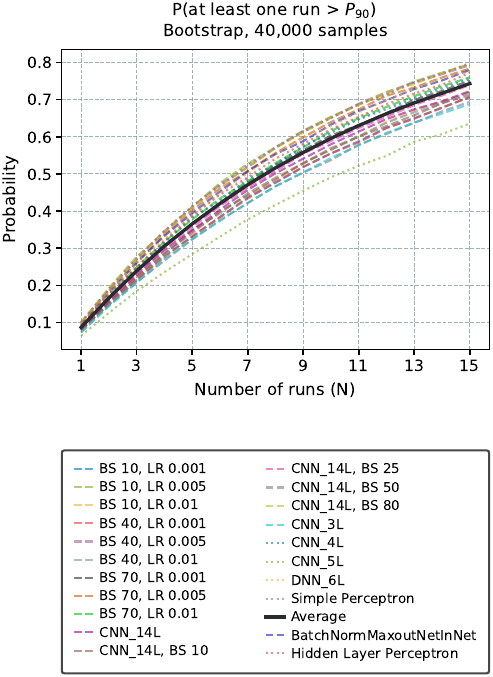}
  \caption{Probability of reaching \( P_{90} \) performance threshold by at least one of the training runs (sample size) for each MNIST configuration evaluated on accuracy, with the empirical $P_{90}$ of the runs. Estimates obtained via Bootstrap resampling ($4\times10^{4}$ resamples).}
  \label{fig:standarizing_comparisons:sampling_probability_p90:bootstrap}
\end{figure}

To illustrate our reasoning, Figure~\ref{fig:standarizing_comparisons:sampling_probability_p90:bootstrap} shows the probability, calculated via Bootstrap, of reaching the target performance percentile for each MNIST configuration, according to the number of training runs (on the x axis). It can be observed that a large number of training runs is not required to obtain a reasonable probability of observing at least one value above the $P_{90}$: with only seven training runs, the probability of achieving this target accuracy is, on average across the MNIST configurations, nearly 50\%. For an exact percentile, each run stays at or below the $P_X$ with a probability of $X/100$, so the probability that at least one of $N$ runs exceeds it is

\begin{equation}
    P(\text{at least one run above } P_X) = 1-\left(\dfrac{X}{100}\right)^{N},
    \label{eq:standardizing:percentile_probability}
\end{equation}
\noindent
which gives 52\% for the $P_{90}$ and seven runs. The estimate from the runs is slightly lower, as the runs tied at the percentile do not exceed it. Appendix~\ref{sec:Appendix:standardizing_comparisons} gives the Monte Carlo estimates and the same probabilities for the YOLOv8 conditions.

\begin{figure}
  \centering
  \includegraphics[width=0.99\linewidth]{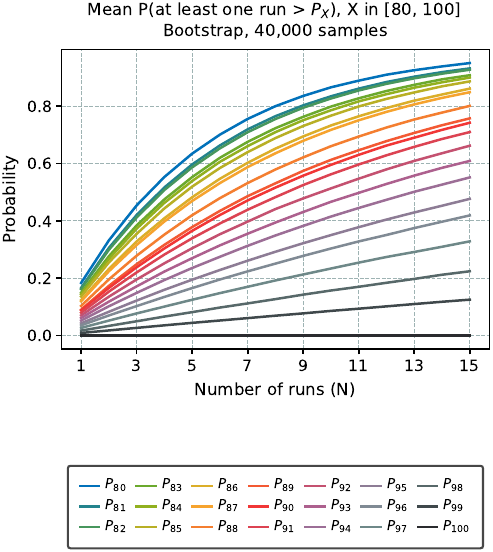}
  \caption{Mean probability, over the MNIST configurations of Figure~\ref{fig:standarizing_comparisons:sampling_probability_p90:bootstrap}, of reaching the \( P_{X} \) performance threshold with at least one of the training runs (sample size), for each percentile X. Estimates obtained via Bootstrap resampling ($4\times10^{4}$ resamples).}
    \label{fig:standarizing_comparisons:sampling_probability_p[80, 100]_bootstrap}
\end{figure}

Figures~\ref{fig:standarizing_comparisons:sampling_probability_p[80, 100]_bootstrap} and \ref{fig:standarizing_comparisons:sampling_probability_yolo_p[80, 100]:montecarlo} follow this reasoning for a range of percentiles, averaging the probability estimates across the MNIST configurations (accuracy) and across the YOLOv8 conditions (one panel for each metric). For YOLOv8, with fewer runs per condition, the Monte Carlo estimates are shown. An 80th-percentile target is easier to reach than a 90th-percentile one, as it requires fewer runs, but a 95th-percentile target does not require an excessive number of runs either. With 13 runs, the probability of observing at least one value above the $P_{95}$ is about 43\% for MNIST (49\% for an exact percentile, from Equation~\ref{eq:standardizing:percentile_probability}), and it is still about 20\% for the $P_{98}$ (23\%).

Higher percentiles are, however, harder to estimate and to reproduce. Fewer runs fall above them, so the same number of runs estimates them less precisely. They also depend more on the shape of the upper tail: in the MNIST models, the fitted normal distribution follows the data up to about the $P_{90}$, but not further (Subsection~\ref{subsec:Methodology:data_precheck}), and in the replication across machines the transfer probabilities of the $P_{95}$ and the $P_{99}$ are lower, in median, than that of the $P_{90}$ (Appendix~\ref{sec:Appendix:cross_machine}). The shape of the tail can also affect the comparisons: for classical classifiers, \citet{turan2026generalization} found that the three best models almost always changed between the mean plus two standard deviations and the empirical 0.975 quantile. For a normal distribution, both are close to the $P_{98}$, and with a few tens of runs or fewer, an empirical percentile that high is practically the best result. In costly tasks, a target such as the $P_{98}$ may be out of reach in practice: with five runs, the probability of exceeding it at least once is below 10\%. The $P_{90}$ is thus a compromise between a demanding target and a statistic that can be estimated and reproduced with the number of runs that most studies can afford.

\begin{figure*}
\centering
\begin{subfigure}{0.49\linewidth}
  \centering
  \includegraphics[width=\linewidth]{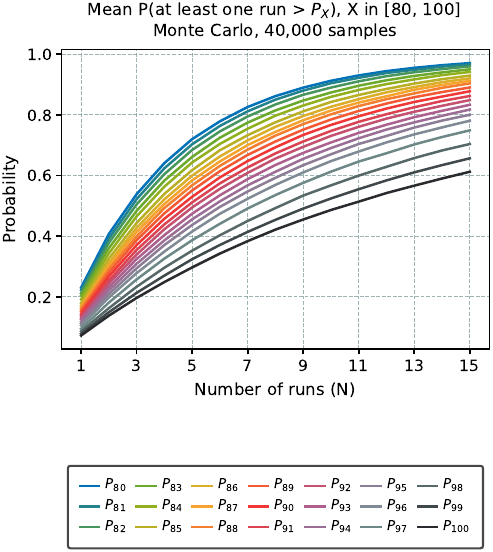}
  \subcaption{}
  \label{fig:standarizing_comparisons:sampling_probability_yolo_mAP50_p[80, 100]:montecarlo}
\end{subfigure}
\hfill
\begin{subfigure}{0.49\linewidth}
  \centering
  \includegraphics[width=\linewidth]{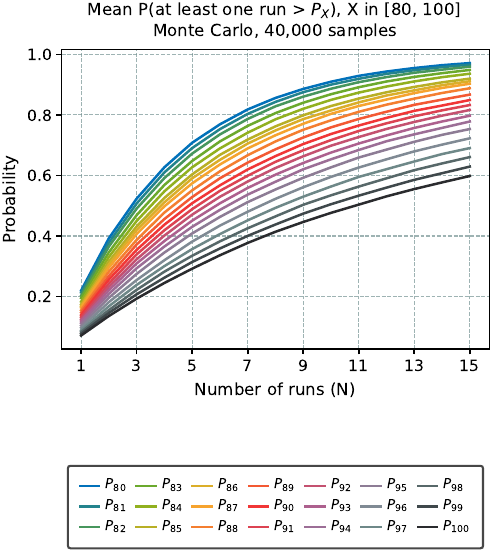}
  \subcaption{}
  \label{fig:standarizing_comparisons:sampling_probability_yolo_mAP50-95_p[80, 100]:montecarlo}
\end{subfigure}
\caption{Mean probability of reaching the \( P_{X} \) performance threshold by at least one of the training runs for the YOLOv8 conditions evaluated on \textbf{(a)} mAP\textsubscript{50} and \textbf{(b)} mAP\textsubscript{50-95}. Estimates obtained via Monte Carlo simulations ($4\times10^{4}$ samples).}
\label{fig:standarizing_comparisons:sampling_probability_yolo_p[80, 100]:montecarlo}
\end{figure*}

\subsection{Strengthening the conclusions}
\label{subsec:strengthening_conclusions}

\begin{sidewaysfigure*}
  \centering
  \begin{subfigure}{0.3\linewidth}
    \centering
    \includegraphics[width=\linewidth]{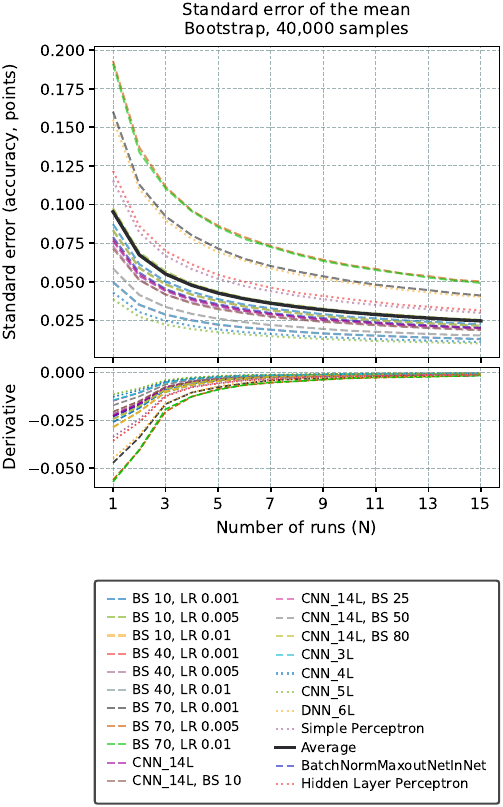}
    \subcaption{}
    \label{fig:strengthening_conclusions:sampling_error_mean:accuracy:bootstrap}
  \end{subfigure}
  \begin{subfigure}{0.33\linewidth}
    \centering
    \includegraphics[width=\linewidth]{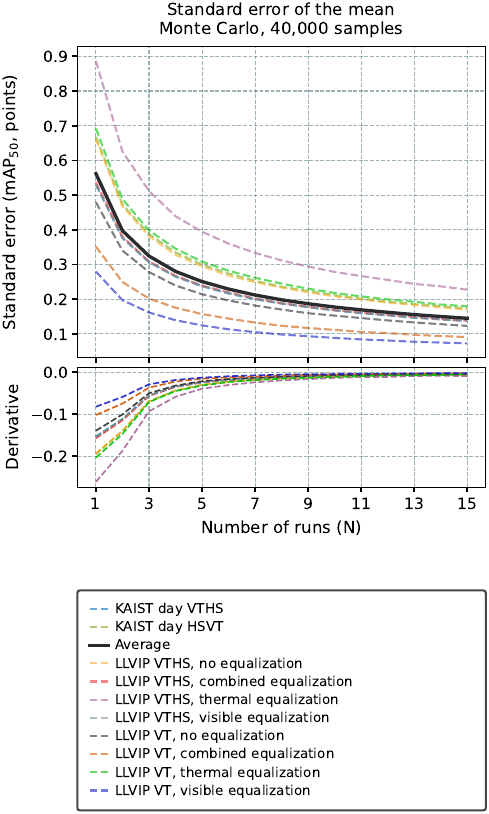}
    \subcaption{}
    \label{fig:strengthening_conclusions:sampling_error_mean:map50:montecarlo}
  \end{subfigure}
  \begin{subfigure}{0.33\linewidth}
    \centering
    \includegraphics[width=\linewidth]{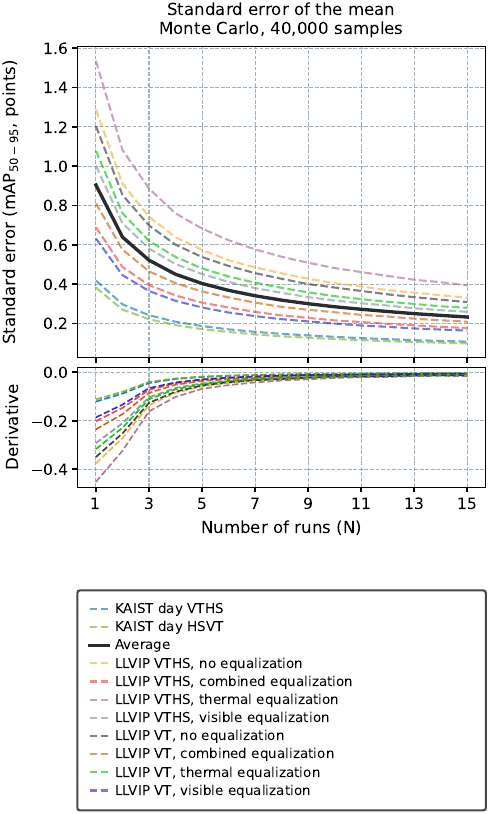}
    \subcaption{}
    \label{fig:strengthening_conclusions:sampling_error_mean:map5095:montecarlo}
  \end{subfigure}
  \caption{Standard error of the mean vs.\ sample size. All individual traces are shown for completeness; the primary focus is the aggregated trend, highlighted by the mean.
    \textbf{(a)} Bootstrap estimate for the accuracy of the MNIST configurations;
    \textbf{(b)} Monte Carlo estimate for the mAP\textsubscript{50} of the YOLOv8 conditions on KAIST and LLVIP;
    \textbf{(c)} Monte Carlo estimate for the mAP\textsubscript{50-95} of the same conditions.}
  \label{fig:strengthening_conclusions:sampling_error_mean}
\end{sidewaysfigure*}

While exhaustive variance analysis is often infeasible for large-scale models due to computational
constraints, our results show that even a limited number of repetitions can provide valuable
insights. The sampling error can be estimated through the standard error of the mean, which decreases
rapidly as the sample size increases, as shown in Equation~\ref{eq:methodology:sampling_error}.

\begin{equation}
    \text{SE}(\bar{x}) = \dfrac{\sigma}{\sqrt{n}}
    \label{eq:methodology:sampling_error}
\end{equation}
\noindent
where $\sigma$ is the data standard deviation and $n$ is the sample size. This expression holds for the mean; other statistics, such as the variance, have their own standard error. In most cases, as depicted in
Figure~\ref{fig:strengthening_conclusions:sampling_error_mean},
a good estimation can be obtained with a relatively small number of runs. It can be observed that, with only three runs, the standard error decreases by around 42\%, and with five runs by around 55\%, with respect to a single run. This decrease can help to decide the number of runs that is feasible in each case.

For the $P_{90}$ proposed in Subsection~\ref{subsec:standardizing_comparisons}, the standard error under normality is about 1.35 times that of the mean, and it decreases at the same rate with the number of runs. The factor follows from the expression that \citet{bland1986statistical} give for the limits of agreement between two measurement methods, $\bar{d} \pm 2s$, with $z_{0.9} \approx 1.28$ in place of 2, and in the runs of this study the Bootstrap gives similar or lower values. With few runs, the fitted $P_{90}$ is also preferable to the empirical one: with five runs, the empirical one falls about a third of a standard deviation below the value of the whole distribution, and the fitted one about a tenth.

When the runs are meant to compare two conditions, the same reasoning gives the number of runs needed to defend a difference. With a two-sample comparison at the 5\% level and a power of 80\%, resolving a difference $\Delta$ between two conditions with a similar standard deviation $\sigma$ requires about $N \approx 2\sigma^2 (z_{0.975} + z_{0.80})^2 / \Delta^2 \approx 15.7\,\sigma^2/\Delta^2$ runs per condition: 16 runs for a difference of one standard deviation and 63 for half of it. Conversely, $N$ runs resolve about $\sqrt{15.7/N}$ standard deviations. Unlike the search for a better run of a single model in Subsection~\ref{subsec:informed_training}, this number is better fixed before the comparison, as adding runs until a difference appears makes a false one more likely, a threat to conclusion validity \citep[pp.~132--133]{wohlin2024experimentation}.

The data and tests of this section can also be inspected with the MLV Tools viewer \citep{heredia2026mlv_tools}. The analyses recommended here are also implemented in the open-source Python library tetera \citep{heredia2026tetera}, so that they can be applied to other models and datasets.

\subsection{Reporting checklist}
\label{subsec:reporting_checklist}

To operationalize these suggestions, we propose a practical checklist for reporting experimental results in machine learning, which can help to reduce the threats to the validity of a study discussed in Section~\ref{sec:discussion}:

\begin{itemize}
	\item Report the mean and standard deviation (or confidence intervals) and the $P_{90}$, stating whether it is empirical or from a fitted distribution (Subsection~\ref{subsec:standardizing_comparisons}), as well as the best outcome, of performance metrics over multiple runs.
	\item Clearly state the number of repetitions and the randomization protocol that has been used during the experiments (e.g., seed management), including which sources of randomness the seed controls (initialization, data order, augmentation).
	\item Provide graphical summaries (histograms, boxplots) of the distribution of results.
	\item Document all relevant experimental conditions, including hardware, software versions and data splits, and make code and configuration files publicly available whenever possible.
\end{itemize}

As a step toward standardization, Tables~\ref{tab:improving_replicability:example:map50} and~\ref{tab:improving_replicability:example:all_p_90} present a possible format for results tables, with these statistics and the number of runs for each metric and model. More detailed results could be provided as supplementary materials to a given paper. This format, although somewhat more verbose than a table with a single value per model, enables readers to quickly assess both central tendency and variability, and to compare results across studies with greater confidence.

\begin{table*}
    \small
    \centering
    \begin{tabular}{lccccc}
    \hline
    \textbf{Model} & \textbf{Best (\%)} & \textbf{N} & \textbf{Mean (\%)} & \textbf{Std. Dev. (\%)} & \textbf{$P_{90}$ (\%)} \\
    \hline
    \hline
    VTHS day (KAIST) & 74.694 & 39 & 73.662 & 0.531 & 74.342 \\
    HSVT day (KAIST) & 71.694 & 35 & 70.713 & 0.669 & 71.571 \\
    \hline
    \hline
    VT (LLVIP) & 97.380 & 28 & 96.582 & 0.480 & 97.198 \\
    VTHS (LLVIP) & 96.983 & 20 & 96.095 & 0.660 & 96.941 \\
    \hline
    \end{tabular}
    \caption{Example of single detailed metric reporting with the YOLOv8 training runs of Subsection~\ref{subsec:replication_comparison} (KAIST daylight images and LLVIP without equalization): for the mAP\textsubscript{50} metric, the best result obtained, the number of runs (N), the mean and standard deviation of the distribution, and the $P_{90}$ value as comparison reference, computed as the 90th percentile of a normal distribution fitted to the runs.}
    \label{tab:improving_replicability:example:map50}
\end{table*}

\begin{table*}
    \small
    \centering
    \begin{tabular}{lcccc}
    \hline
    \textbf{Model} & \textbf{$P_{90}$ P (\%)} & \textbf{$P_{90}$ R (\%)} & \textbf{$P_{90}$ mAP\textsubscript{50} (\%)} & \textbf{$P_{90}$ mAP\textsubscript{50-95} (\%)} \\
    \hline
    \hline
    VTHS day (KAIST) & 76.131 & 68.800 & 74.342 & 32.679 \\
    HSVT day (KAIST) & 73.674 & 65.875 & 71.571 & 29.294 \\
    \hline
    \hline
    VT (LLVIP) & 97.371 & 92.457 & 97.198 & 67.526 \\
    VTHS (LLVIP) & 96.444 & 92.100 & 96.941 & 67.579 \\
    \hline
    \end{tabular}
    \caption{Example of compact multi-metric reporting based on the same YOLOv8 training runs as Table~\ref{tab:improving_replicability:example:map50}, reporting $P_{90}$ for all metrics.}
    \label{tab:improving_replicability:example:all_p_90}
\end{table*}

\section{Discussion}
\label{sec:discussion}
The results of this study give a measure of a risk that is well known but seldom quantified. When the distributions of the runs overlapped, decisions based on single runs were wrong in between about 20\% and 56\% of the simulations, from the comparison of two models to the sequential ablations of both use cases. They support approaching neural network evaluation as a measurement process, in which variance and reliability are as important as the mean value or a single best-performance value. The graphical and statistical methods used here were useful both for interpreting results and for planning experiments, as they estimate the likelihood of achieving better outcomes and the risk of misranking models. The ablation study suggests that the same applies to the design process. The consistency of the seeds across conditions is near zero: a seed that performs well in one condition does not necessarily perform well in others, so controlling the seed does not remove the variance-related issues of a comparison. Interactions between hyperparameters were significant both in the MNIST ablation and between the two equalizations of the LLVIP one. They mean that the best value of one factor depends on the others, which a sequential optimization can miss, so their absence is better tested than assumed (Subsection~\ref{subsec:ablation_tests}). Ablation tests and hyperparameter tuning can therefore benefit from pursuing the optimization of the result while also understanding, and reporting, the variance and reliability of each design choice.

The problems studied in this paper can also be placed in the four types of validity used in experimental methodology \citep[pp.~129--130]{wohlin2024experimentation}. Besides conclusion validity, introduced in Section~\ref{sec:introduction}, internal validity asks whether a difference can be attributed to the condition and not to another factor, construct validity whether the reported value measures what it is meant to measure, and external validity how far the conclusion generalizes, which the limitations of Subsection~\ref{subsec:limitations} address. Most of the results of this paper concern conclusion validity. A single run does not meet the reliability of measures, as another seed or another machine gives another result (Subsections~\ref{subsec:replication_comparison} and~\ref{subsec:cross_machine}). Choosing the best of several conditions from single runs, as in the sequential ablation of Subsection~\ref{subsec:ablation_tests}, multiplies the comparisons, and with them the probability of a difference that is due to chance alone, which is the error-rate part of the threat of fishing and the error rate \citep[pp.~132--133]{wohlin2024experimentation}. A small number of runs also limits the statistical power to separate close conditions \citep[p.~131]{wohlin2024experimentation}, as quantified in Subsection~\ref{subsec:strengthening_conclusions}. The $P_{90}$ also has a construct side: a best result that grows with the number of runs measures both the model and the number of attempts, and fixing the statistic before comparing defines what being ``better'' means \citep[p.~136]{wohlin2024experimentation}. Internal validity is supported by the common rule of all conditions and by the readouts at other epochs discussed below. The checklist of Subsection~\ref{subsec:reporting_checklist} gathers the practices that respond to these threats, including the documentation of the experimental environment, which the same framework highlights as the most important way to evaluate the applicability of a result in a specific context \citep[p.~138]{wohlin2024experimentation}.

According to a review of 400 papers from the International Joint Conference on Artificial Intelligence (IJCAI) and the Association for the Advancement of Artificial Intelligence (AAAI) conferences \citep{gundersen2018state}, only between 6\% and 8\% of the empirical papers share their experiment or method code, 27\% document their hardware specifications, and 31\% do not describe their experiment setup, including hyperparameters. The results of this study suggest that the number of runs and the seed protocol are also needed to interpret any reported value. When studies report only single-run results or omit measures of variability, it becomes difficult to perform systematic reviews, and the scientific community may draw misleading conclusions about the relative performance of models. Failing to report variability and uncertainty may also weaken the reliability of results, which gives reporting an ethical side in high-stakes applications such as healthcare, autonomous systems or criminal justice. Sharing code, datasets and the decisions taken across model training, test and validation could help to address these issues, for instance in open science repositories such as OpenML \citep{vanschoren2014openml}, a collaborative platform to encourage open science practices in machine learning, or in general-purpose archives such as Zenodo, where the code and the per-run results of this study are deposited \citep{heredia2026code_mnist, heredia2026pertrial_mnist}.

The replication across machines (Subsection~\ref{subsec:cross_machine}) adds a practical side to the comparability between studies. As only distribution-level statistics were reproduced in the MNIST models when the same code and seeds were re-run on other machines, comparisons between studies are better based on them than on single or best runs.

The conclusions were also checked against the epoch at which each run is read. At the eleventh epoch, which the patience guarantees for every run and which is not chosen on the test set, the best cell of the ablation is the same and single runs miss it more often, although some models change their order. At the last epoch some values change, by an amount that depends on the condition, and the conclusions hold, including the best cell of the ablation, its near-zero ICC and the direction of the YOLOv8 comparisons (Appendix~\ref{sec:Appendix:sensitivity}). Part of the batch-size effect may also come from the stopping rule itself. Each epoch passes all the training images through the network, but in a number of weight updates inversely proportional to the batch size, so a patience counted in epochs gives batch size 10 seven times more updates per window than batch size 70. The effect reported here is therefore that of the batch size under this stopping rule.

\subsection{Future directions}

Looking ahead, these insights suggest several avenues for future research:

\begin{itemize}
    \item \textbf{Automated variance analysis tools}: Extending the available visualization tools \citep{heredia2026mlv_tools} so that they compute and report variance
	metrics automatically alongside standard performance measures could facilitate the adoption of these practices.

    \item \textbf{Domain extension}: While this study focused on image classification and object detection, 
	the same principles are expected to apply to other domains such as natural language processing, reinforcement learning, 
	and time series forecasting.

    \item \textbf{Hardware and environment variance}: Extending the replication across machines to larger models such as YOLOv8, to CPU \textit{vs.}~GPU comparisons and to non-deterministic training settings is an important area for future work.
\end{itemize}

\FloatBarrier

\section{Conclusions}
\label{sec:conclusion}
This study measured how often the variability between training runs leads to wrong decisions when neural networks are compared and designed. Sequential ablation studies with one run per configuration missed the best one in 33\% to 56\% of the simulated cases, depending on the starting point, both in image classification on MNIST and in object detection on LLVIP. Analyzing the distribution of the runs, and not only the best result, helps to draw robust conclusions both in simple use cases and in real scenarios with computationally expensive models.

The distribution of the results supports informed training decisions. Distribution plots and Monte Carlo and Bootstrap simulations estimate the probability of improving with additional runs, and as the standard error decreases rapidly with the sample size, reliable estimates of the mean can be obtained with relatively few runs. When performance distributions overlap, the probability of misranking models based on single runs can be notable. Comparing the best result of several runs does not always reduce this risk, whereas comparing the mean of the runs does. The $P_{90}$ of the runs takes into account both the central value and the dispersion, estimates a value that does not depend on the number of runs, and is proposed as the reference for comparisons.

In ablation studies, controlling the seed does not prevent these errors, as the low intraclass correlation coefficient indicates. For the same reason, sharing the seeds between conditions hardly made the comparisons more precise in the ablation studied. Significant interactions between hyperparameters, also present between the two equalizations of the LLVIP ablation, mean that the best value of one factor depends on the others. Finally, distribution-level statistics such as the mean and the $P_{90}$ are reproduced across GPU architectures and software stacks, whereas single runs, and the seed that gives the best run, are not.

\subsection{Limitations}
\label{subsec:limitations}

The analysis covers three datasets and a set of models made up mainly of convolutional networks, and other domains remain for future research. However, the underlying uncertainty and the need for variance analysis are general concerns, and the results show that this uncertainty cannot be assumed to be negligible. The normal distribution is used as an approximation (Subsection~\ref{subsec:Methodology:data_precheck}). Its departures from the data, mainly a lower tail, barely move the 90th percentile, the statistic proposed for comparisons. Further into the upper tail, they make the Monte Carlo estimates for the best of several runs less exact, so the Bootstrap is reported next to them. The approximation may also not hold for models with highly non-convex loss landscapes or for metrics that take only a few distinct values. The smaller number of YOLOv8 runs, limited by their computational cost, the omission of dropout in all but one model and the fixed data order of the ablation are a trade-off between types of validity. The control and the number of runs of the MNIST experiments strengthen the conclusions within the laboratory use case at the expense of their generalization \citep[pp.~138--139]{wohlin2024experimentation}, which the YOLOv8 runs, with their data augmentation and the random draws of their data loader, help to check. The conclusions also hold when the runs are read at their last epoch or at the eleventh one, common to all of them, and a patience longer than 10 epochs could raise some of the results (Appendix~\ref{sec:Appendix:sensitivity}). The replication across machines covers the MNIST models trained with deterministic algorithms, and its bound should not be extrapolated to models with much wider distributions of results.

Within this scope, we believe that the core message, that decisions based on single runs carry a risk that can be measured and reduced with a few repetitions, is broadly applicable, and that the approach presented here, with the released code and data, can be adapted to other contexts.

\section*{Funding}
\begin{sloppypar}
This research work is part of the project PID2023-149575OB-I00 funded by FEDER, UE and MICIU/AEI/\allowbreak 10.13039/\allowbreak 501100011033. It is also part of the project CIPROM/\allowbreak 2024/\allowbreak 8, funded by Generalitat Valenciana, Conselleria d'Educació, Cultura, Universitats i Ocupació (program PROMETEO 2025). The funding sources had no involvement in the study design, in the collection, analysis and interpretation of data, in the writing of the report, or in the decision to submit the article for publication.
\end{sloppypar}

\section*{Declaration of competing interest}
The authors declare that they have no known competing financial interests or personal relationships that could have appeared to influence the work reported in this paper.

\section*{Data availability}

The code and scripts used to generate the experimental results reported in this study are publicly available at \url{https://github.com/enheragu/mnist-learning-playground} (MNIST classification experiments, replication across machines and analysis of the results) and \url{https://github.com/enheragu/yolo_test_utils} (KAIST and LLVIP object detection experiments), with the YOLOv8 fork at \url{https://github.com/enheragu/ultralytics_yolov8}. The code of mnist-learning-playground is archived in Zenodo as release v1.1.0 at \url{https://doi.org/10.5281/zenodo.25561634}~\citep{heredia2026code_mnist}. The per-run results of all the experiments are deposited in Zenodo at \url{https://doi.org/10.5281/zenodo.23977922}~\citep{heredia2026pertrial_mnist}, with the per-epoch curves from which the readouts of Appendix~\ref{sec:Appendix:sensitivity} can be recomputed. The code of the interactive visualization tool is available at \url{https://github.com/enheragu/mlv-tools} and in \citet{heredia2026mlv_tools}.

\printcredits

\section*{Declaration of generative AI and AI-assisted technologies in the manuscript preparation process}
During the preparation of this work the authors used an AI assistant (Claude, Anthropic) for language editing and stylistic revision of the manuscript, for checking the consistency of the reported figures against the data and code, and for verifying bibliographic metadata. After using this tool, the authors reviewed and edited the content as needed and take full responsibility for the content of the published article.

\newpage
\appendix
\makeatletter
\let\cas@seccntformat\@seccntformat
\def\appx@section{Appendix~}
\def\@seccntformat#1{\csname appx@#1\endcsname\cas@seccntformat{#1}}
\makeatother
\setcounter{figure}{0}
\setcounter{table}{0}
\setcounter{equation}{0}
\renewcommand{\thefigure}{\thesection.\arabic{figure}}
\renewcommand{\thetable}{\thesection.\arabic{table}}
\renewcommand{\theequation}{\thesection.\arabic{equation}}
\section{Additional analyses}
\label{sec:appendix}
\FloatBarrier

\subsection{Amplitude dependencies}
\label{sec:Appendix:amplitude_deps}

The variability observed in the evaluation results of each model may be influenced by multiple factors, including data characteristics, the training process, and the model architecture itself. In the present experiments, where data and other external sources of variation are controlled, the only factor that differs across runs is the random seed, which sets the initialization (and, in the main runs, the order of the training data). Under these conditions, it is reasonable to hypothesize that model size, measured as the number of trainable parameters, could be related to the observed variance in performance.

\begin{figure*}
\centering
    \begin{subfigure}{0.49\linewidth}
      \includegraphics[width=1\linewidth]{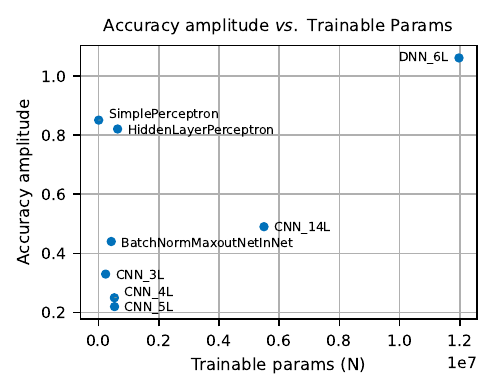}
      \subcaption{}
        \label{fig:appendix:amplitude_relation_mnist}
    \end{subfigure}
    \begin{subfigure}{0.49\linewidth}    
        \includegraphics[width=1\linewidth]{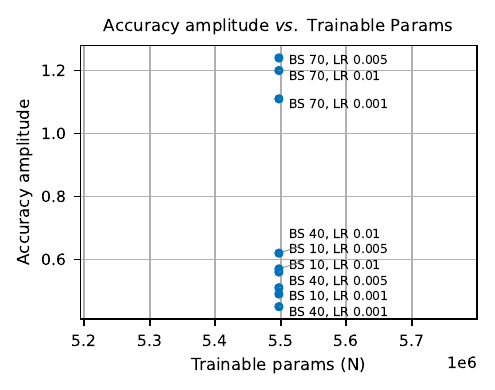}
        \subcaption{}
        \label{fig:appendix:amplitude_relation_ablation}
    \end{subfigure}
    \caption{Amplitude of the results against number of trainable parameters. \textbf{(a)} The MNIST models and \textbf{(b)} based on the model with different hyperparameter combinations of the ablation study.} 
    \label{fig:appendix:amplitude_relation}
\end{figure*}

To quantify this variability, we define the amplitude as the range of the results, i.e., the difference between the maximum and minimum performance values obtained across multiple runs. As the range grows with the number of runs, it is compared here between models with the same number of runs (nearly the same in the ablation). However, as illustrated in Figure~\ref{fig:appendix:amplitude_relation}, which plots the number of trainable parameters against the amplitude of the results, no consistent relationship is observed. This suggests that model size alone does not explain the variability across repeated runs with different seeds. Furthermore, Figure~\ref{fig:appendix:amplitude_relation_ablation} reinforces this observation, as all experiments use the same model while still exhibiting considerable differences in amplitude.

\subsection{Bootstrap and Monte Carlo repetitions}
\label{sec:Appendix:bmc_repetitions}

To validate the effectiveness of both methods (Bootstrap and Monte Carlo) in estimating statistical measures (mean and standard deviation), their estimation error with respect to real data was evaluated. Data from four CNN models (CNN\_3L, CNN\_4L, CNN\_5L, CNN\_14L) previously introduced in Section~\ref{sec:Methodology} were used, performing 100 repetitions of estimation for each number of resamples. The resulting combined tables show, for each number of resamples, the range (min-max) of errors observed across the four models, allowing identification of which method exhibits better precision at each number of resamples. Table~\ref{tab:montecarlo_estimation_error_(min-max)_accumulated} shows the results based on the Monte Carlo approach. As can be observed, the estimation error of both the mean and the standard deviation at $4 \times 10^4$ resamples is negligible. The same happens with the Bootstrap approach, as can be observed in Table~\ref{tab:bootstrap_estimation_error_(min-max)_accumulated}.

\begin{table*}[hb]
\centering
\footnotesize
\begin{tabular}{rcc}
\hline
\textbf{Resamples} & \makecell{\textbf{Monte Carlo Mean Error}\\\textbf{(min-max)}}   & \makecell{\textbf{Monte Carlo Std Error}\\\textbf{(min-max)}}   \\
\hline
\hline
100 & 0.00317791 - 0.00661695           & 0.00234311 - 0.00405149          \\
400 & 0.00143765 - 0.00286950           & 0.00096964 - 0.00200684          \\
800 & 0.00116457 - 0.00208072           & 0.00077567 - 0.00150083          \\
1600 & 0.00075552 - 0.00127471           & 0.00054047 - 0.00108329          \\
5000 & 0.00041873 - 0.00071226           & 0.00028827 - 0.00055860          \\
10000 & 0.00027841 - 0.00055018           & 0.00021656 - 0.00046136          \\
20000 & 0.00022574 - 0.00041560           & 0.00016419 - 0.00031109          \\
40000 & 0.00015189 - 0.00027035           & 0.00009250 - 0.00022150          \\
60000 & 0.00013021 - 0.00029325           & 0.00009219 - 0.00017944          \\
100000 & 0.00010013 - 0.00020999           & 0.00006640 - 0.00012825          \\
\hline
\end{tabular}
\captionsetup{justification=centering}
\caption{Monte Carlo estimation error (minimum and maximum over the four CNN models) for each number of resamples.}
\label{tab:montecarlo_estimation_error_(min-max)_accumulated}
\end{table*}

\begin{table*}
\centering
\footnotesize
\begin{tabular}{rcc}
\hline
\textbf{Resamples} & \makecell{\textbf{Bootstrap Mean Error}\\\textbf{(min-max)}}   & \makecell{\textbf{Bootstrap Std Error}\\\textbf{(min-max)}}   \\
\hline
\hline
100 & 0.00306300 - 0.00559000          & 0.00206313 - 0.00614539         \\
400 & 0.00158925 - 0.00277875          & 0.00117383 - 0.00294004         \\
800 & 0.00115988 - 0.00217425          & 0.00073336 - 0.00192868         \\
1600 & 0.00076931 - 0.00133712          & 0.00052806 - 0.00151432         \\
5000 & 0.00044790 - 0.00085596          & 0.00030650 - 0.00065078         \\
10000 & 0.00033144 - 0.00066110          & 0.00021940 - 0.00062800         \\
20000 & 0.00019494 - 0.00046520          & 0.00014740 - 0.00043445         \\
40000 & 0.00014305 - 0.00027263          & 0.00010000 - 0.00032536         \\
60000 & 0.00012300 - 0.00023815          & 0.00009310 - 0.00024871         \\
100000 & 0.00010206 - 0.00019516          & 0.00006366 - 0.00016445         \\
\hline
\end{tabular}
\captionsetup{justification=centering}
\caption{Bootstrap estimation error (minimum and maximum over the four CNN models) for each number of resamples.}
\label{tab:bootstrap_estimation_error_(min-max)_accumulated}
\end{table*}

\subsection{Data pre-checks}
\label{sec:Appendix:data_precheck}

Table~\ref{tab:accuracy_normality_test} shows the results of the normality tests for the accuracy metrics of the eight MNIST models. When the p-value is less than 0.05, the normality of the distribution is rejected. Thus, normality was rejected for the distribution of the accuracy values of all eight models. However, the accuracy only takes values in steps of 0.01 points, and these ties alone can make the test reject. The last column gives the median p-value over 20,000 repetitions after adding to each run uniform noise of half that step, drawn with seed 0 (other seeds change it by a few thousandths): the rejection then disappears for CNN\_3L, CNN\_4L and CNN\_5L, and remains for the Simple Perceptron, the Hidden Layer Perceptron, DNN\_6L, CNN\_14L and BatchNormMaxoutNetInNet. In all of them the mean and the median nearly coincide, so the departures from normality are small in the center of the distribution and concentrate in the lower tail (Subsection~\ref{subsec:Methodology:data_precheck}). The nine conditions of the ablation, on which the repeated-measures ANOVA is computed, also reject normality, even without the ties, with skewness between $-0.34$ and $-1.43$ and excess kurtosis up to 3.7, both most marked with a batch size of 70.

\begin{table*}[hb]
\centering
\footnotesize
\begin{tabular}{lcccccccc}
\hline
 & \multicolumn{5}{c}{\textbf{Gaussian Features}} & \multicolumn{3}{c}{\textbf{Shapiro--Wilk}} \\
 \textbf{Model} & \textbf{Median (\%)} & \textbf{Mean (\%)} & \makecell{\textbf{Std.\ dev.}\\\textbf{(points)}} & \textbf{Skewness} & \makecell{\textbf{Kurtosis}\\\textbf{(Fisher)}} &   \textbf{W} &   \textbf{\textit{p-value}} & \makecell{\textbf{\textit{p-value}}\\\textbf{without ties}} \\
\hline
\hline
    Simple Perceptron & 92.42 & 92.407 & 0.116 & $-0.368$ & 0.7391 & 0.9886 & 0.0033 & 0.0052 \\
    Hidden Layer Perceptron & 98.10 & 98.096 & 0.122 & $-0.532$ & 1.1538 & 0.9799 & < 0.001 & < 0.001 \\
    CNN\_3L & 99.32 & 99.324 & 0.050 & 0.096 & 0.4590 & 0.9920 & 0.0297 & 0.27 \\
    CNN\_4L & 99.41 & 99.409 & 0.043 & $-0.199$ & 0.1026 & 0.9915 & 0.0220 & 0.38 \\
    CNN\_5L & 99.58 & 99.585 & 0.039 & 0.053 & 0.0533 & 0.9899 & 0.0074 & 0.30 \\
    DNN\_6L & 98.25 & 98.239 & 0.156 & $-0.589$ & 0.8228 & 0.9792 & < 0.001 & < 0.001 \\
    CNN\_14L & 99.49 & 99.477 & 0.076 & $-1.066$ & 1.8599 & 0.9385 & < 0.001 & < 0.001 \\
    BatchNormMaxoutNetInNet & 99.23 & 99.218 & 0.079 & $-0.697$ & 0.6436 & 0.9688 & < 0.001 & < 0.001 \\
 \hline
\end{tabular}
\captionsetup{justification=centering}
\caption{Distribution features and normality test of the accuracy of the MNIST models.}
\label{tab:accuracy_normality_test}
\end{table*}

\begin{figure}
  \centering
    \centering
    \includegraphics[width=0.99\linewidth]{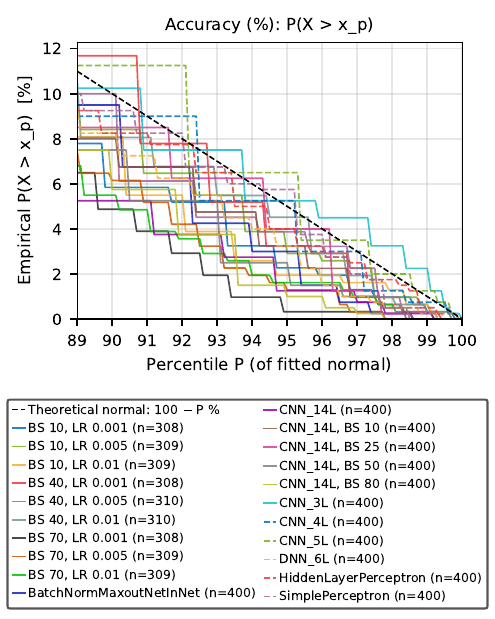}
  \caption{Percentage of runs (y axis) that exceed each percentile of the fitted normal distribution (x axis), for the MNIST configurations (classification use case).}
  \label{fig:strengthening_conclusions:survival_combined}
\end{figure}

\begin{figure*}
  \centering 
  \begin{subfigure}{0.49\linewidth}
    \centering
    \includegraphics[width=\linewidth]{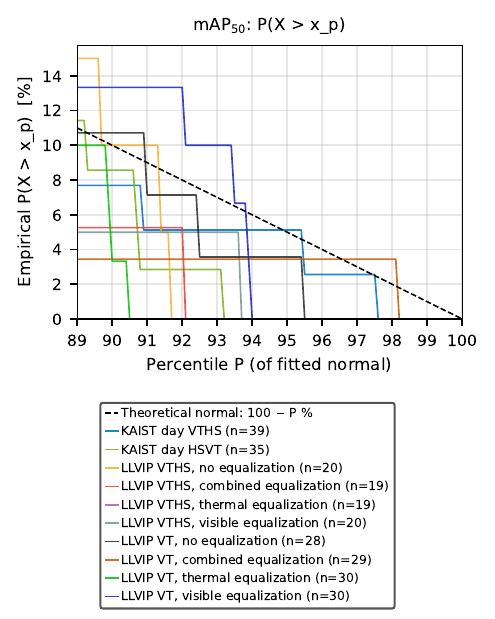}
    \subcaption{}
    \label{fig:strengthening_conclusions:survival_mAP50}
  \end{subfigure}
  \begin{subfigure}{0.49\linewidth}
    \centering
    \includegraphics[width=\linewidth]{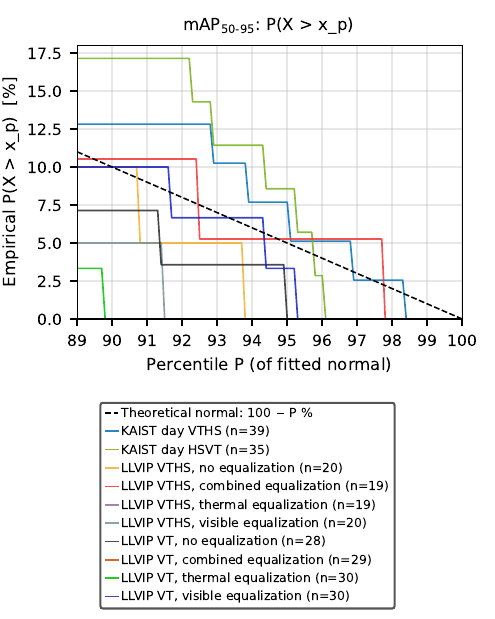}
    \subcaption{}
    \label{fig:strengthening_conclusions:survival_mAP50-95}
  \end{subfigure}
  \caption{Percentage of runs (y axis) that exceed each percentile of the fitted normal distribution (x axis), for the YOLOv8 conditions on the KAIST and LLVIP datasets (detection use case).
    \textbf{(a)} mAP\textsubscript{50} metric;
    \textbf{(b)} mAP\textsubscript{50-95} metric.}
  \label{fig:strengthening_conclusions:survival_mAP}
\end{figure*}

The normal distribution fitted to the runs is also used to obtain the $P_{90}$ (Subsection~\ref{subsec:standardizing_comparisons}). Figure~\ref{fig:strengthening_conclusions:survival_combined} shows how well it follows the upper part of the distribution of the runs: at the $P_{90}$ of the fitted normal distribution, between about 5\% and 12\% of the runs exceed the target in the MNIST configurations, close to the 10\% expected under normality. In the YOLOv8 conditions (Figure~\ref{fig:strengthening_conclusions:survival_mAP}), this fraction varies more from one condition to another, as their samples are smaller.

The sphericity assumption of the repeated-measures ANOVA of the MNIST ablation (defined in Subsection~\ref{subsec:Methodology:data_precheck}) was tested via Mauchly's sphericity test, whose results are shown in Table~\ref{tab:sphericity_tests}. Where the p-value is less than .05, the sphericity assumption is rejected and the degrees of freedom of the corresponding term are corrected. The assumption was rejected for batch size and for the interaction between batch size and learning rate. The Greenhouse--Geisser correction was applied to the three terms of the model. Its estimates of $\varepsilon$ are 0.750 for the batch size, 0.999 for the learning rate and 0.789 for the interaction. With an $\varepsilon$ so close to one, the correction leaves the test of the learning rate practically unchanged. The $p$-values of Table~\ref{tab:ablation_tests:MNIST} include this correction.

\begin{table*}
    \centering
    \begin{tabular}{ccccc}
        \hline        
        & \textbf{Mauchly's W} & \textbf{$\chi^2$} & \textbf{df} & \textbf{\textit{p-value}} \\
		\hline
        \hline
			batch size & $0.6659$ & $121.1855$ & $2$ & $4.8407\times10^{-27}$ \\
			learning rate & $0.9992$ & $0.2494$ & $2$ & $0.882769$ \\
			batch size $\times$ learning rate & $0.5473$ & $179.2559$ & $9$ & $7.2994\times10^{-34}$ \\
        \hline
    \end{tabular}
    \caption{Sphericity test for hyperparameters, as well as their interaction, used for the MNIST dataset.}
    \label{tab:sphericity_tests}
\end{table*}

\subsection{Effect sizes of the ANOVA}
\label{sec:Appendix:effect_sizes}

The classical $\eta^2$ of a term of an ANOVA divides its sum of squares by the total sum of squares of the outcome, $\eta^2 = SS_{\text{effect}}/SS_{\text{total}}$, whereas the $\eta^2_p$ divides it by the sum of its own sum of squares and that of the error, $\eta^2_p = SS_{\text{effect}}/(SS_{\text{effect}} + SS_{\text{error}})$ \citep[p.~918]{pierce2004cautionary}. Both lie between 0 and 1. All the classical $\eta^2$ of a model share the same denominator, while the denominator of each $\eta^2_p$ leaves out the variation explained by the other terms, and so it changes from one term to another. The $\eta^2_p$ of the different terms are therefore not shares of a common total, and their sum can exceed one, whereas that of the classical $\eta^2$ cannot \citep[p.~919]{pierce2004cautionary}.

This is the case of the mAP\textsubscript{50} in the LLVIP ablation (Table~\ref{tab:ablation_tests:LLVIP}): its seven $\eta^2_p$ add up to 1.12, while their classical $\eta^2$ add up to 0.62. For recall, precision and mAP\textsubscript{50-95}, the $\eta^2_p$ add up to 0.89, 0.46 and 0.50, and the classical $\eta^2$ to 0.56, 0.35 and 0.37. Within a metric, all the terms share the same error, so both statistics order them in the same way: with either of them, the thermal equalization has the largest effect on the four metrics.

\subsection{Sensitivity to the epoch selection and the stopping rule}
\label{sec:Appendix:sensitivity}

The result of each run is read at the epoch selected on the test set (Subsections~\ref{classification:MNIST} and~\ref{detection:models}), which can make it optimistic. The stored per-epoch curves give a second readout without retraining (for seven of the main models, only for the 50 runs with the final code): the last epoch of each run. All the runs were stopped by the patience, so their last epoch lies exactly ten epochs after the selected one. This readout does not pick the highest value of the curve, but it can fall below what a selection on independent data would give, as the accuracy may decline after its peak. The value of such a selection is expected to lie between both readouts, and their difference is an upper bound of the optimism rather than its exact value. On CIFAR-10 and ImageNet, the relative order of the published models was almost exactly preserved on new test sets, despite years of use of the original ones~\citep{recht2019imagenet}. Table~\ref{tab:appendix:sensitivity} gives both readouts for each MNIST model and YOLOv8 condition, together with the effect of a shorter patience.

\begin{table*}
\centering
{\footnotesize
\begin{tabular}{lcccccc}
\hline
 & & \multicolumn{2}{c}{\textbf{Mean at the epoch}} & \multicolumn{2}{c}{\textbf{Difference per run}} & \\
\textbf{Model or condition} & \textbf{Runs} & \textbf{Selected} & \textbf{Last} & \textbf{Mean} & \textbf{Median} & \makecell{\textbf{Patience 7}\\\textbf{vs.\ 10}} \\
\hline
\hline
\multicolumn{7}{l}{\textbf{MNIST (accuracy, \%)}} \\
Simple Perceptron & 50 & 92.41 & 92.06 & 0.35 & 0.33 & -0.06 \\
Hidden Layer Perceptron & 50 & 98.10 & 97.81 & 0.29 & 0.23 & -0.09 \\
DNN\_6L & 50 & 98.24 & 97.78 & 0.46 & 0.37 & -0.17 \\
CNN\_3L & 50 & 99.33 & 99.20 & 0.13 & 0.13 & -0.02 \\
CNN\_4L & 50 & 99.41 & 99.28 & 0.13 & 0.12 & -0.02 \\
CNN\_5L & 50 & 99.59 & 99.49 & 0.10 & 0.08 & -0.02 \\
CNN\_14L & 50 & 99.50 & 99.33 & 0.17 & 0.15 & -0.07 \\
BatchNormMaxoutNetInNet & 400 & 99.22 & 99.09 & 0.13 & 0.12 & -0.07 \\
CNN\_14L, batch size 10 & 400 & 99.40 & 97.21 & 2.18 & 0.56 & -0.03 \\
CNN\_14L, batch size 25 & 400 & 99.52 & 99.36 & 0.16 & 0.14 & -0.03 \\
CNN\_14L, batch size 50 & 400 & 99.51 & 99.38 & 0.13 & 0.12 & -0.05 \\
CNN\_14L, batch size 80 & 400 & 99.49 & 99.35 & 0.14 & 0.13 & -0.08 \\
\hline
\multicolumn{7}{l}{\textbf{YOLOv8 (mAP\textsubscript{50}, \%)}} \\
KAIST day, VTHS & 39 & 73.66 & 73.07 & 0.59 & 0.60 & 0.01 \\
KAIST day, HSVT & 35 & 70.71 & 70.41 & 0.30 & 0.41 & 0.01 \\
LLVIP, VT, no equalization & 28 & 96.58 & 96.43 & 0.15 & 0.13 & -0.24 \\
LLVIP, VT, visible equalization & 30 & 97.08 & 97.15 & -0.07 & -0.04 & -0.33 \\
LLVIP, VT, thermal equalization & 30 & 94.68 & 94.36 & 0.32 & 0.30 & -0.71 \\
LLVIP, VT, combined equalization & 29 & 96.12 & 96.02 & 0.09 & 0.13 & -0.47 \\
LLVIP, VTHS, no equalization & 20 & 96.10 & 96.02 & 0.08 & 0.06 & -0.72 \\
LLVIP, VTHS, visible equalization & 20 & 96.61 & 96.67 & -0.06 & -0.04 & -0.25 \\
LLVIP, VTHS, thermal equalization & 19 & 94.82 & 94.59 & 0.23 & 0.11 & -0.58 \\
LLVIP, VTHS, combined equalization & 19 & 95.91 & 95.87 & 0.03 & -0.02 & -0.43 \\
\hline
\end{tabular}
}
\captionsetup{justification=centering}
\caption{Sensitivity to the epoch selection and the patience, from the stored per-epoch curves: mean of the runs at the selected and at the last epoch, mean and median over the runs of the difference between both, and change of the mean at the selected epoch when a patience of seven epochs is emulated instead of ten (all in points). For YOLOv8, the epoch is selected with a weighted combination of mAP\textsubscript{50} and mAP\textsubscript{50-95} (Subsection~\ref{detection:models}), so the mAP\textsubscript{50} can be higher at the last epoch.}
\label{tab:appendix:sensitivity}
\end{table*}

The mean difference ranges from 0.1 to 0.5 accuracy points across the eight models of the main runs, comparable to or larger than the between-run standard deviations of 0.03 to 0.19 points, and it is not the same for all of them, so it can change the gaps between models, not only shift all the values. It reaches 2.2 points for CNN\_14L with batch size 10, although its median is 0.56 points: in 40\% of these runs the accuracy falls by more than one point during the ten epochs after the selected one, and by up to 18 points. These drops mainly reflect instabilities of the training after the selected epoch rather than an optimism of the selection, and they make the last epoch a pessimistic readout for this condition.

Read at the last epoch, some values change and the conclusions hold. DNN\_6L and the Hidden Layer Perceptron, separated by 0.14 points at the best epoch, are only 0.03 points apart at the last one, in the opposite order (97.78 and 97.81), which reinforces the message that a single run does not separate them. In the ablation, the share of the total sum of squares due to the batch size, a different measure from the $\eta^2_G$ of Table~\ref{tab:ablation_tests:MNIST}, falls from 60\% to 29\% and that of the residual rises from 35\% to 68\%. Most of this change comes from the drops after the selected epoch: without the 83 of the 300 repetitions in which some run falls by more than one point, the share of the batch size only falls from 60\% to 50\%. Read at either epoch, the best cell, $(40, 0.001)$, and the near-zero ICC do not change. For YOLOv8 the difference is at most 0.6 mAP\textsubscript{50} points and the direction of the comparisons is kept (difference between the methods at the selected and at the last epoch: VT ahead of VTHS on LLVIP without equalization, 0.49 against 0.41 points; VTHS ahead of HSVT on KAIST, 2.95 against 2.66).

A third readout does not use the test set to choose the epoch. With a patience of 10 epochs, no run can stop before its eleventh epoch, so all of them can be read at that epoch, where neither the selection nor the stopping plays a role. It is the last epoch that the patience guarantees for every run, and it does not depend on the results. Comparing runs after a fixed number of epochs has also been done by \citet{coakley2026measuring}, who disabled early stopping and trained 100 seeds for each of several epoch counts. The networks are less trained at this point and their accuracy is lower, but the problems described in this study remain, and some of them are larger. In the ablation, the best cell is still $(40, 0.001)$, the ICC is near zero ($-0.001$), and single-run sequential decisions miss the best cell in 59\% to 77\% of the simulations, against 33\% to 56\% at the selected epoch. The best cell does depend on how early the runs are read: at the fifth and the seventh epoch it is $(10, 0.001)$, possibly because a smaller batch size gives more weight updates in the same number of epochs. With one run per model, the four CNN models are ranked in a different order from that of their means in 61\% of the Bootstrap simulations, against 28\% for the same runs at the selected epoch. For YOLOv8, VT remains ahead of VTHS on LLVIP without equalization (by 1.20 mAP\textsubscript{50} points) and VTHS ahead of HSVT on KAIST (by 2.26 points). What does change is the order of some models that learn at a different pace: at this epoch, the Hidden Layer Perceptron is ahead of DNN\_6L (97.59\% against 97.24\%), and CNN\_14L falls from the second to the last place of the four CNN models.

The early stopping uses a patience of 10 epochs (Subsection~\ref{subsec:Methodology:implementation}). Emulating a patience of seven epochs on the stored curves lowers the mean accuracy of the selected epoch by 0.02 to 0.17 points in the MNIST conditions and the mean mAP\textsubscript{50} by 0.24 to 0.72 points in the LLVIP conditions, with no change on KAIST (last column of Table~\ref{tab:appendix:sensitivity}). In the MNIST and LLVIP conditions the mean still rises from seven to ten epochs, so a longer patience could raise the results further. Part of that rise may also come from the longer window itself, which offers more epochs to choose from.

\subsection{Reliability analyses}
\label{sec:Appendix:reliability_analyses}

\begin{figure*}
\centering
\begin{subfigure}{0.49\linewidth}
  \centering
  \includegraphics[width=1\linewidth]{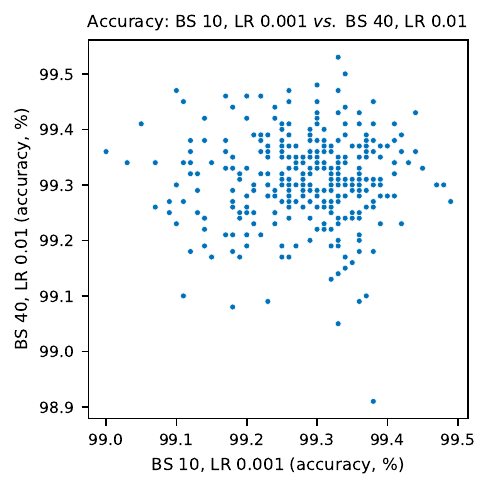}
  \subcaption{}
  \label{fig:ablation_tests:scatterplot_conditions_10_0.001_vs_40_0.01}
\end{subfigure}
\begin{subfigure}{0.49\linewidth}
  \centering
  \includegraphics[width=1\linewidth]{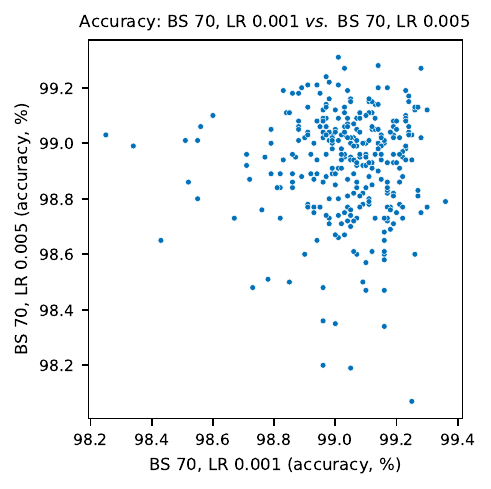}
  \subcaption{}
  \label{fig:ablation_tests:scatterplot_conditions_70_0.001_vs_70_0.005}
\end{subfigure}
\caption{Scatterplot examples of the accuracy obtained with the same seeds under two different conditions.
\textbf{(a)} Batch size 10 and learning rate 0.001 against batch size 40 and learning rate 0.01.
\textbf{(b)} Batch size 70 and learning rate 0.001 against batch size 70 and learning rate 0.005.}
  \label{fig:ablation_tests:scatterplot_conditions}
\end{figure*}

Figure~\ref{fig:ablation_tests:scatterplot_conditions} shows two examples of the accuracy obtained with the same seeds under two different conditions of the ablation: two conditions that differ in both hyperparameters (Figure~\ref{fig:ablation_tests:scatterplot_conditions_10_0.001_vs_40_0.01}) and two conditions that share the batch size (Figure~\ref{fig:ablation_tests:scatterplot_conditions_70_0.001_vs_70_0.005}). In both cases the points show no visible relation between the accuracy of a seed under one condition and under the other, in agreement with the near-zero Spearman correlations of Table~\ref{tab:ablation_tests:percentile_correlation}.

\subsection{LLVIP ablation: sequential decision analysis}
\label{sec:Appendix:llvip_ablation_trees}

\begin{figure*}[htb]
\centering
\begin{subfigure}{0.49\linewidth}
    \centering
    \begin{tikzpicture}[
  treenode/.style={archblock, thin, minimum width=1.5cm, minimum height=0pt, inner sep=1.5pt,
                   fill=white},
  treebest/.style={treenode, thick, fill=gGreen!35},
  treestart/.style={treenode, thick, fill=gYellow!45},
  treeedge/.style={draw=gGrey, line width=0.5pt},
  treebestedge/.style={draw=gDarkGrey, line width=1pt}]
  \node[treestart, anchor=east] (n1) at (0.00,-3.675) {\textbf{Fusion}\\\textbf{VT}};
  \node[treebest, anchor=west] (n2) at (0.34,-1.575) {\textbf{RGB: CLAHE}\\MC=81.8\,\%\\BS=82.1\,\%};
  \draw[treebestedge] (n1.east) -| (0.18,-1.575) -- (n2.west);
  \node[treenode, anchor=west] (n3) at (2.34,-0.525) {\textbf{Th.: CLAHE}\\MC=0.9\,\%\\BS=0.7\,\%};
  \draw[treeedge] (n2.east) -| (2.18,-0.525) -- (n3.west);
  \node[treenode, anchor=west] (n4) at (4.34,0.000) {\textbf{VT}\\MC=0.9\,\%\\BS=0.7\,\%};
  \draw[treeedge] (n3.east) -| (4.18,0.000) -- (n4.west);
  \node[treenode, anchor=west] (n5) at (4.34,-1.050) {\textbf{VTHS}\\MC=$<$0.1\,\%\\BS=$<$0.1\,\%};
  \draw[treeedge] (n3.east) -| (4.18,-1.050) -- (n5.west);
  \node[treebest, anchor=west] (n6) at (2.34,-2.625) {\textbf{Th.: none}\\MC=80.9\,\%\\BS=81.4\,\%};
  \draw[treebestedge] (n2.east) -| (2.18,-2.625) -- (n6.west);
  \node[treebest, anchor=west] (n7) at (4.34,-2.100) {\textbf{VT}\\MC=65.8\,\%\\BS=66.9\,\%};
  \draw[treebestedge] (n6.east) -| (4.18,-2.100) -- (n7.west);
  \node[treenode, anchor=west] (n8) at (4.34,-3.150) {\textbf{VTHS}\\MC=15.0\,\%\\BS=14.6\,\%};
  \draw[treeedge] (n6.east) -| (4.18,-3.150) -- (n8.west);
  \node[treenode, anchor=west] (n9) at (0.34,-5.775) {\textbf{RGB: none}\\MC=18.2\,\%\\BS=17.9\,\%};
  \draw[treeedge] (n1.east) -| (0.18,-5.775) -- (n9.west);
  \node[treenode, anchor=west] (n10) at (2.34,-4.725) {\textbf{Th.: CLAHE}\\MC=$<$0.1\,\%\\BS=0.0\,\%};
  \draw[treeedge] (n9.east) -| (2.18,-4.725) -- (n10.west);
  \node[treenode, anchor=west] (n11) at (4.34,-4.200) {\textbf{VT}\\MC=$<$0.1\,\%\\BS=0.0\,\%};
  \draw[treeedge] (n10.east) -| (4.18,-4.200) -- (n11.west);
  \node[treenode, anchor=west] (n12) at (4.34,-5.250) {\textbf{VTHS}\\MC=0.0\,\%\\BS=0.0\,\%};
  \draw[treeedge] (n10.east) -| (4.18,-5.250) -- (n12.west);
  \node[treenode, anchor=west] (n13) at (2.34,-6.825) {\textbf{Th.: none}\\MC=18.1\,\%\\BS=17.9\,\%};
  \draw[treeedge] (n9.east) -| (2.18,-6.825) -- (n13.west);
  \node[treenode, anchor=west] (n14) at (4.34,-6.300) {\textbf{VT}\\MC=17.1\,\%\\BS=16.7\,\%};
  \draw[treeedge] (n13.east) -| (4.18,-6.300) -- (n14.west);
  \node[treenode, anchor=west] (n15) at (4.34,-7.350) {\textbf{VTHS}\\MC=1.1\,\%\\BS=1.2\,\%};
  \draw[treeedge] (n13.east) -| (4.18,-7.350) -- (n15.west);
\end{tikzpicture}
{}
    \subcaption{}
    \label{fig:appendix:llvip_tree_search:fusion}
\end{subfigure}
\begin{subfigure}{0.49\linewidth}
    \centering
    \begin{tikzpicture}[
  treenode/.style={archblock, thin, minimum width=1.5cm, minimum height=0pt, inner sep=1.5pt,
                   fill=white},
  treebest/.style={treenode, thick, fill=gGreen!35},
  treestart/.style={treenode, thick, fill=gYellow!45},
  treeedge/.style={draw=gGrey, line width=0.5pt},
  treebestedge/.style={draw=gDarkGrey, line width=1pt}]
  \node[treestart, anchor=east] (n1) at (0.00,-3.675) {\textbf{RGB eq.}\\\textbf{CLAHE}};
  \node[treebest, anchor=west] (n2) at (0.34,-1.575) {\textbf{VT}\\MC=77.5\,\%\\BS=78.0\,\%};
  \draw[treebestedge] (n1.east) -| (0.18,-1.575) -- (n2.west);
  \node[treenode, anchor=west] (n3) at (2.34,-0.525) {\textbf{Th.: CLAHE}\\MC=0.9\,\%\\BS=0.6\,\%};
  \draw[treeedge] (n2.east) -| (2.18,-0.525) -- (n3.west);
  \node[treenode, anchor=west] (n4) at (4.34,0.000) {\textbf{RGB: CLAHE}\\MC=0.9\,\%\\BS=0.6\,\%};
  \draw[treeedge] (n3.east) -| (4.18,0.000) -- (n4.west);
  \node[treenode, anchor=west] (n5) at (4.34,-1.050) {\textbf{RGB: none}\\MC=$<$0.1\,\%\\BS=0.0\,\%};
  \draw[treeedge] (n3.east) -| (4.18,-1.050) -- (n5.west);
  \node[treebest, anchor=west] (n6) at (2.34,-2.625) {\textbf{Th.: none}\\MC=76.6\,\%\\BS=77.4\,\%};
  \draw[treebestedge] (n2.east) -| (2.18,-2.625) -- (n6.west);
  \node[treebest, anchor=west] (n7) at (4.34,-2.100) {\textbf{RGB: CLAHE}\\MC=64.9\,\%\\BS=66.8\,\%};
  \draw[treebestedge] (n6.east) -| (4.18,-2.100) -- (n7.west);
  \node[treenode, anchor=west] (n8) at (4.34,-3.150) {\textbf{RGB: none}\\MC=11.7\,\%\\BS=10.6\,\%};
  \draw[treeedge] (n6.east) -| (4.18,-3.150) -- (n8.west);
  \node[treenode, anchor=west] (n9) at (0.34,-5.775) {\textbf{VTHS}\\MC=22.5\,\%\\BS=22.0\,\%};
  \draw[treeedge] (n1.east) -| (0.18,-5.775) -- (n9.west);
  \node[treenode, anchor=west] (n10) at (2.34,-4.725) {\textbf{Th.: CLAHE}\\MC=1.7\,\%\\BS=0.2\,\%};
  \draw[treeedge] (n9.east) -| (2.18,-4.725) -- (n10.west);
  \node[treenode, anchor=west] (n11) at (4.34,-4.200) {\textbf{RGB: CLAHE}\\MC=1.7\,\%\\BS=0.2\,\%};
  \draw[treeedge] (n10.east) -| (4.18,-4.200) -- (n11.west);
  \node[treenode, anchor=west] (n12) at (4.34,-5.250) {\textbf{RGB: none}\\MC=$<$0.1\,\%\\BS=0.0\,\%};
  \draw[treeedge] (n10.east) -| (4.18,-5.250) -- (n12.west);
  \node[treenode, anchor=west] (n13) at (2.34,-6.825) {\textbf{Th.: none}\\MC=20.8\,\%\\BS=21.8\,\%};
  \draw[treeedge] (n9.east) -| (2.18,-6.825) -- (n13.west);
  \node[treenode, anchor=west] (n14) at (4.34,-6.300) {\textbf{RGB: CLAHE}\\MC=19.6\,\%\\BS=21.1\,\%};
  \draw[treeedge] (n13.east) -| (4.18,-6.300) -- (n14.west);
  \node[treenode, anchor=west] (n15) at (4.34,-7.350) {\textbf{RGB: none}\\MC=1.2\,\%\\BS=0.7\,\%};
  \draw[treeedge] (n13.east) -| (4.18,-7.350) -- (n15.west);
\end{tikzpicture}
{}
    \subcaption{}
    \label{fig:appendix:llvip_tree_search:rgb}
\end{subfigure}
\begin{subfigure}{0.49\linewidth}
    \centering
    \begin{tikzpicture}[
  treenode/.style={archblock, thin, minimum width=1.5cm, minimum height=0pt, inner sep=1.5pt,
                   fill=white},
  treebest/.style={treenode, thick, fill=gGreen!35},
  treestart/.style={treenode, thick, fill=gYellow!45},
  treeedge/.style={draw=gGrey, line width=0.5pt},
  treebestedge/.style={draw=gDarkGrey, line width=1pt}]
  \node[treestart, anchor=east] (n1) at (0.00,-3.675) {\textbf{Thermal eq.}\\\textbf{CLAHE}};
  \node[treebest, anchor=west] (n2) at (0.34,-1.575) {\textbf{VT}\\MC=59.7\,\%\\BS=67.4\,\%};
  \draw[treebestedge] (n1.east) -| (0.18,-1.575) -- (n2.west);
  \node[treebest, anchor=west] (n3) at (2.34,-0.525) {\textbf{RGB: CLAHE}\\MC=58.0\,\%\\BS=67.3\,\%};
  \draw[treebestedge] (n2.east) -| (2.18,-0.525) -- (n3.west);
  \node[treenode, anchor=west] (n4) at (4.34,0.000) {\textbf{Th.: CLAHE}\\MC=1.3\,\%\\BS=1.3\,\%};
  \draw[treeedge] (n3.east) -| (4.18,0.000) -- (n4.west);
  \node[treebest, anchor=west] (n5) at (4.34,-1.050) {\textbf{Th.: none}\\MC=56.7\,\%\\BS=66.0\,\%};
  \draw[treebestedge] (n3.east) -| (4.18,-1.050) -- (n5.west);
  \node[treenode, anchor=west] (n6) at (2.34,-2.625) {\textbf{RGB: none}\\MC=1.7\,\%\\BS=0.1\,\%};
  \draw[treeedge] (n2.east) -| (2.18,-2.625) -- (n6.west);
  \node[treenode, anchor=west] (n7) at (4.34,-2.100) {\textbf{Th.: CLAHE}\\MC=0.5\,\%\\BS=$<$0.1\,\%};
  \draw[treeedge] (n6.east) -| (4.18,-2.100) -- (n7.west);
  \node[treenode, anchor=west] (n8) at (4.34,-3.150) {\textbf{Th.: none}\\MC=1.3\,\%\\BS=0.1\,\%};
  \draw[treeedge] (n6.east) -| (4.18,-3.150) -- (n8.west);
  \node[treenode, anchor=west] (n9) at (0.34,-5.775) {\textbf{VTHS}\\MC=40.3\,\%\\BS=32.6\,\%};
  \draw[treeedge] (n1.east) -| (0.18,-5.775) -- (n9.west);
  \node[treenode, anchor=west] (n10) at (2.34,-4.725) {\textbf{RGB: CLAHE}\\MC=34.8\,\%\\BS=32.4\,\%};
  \draw[treeedge] (n9.east) -| (2.18,-4.725) -- (n10.west);
  \node[treenode, anchor=west] (n11) at (4.34,-4.200) {\textbf{Th.: CLAHE}\\MC=12.4\,\%\\BS=8.8\,\%};
  \draw[treeedge] (n10.east) -| (4.18,-4.200) -- (n11.west);
  \node[treenode, anchor=west] (n12) at (4.34,-5.250) {\textbf{Th.: none}\\MC=22.5\,\%\\BS=23.6\,\%};
  \draw[treeedge] (n10.east) -| (4.18,-5.250) -- (n12.west);
  \node[treenode, anchor=west] (n13) at (2.34,-6.825) {\textbf{RGB: none}\\MC=5.5\,\%\\BS=0.2\,\%};
  \draw[treeedge] (n9.east) -| (2.18,-6.825) -- (n13.west);
  \node[treenode, anchor=west] (n14) at (4.34,-6.300) {\textbf{Th.: CLAHE}\\MC=3.7\,\%\\BS=$<$0.1\,\%};
  \draw[treeedge] (n13.east) -| (4.18,-6.300) -- (n14.west);
  \node[treenode, anchor=west] (n15) at (4.34,-7.350) {\textbf{Th.: none}\\MC=1.8\,\%\\BS=0.2\,\%};
  \draw[treeedge] (n13.east) -| (4.18,-7.350) -- (n15.west);
\end{tikzpicture}
{}
    \subcaption{}
    \label{fig:appendix:llvip_tree_search:th}
\end{subfigure}
\caption{Sequential decision trees for the LLVIP ablation study (mAP\textsubscript{50}). Each tree starts from a fixed value of one parameter (yellow) and shows the percentage of simulated ablation paths that pass through each node, estimated by Monte Carlo (MC) and Bootstrap (BS) resampling ($4\times10^{4}$ paths each, with the simulation of the viewer in \citep{heredia2026mlv_tools}). The green route leads to the global optimum (VT fusion, CLAHE visible equalization, no thermal equalization). RGB and Th.\ stand for the equalization of the visible and thermal images. \textbf{(a)} Starting from VT fusion. \textbf{(b)} Starting from CLAHE visible equalization. \textbf{(c)} Starting from CLAHE thermal equalization.}
\label{fig:appendix:llvip_tree_search}
\end{figure*}
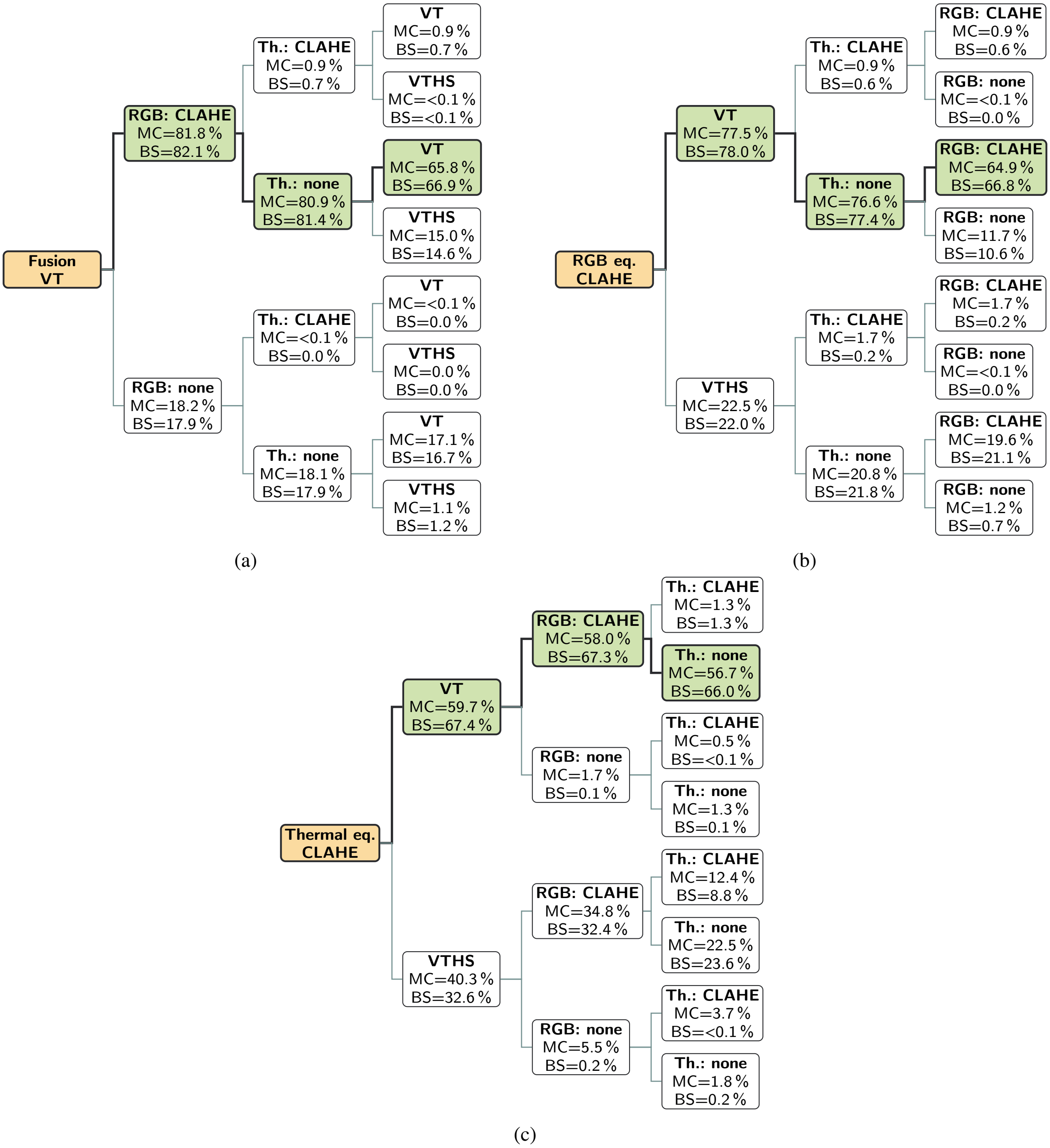

Following the same methodology described in Subsection~\ref{subsec:ablation_tests}, Figures~\ref{fig:appendix:llvip_tree_search:fusion}--\ref{fig:appendix:llvip_tree_search:th} show the sequential decision trees for the LLVIP ablation study. The optimal configuration is VT fusion, CLAHE visible equalization, and no thermal equalization. Table~\ref{tab:appendix:llvip_ablation_decision_error_probability} summarizes the probabilities of reaching this optimum when starting from each parameter value, which range from 44.2\% to 66.9\% depending on the starting point, consistent with the considerable error risk observed in the MNIST case.

\begin{table}[htb]
\centering
{\footnotesize
\setlength{\tabcolsep}{4pt}
\begin{tabular}{lccc}
\hline
 \textbf{Fixed Param}   &   \textbf{Start Value} &   \makecell{\textbf{Monte Carlo}\\\textbf{(\%)}} &   \makecell{\textbf{Bootstrap}\\\textbf{(\%)}} \\
\hline
\hline
 Fusion method & VT & \textbf{65.8} & \textbf{66.9} \\
 Fusion method & VTHS & 44.2 & 46.7 \\
\hline
 Visible equalization & CLAHE & \textbf{64.9} & \textbf{66.8} \\
 Visible equalization & none & 53.8 & 53.5 \\
\hline
 Thermal equalization & CLAHE & 56.7 & \textbf{66.0} \\
 Thermal equalization & none & \textbf{61.9} & 64.7 \\
\hline
\end{tabular}
}
\caption{Probability of reaching the optimal hyperparameter configuration for the LLVIP ablation study when following a sequential strategy starting with a fixed value ($4\times10^{4}$ simulated paths for each method; the highest value of each column and parameter in bold).}
\label{tab:appendix:llvip_ablation_decision_error_probability}
\end{table}

\subsection{Standardizing comparisons and strengthening the conclusions}
\label{sec:Appendix:standardizing_comparisons}

\begin{figure}
\centering
\includegraphics[width=\linewidth]{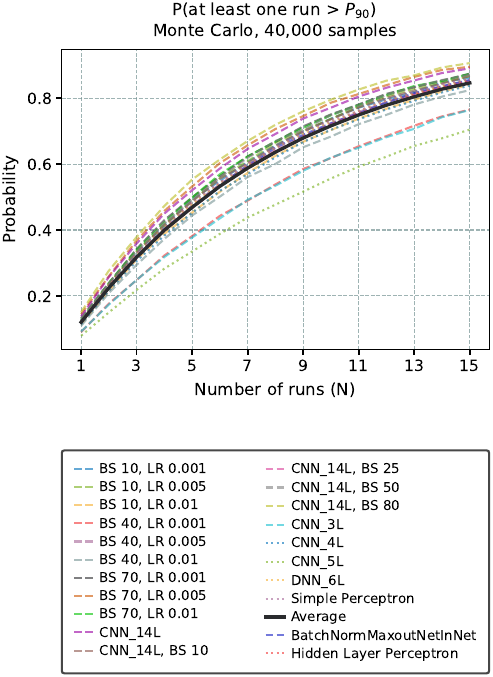}
\caption{Probability of reaching the \( P_{90} \) performance threshold by at least one of the training runs for the MNIST
configurations evaluated on accuracy, with the empirical $P_{90}$ of the runs, estimated via Monte Carlo simulation ($4\times10^{4}$ samples).}
\label{fig:standarizing_comparisons:sampling_probability_accuracy}
\end{figure}

\begin{figure*}
\centering
\begin{subfigure}{0.49\linewidth}
  \centering
  \includegraphics[width=\linewidth]{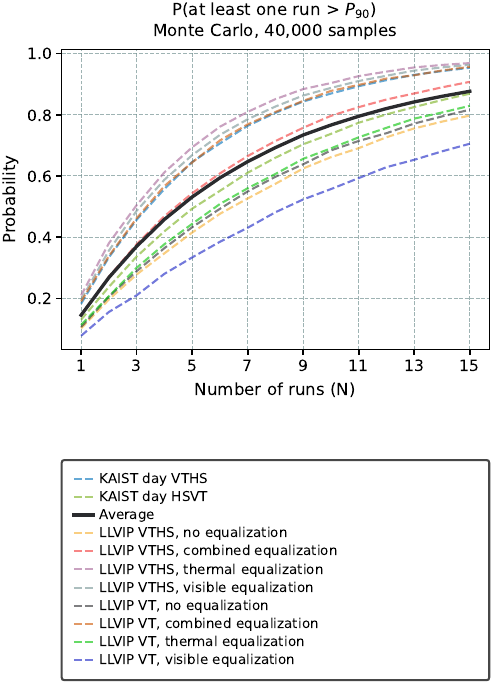}
  \subcaption{}
\label{fig:standarizing_comparisons:sampling_probability_yolo_mAP50:montecarlo}
\end{subfigure}
\hfill
\begin{subfigure}{0.49\linewidth}
  \centering
  \includegraphics[width=\linewidth]{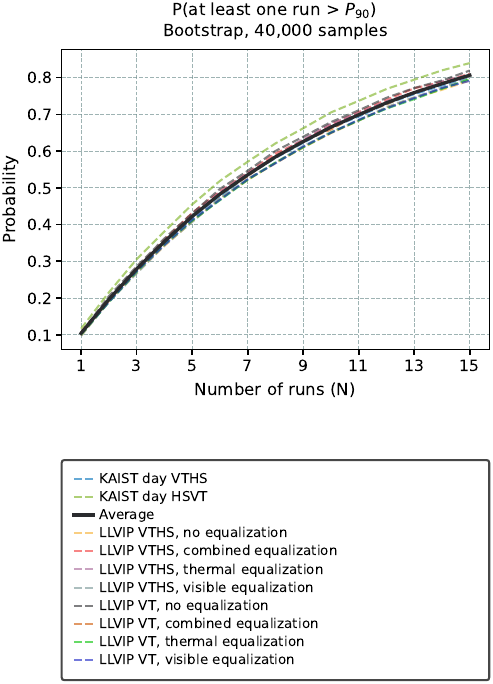}
  \subcaption{}
\label{fig:standarizing_comparisons:sampling_probability_yolo_mAP50:bootstrap}
\end{subfigure}
\caption{Probability of reaching the \( P_{90} \) performance threshold by at least one of the training runs for the YOLOv8
conditions evaluated on mAP\textsubscript{50}, estimated via \textbf{(a)} Monte Carlo simulation and
\textbf{(b)} Bootstrap resampling.}
\label{fig:standarizing_comparisons:sampling_probability_yolo_mAP50}
\end{figure*}

\begin{figure*}
\centering
\begin{subfigure}{0.49\linewidth}
  \centering
  \includegraphics[width=\linewidth]{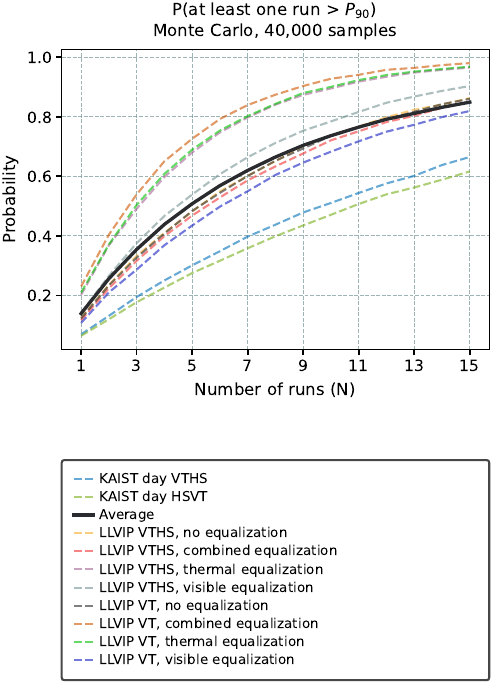}
  \subcaption{}
\label{fig:standarizing_comparisons:sampling_probability_yolo_mAP50-95_p90:montecarlo}
\end{subfigure}
\hfill
\begin{subfigure}{0.49\linewidth}
  \centering
  \includegraphics[width=\linewidth]{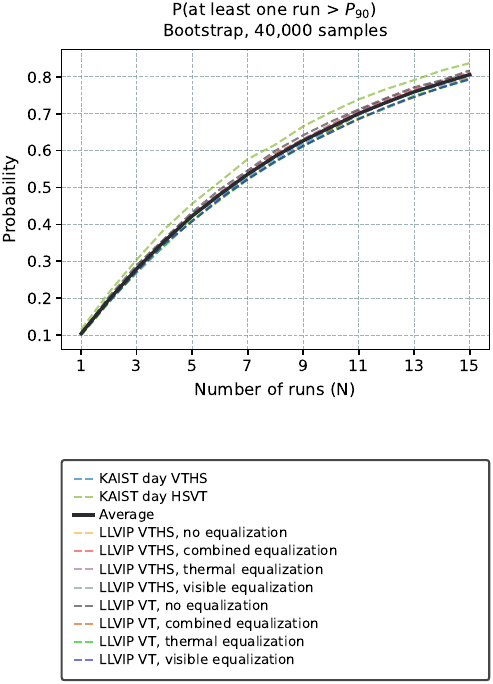}
  \subcaption{}
\label{fig:standarizing_comparisons:sampling_probability_yolo_mAP50-95_p90:bootstrap}
\end{subfigure}
\caption{Probability of reaching the \( P_{90} \) performance threshold by at least one of the training runs for the YOLOv8
conditions evaluated on mAP\textsubscript{50-95}, estimated via \textbf{(a)} Monte Carlo simulation and
\textbf{(b)} Bootstrap resampling.}
\label{fig:standarizing_comparisons:sampling_probability_yolo_mAP50-95_p90}
\end{figure*}

\begin{figure*}
\centering
\begin{subfigure}{0.49\linewidth}
  \centering
  \includegraphics[width=\linewidth]{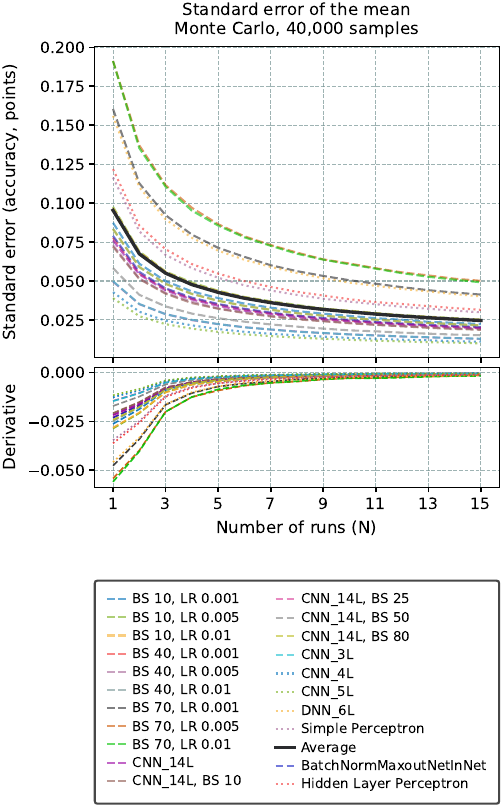}
  \subcaption{}
  \label{fig:supplementary:strengthen_conclusions:sampling_error_mean:accuracy:montecarlo}
\end{subfigure}
\begin{subfigure}{0.49\linewidth}
  \centering
  \includegraphics[width=\linewidth]{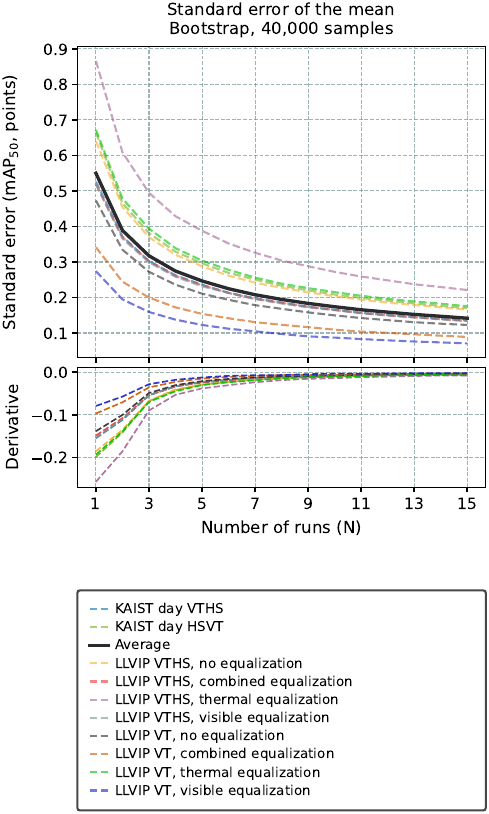}
  \subcaption{}
  \label{fig:supplementary:strengthening_conclusions:sampling_error_mean:map50:bootstrap}
\end{subfigure}
\caption{Standard error of the mean vs.\ sample size with the estimation method not shown in Figure~\ref{fig:strengthening_conclusions:sampling_error_mean}:
  \textbf{(a)} Monte Carlo estimate for the accuracy of the MNIST configurations;
  \textbf{(b)} Bootstrap estimate for the mAP\textsubscript{50} of the YOLOv8 conditions.}
\label{fig:supplementary:strengthening_conclusions:sampling_error_mean:other}
\end{figure*}

Figure~\ref{fig:standarizing_comparisons:sampling_probability_accuracy} depicts the probability that at least one training run reaches the $P_{90}$ performance threshold in the MNIST configurations, estimated via Monte Carlo simulations (the Bootstrap estimate is in Figure~\ref{fig:standarizing_comparisons:sampling_probability_p90:bootstrap}). Figures~\ref{fig:standarizing_comparisons:sampling_probability_yolo_mAP50} and~\ref{fig:standarizing_comparisons:sampling_probability_yolo_mAP50-95_p90} show the same probability for the YOLOv8 conditions. Figures~\ref{fig:supplementary:standarizing_comparisons:sampling_probability_p[80, 100]}--\ref{fig:supplementary:standarizing_comparisons:sampling_probability_yolo_mAP50-95_p[80, 100]} give the mean probability over the configurations for the percentiles from 80 to 100 with the methods not shown in Figures~\ref{fig:standarizing_comparisons:sampling_probability_p[80, 100]_bootstrap} and~\ref{fig:standarizing_comparisons:sampling_probability_yolo_p[80, 100]:montecarlo}: the analytical formula for an exact percentile (Equation~\ref{eq:standardizing:percentile_probability}), and, respectively, Monte Carlo simulation and Bootstrap resampling. Figure~\ref{fig:supplementary:strengthening_conclusions:sampling_error_mean:other} completes Figure~\ref{fig:strengthening_conclusions:sampling_error_mean} with the other estimation method where it is available.

For MNIST, the Monte Carlo curves are close to the Bootstrap ones, slightly higher, as the fitted distribution has no ties. For YOLOv8, whose metrics have no ties, the Bootstrap curves follow the formula of an exact percentile, whereas the Monte Carlo ones spread around it, as the normal distribution fitted to the smaller samples can place more or less than 10\% of its probability above the empirical percentile. For the range of percentiles, the estimated curves follow the analytical ones, which depend only on the percentile and on the number of runs.

\begin{figure*}
\centering
\begin{subfigure}{0.49\linewidth}
  \centering
  \includegraphics[width=\linewidth]{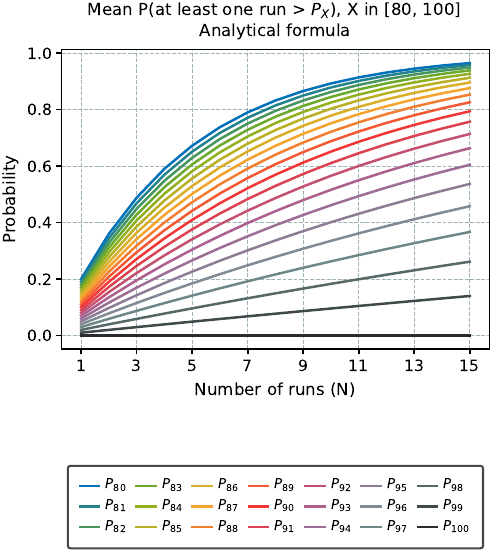}
  \subcaption{}
  \label{fig:supplementary:standarizing_comparisons:sampling_probability_p[80, 100]:analytical}
\end{subfigure}
\hfill
\begin{subfigure}{0.49\linewidth}
  \centering
  \includegraphics[width=\linewidth]{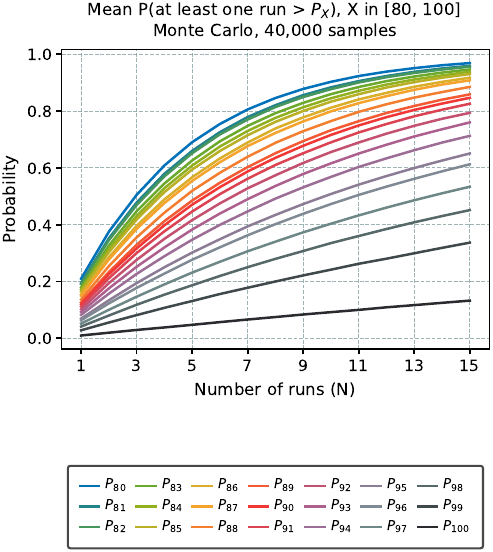}
  \subcaption{}
  \label{fig:supplementary:standarizing_comparisons:sampling_probability_p[80, 100]:montecarlo}
\end{subfigure}
\caption{Mean probability of reaching the \( P_{X} \) performance threshold by at least one of the training runs for the MNIST configurations evaluated on accuracy: \textbf{(a)} analytical formula; \textbf{(b)} Monte Carlo simulation.}
\label{fig:supplementary:standarizing_comparisons:sampling_probability_p[80, 100]}
\end{figure*}

\begin{figure*}
\centering
\begin{subfigure}{0.49\linewidth}
  \centering
  \includegraphics[width=\linewidth]{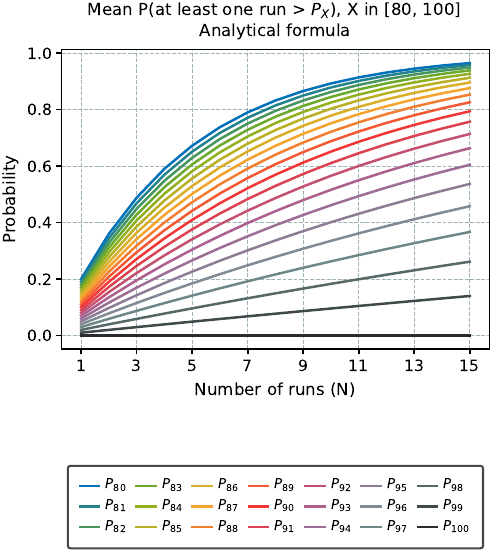}
  \subcaption{}
  \label{fig:supplementary:standarizing_comparisons:sampling_probability_yolo_mAP50_p[80, 100]:analytical}
\end{subfigure}
\hfill
\begin{subfigure}{0.49\linewidth}
  \centering
  \includegraphics[width=\linewidth]{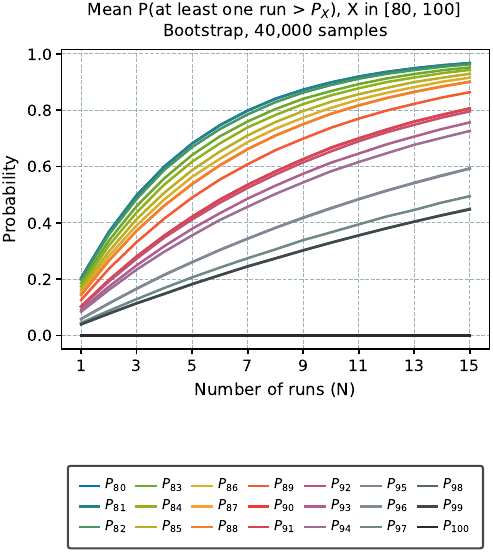}
  \subcaption{}
  \label{fig:supplementary:standarizing_comparisons:sampling_probability_yolo_mAP50_p[80, 100]:bootstrap}
\end{subfigure}
\caption{Mean probability of reaching the \( P_{X} \) performance threshold by at least one of the training runs for the YOLOv8 conditions evaluated on mAP\textsubscript{50}: \textbf{(a)} analytical formula; \textbf{(b)} Bootstrap simulation.}
\label{fig:supplementary:standarizing_comparisons:sampling_probability_yolo_mAP50_p[80, 100]}
\end{figure*}

\begin{figure*}
\centering
\begin{subfigure}{0.49\linewidth}
  \centering
  \includegraphics[width=\linewidth]{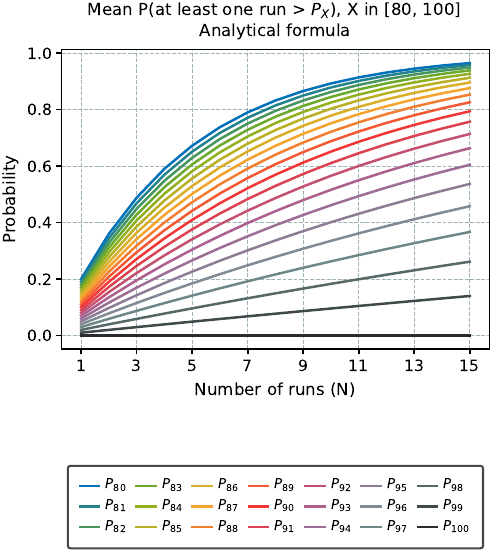}
  \subcaption{}
  \label{fig:supplementary:standarizing_comparisons:sampling_probability_yolo_mAP50-95_p[80, 100]:analytical}
\end{subfigure}
\hfill
\begin{subfigure}{0.49\linewidth}
  \centering
  \includegraphics[width=\linewidth]{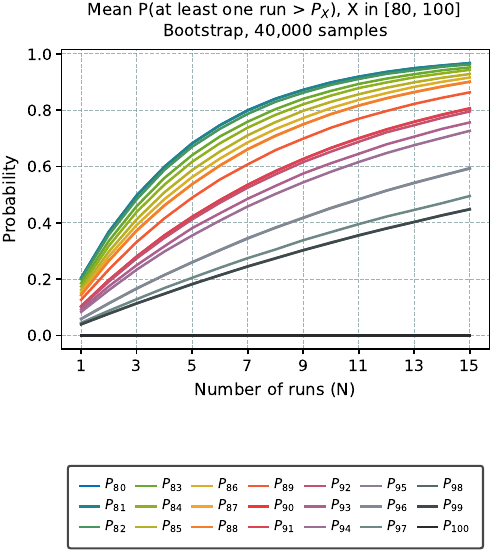}
  \subcaption{}
  \label{fig:supplementary:standarizing_comparisons:sampling_probability_yolo_mAP50-95_p[80, 100]:bootstrap}
\end{subfigure}
\caption{Mean probability of reaching the \( P_{X} \) performance threshold by at least one of the training runs for the YOLOv8 conditions evaluated on mAP\textsubscript{50-95}: \textbf{(a)} analytical formula; \textbf{(b)} Bootstrap simulation.}
\label{fig:supplementary:standarizing_comparisons:sampling_probability_yolo_mAP50-95_p[80, 100]}
\end{figure*}

\subsection{Replication across machines}
\label{sec:Appendix:cross_machine}

The study of Subsection~\ref{subsec:cross_machine} re-trains six MNIST conditions with the same pool of seeds, generated from a fixed master seed, on the seven cells of Table~\ref{tab:appendix:cross_machine:cells}. A cell is a GPU architecture with a software stack. The cells cover four NVIDIA generations, two versions of \texttt{torch} and three combinations of CUDA libraries. The comparison between architectures (cells C01 to C03, with the same stack) and the comparison between stacks on the same architecture (C01 and C04, C02 and C07, C03 and C05) can thus be read separately. The training settings are those of the main runs (Adam, learning rate of 0.001, patience of 10 epochs, at most 500 epochs and the batch size of each model).

\begin{table*}
\centering
{\footnotesize
\begin{tabular}{cllclc}
\hline
\textbf{Cell} & \textbf{GPU} & \textbf{Architecture} & \textbf{SMs} & \textbf{Stack} & \textbf{Runs} \\
\hline
\hline
C01 & RTX 4090 & Ada (sm\_89) & 128 & torch 2.9.1, CUDA 12.8 & 750 \\
C02 & RTX 5080 & Blackwell (sm\_120) & 84 & torch 2.9.1, CUDA 12.8 & 750 \\
C03 & Tesla T4 & Turing (sm\_75) & 40 & torch 2.9.1, CUDA 12.8 & 750 \\
C04 & RTX 4090 & Ada (sm\_89) & 128 & torch 2.7.1, CUDA 11.8 & 700 \\
C05 & Tesla T4 & Turing (sm\_75) & 40 & torch 2.7.1, CUDA 11.8 & 700 \\
C06 & Tesla P100 & Pascal (sm\_60) & 56 & torch 2.7.1, CUDA 11.8 & 700 \\
C07 & RTX 5080 & Blackwell (sm\_120) & 84 & torch 2.7.1, CUDA 12.8 & 700 \\
\hline
\end{tabular}
}
\captionsetup{justification=centering}
\caption{Cells of the replication across machines. CNN\_14L with a batch size of 10 is trained only in C01 to C03.}
\label{tab:appendix:cross_machine:cells}
\end{table*}

Three controls make the cells comparable. First, the weights are initialized on the CPU and then moved to the GPU. This is needed because, when the weights are initialized on the GPU, the same seed gives different initial weights on GPUs with a different number of streaming multiprocessors. With this control, the initial weights of each seed are identical in all the cells. Second, training uses deterministic algorithms, with TF32 disabled and cuDNN benchmarking off. Repeating a seed on the same machine (two repetitions of three epochs) gave bit-identical weights and accuracy for five of the models, on the workstation of the main runs (both with the software stack of the main runs and with that of this study) and on two other machines. Third, a cell can be trained on more than one machine or session of the same GPU model. Within a cell, the records of the same run found in more than one output (1740 repeated copies) have the same final weights and accuracy, and each run is kept once.

For each model and statistic, the range observed between cells is compared with the range that seed sampling alone produces. Each cell is resampled from the pooled runs of that model ($4\times10^{4}$ Bootstrap replicates), and the transfer probability is the fraction of replicates whose range is at least the observed one. A high value means that the difference between cells cannot be told apart from seed sampling. Table~\ref{tab:appendix:cross_machine:transfer} gives these probabilities. The mean, the median and the $P_{90}$ give high values for all models except the $P_{90}$ of the Hidden Layer Perceptron (transfer probability of 0.004), whose range of 0.07 points is the largest of Table~\ref{tab:cross_machine:summary}. The $P_{90}$ of the fitted normal distribution, the one used in the reporting tables of Subsection~\ref{subsec:reporting_checklist}, moves even less between cells (at most 0.04 points). The upper statistics give lower values, and the best run is the statistic with the lowest median probability.

\begin{table*}
\centering
{\footnotesize
\begin{tabular}{lcccccc}
\hline
\textbf{Model} & \textbf{Mean} & \textbf{Median} & \textbf{$P_{90}$} & \textbf{$P_{95}$} & \textbf{$P_{99}$} & \textbf{Best} \\
\hline
\hline
Simple Perceptron & 1.00 & 1.00 & 1.00 & 1.00 & 1.00 & 1.00 \\
Hidden Layer Perceptron & 0.60 & 0.92 & 0.004 & 0.39 & 0.66 & 0.09 \\
CNN\_3L & 0.71 & 0.74 & 0.67 & 0.33 & 0.20 & 0.28 \\
DNN\_6L & 0.21 & 0.83 & 0.71 & 0.93 & 0.50 & 0.61 \\
CNN\_14L & 0.77 & 0.61 & 0.81 & 0.08 & 0.07 & 0.06 \\
CNN\_14L (batch size 10) & 0.78 & 0.59 & 0.73 & 0.91 & 0.73 & 0.54 \\
\hline
Median & 0.74 & 0.78 & 0.72 & 0.65 & 0.58 & 0.41 \\
\hline
\end{tabular}
}
\captionsetup{justification=centering}
\caption{Transfer probability of each statistic of the test accuracy across the cells: probability that seed sampling alone produces a range between cells at least as large as the observed one.}
\label{tab:appendix:cross_machine:transfer}
\end{table*}

Most of the variance of a single run comes from the interaction between the seed and the machine. For the models other than the Simple Perceptron, the interaction between seed and cell accounts for 75\% to 83\% of the variance of the accuracy of a run, the seed main effect for the rest, and the cell effect for at most 1.1\%. The machine does not move the distribution; it reorders which seed falls where in it. At the bit level, the final weights of a seed differ between any two cells, except between C03 and C05, where the three fully connected models are identical and the convolutional ones are not. On the other two architectures, the same change of stack alters the final weights of all models, even in the case of the RTX 5080, where the change is the smallest (the CUDA version stays at 12.8).

The attribution of the differences to the architecture is observational: the architecture cannot be changed while keeping everything else fixed, and in the comparison between architectures the GPU driver also changes. The comparison between stacks on the same GPU is the controlled part of the design, and it shows the same effects. The study covers one dataset and one family of models, trained with the deterministic configuration described above, and the bound of 0.07 points should not be extrapolated to tasks with much wider or heavier-tailed distributions of results.

\subsection{Training times}
\label{sec:Appendix:training_times}

Table~\ref{tab:appendix:training_times} gives the wall-clock training time of a run for each MNIST model and each YOLOv8 condition, from the data deposit. The MNIST runs were executed with three to five processes in parallel on the same GPU, so their times depend on the load of the machine and their sum is not the GPU time of the experiments. The YOLOv8 runs used the whole GPU, one at a time.

\begin{table*}
\centering
{\footnotesize
\begin{tabular}{lccc}
\hline
\textbf{Model or condition} & \textbf{Runs} & \textbf{Median} & \textbf{Interquartile range} \\
\hline
\hline
\multicolumn{4}{l}{\textbf{MNIST (seconds per run)}} \\
Simple Perceptron & 400 & 226 & 181--297 \\
Hidden Layer Perceptron & 400 & 284 & 229--357 \\
DNN\_6L & 400 & 372 & 298--471 \\
CNN\_3L & 400 & 251 & 201--316 \\
CNN\_4L & 400 & 254 & 208--319 \\
CNN\_5L & 400 & 256 & 204--327 \\
CNN\_14L & 400 & 472 & 363--572 \\
BatchNormMaxoutNetInNet & 400 & 574 & 475--700 \\
CNN\_14L, other batch sizes & 1600 & 662 & 477--1015 \\
CNN\_14L, ablation & 2780 & 611 & 428--1080 \\
\hline
\multicolumn{4}{l}{\textbf{YOLOv8 (minutes per run)}} \\
KAIST day, VTHS & 39 & 240 & 156--331 \\
KAIST day, HSVT & 35 & 153 & 130--218 \\
LLVIP, VT, no equalization & 28 & 85 & 64--103 \\
LLVIP, VT, visible equalization & 30 & 102 & 89--115 \\
LLVIP, VT, thermal equalization & 30 & 120 & 101--129 \\
LLVIP, VT, combined equalization & 29 & 114 & 104--121 \\
LLVIP, VTHS, no equalization & 20 & 116 & 90--128 \\
LLVIP, VTHS, visible equalization & 20 & 93 & 78--113 \\
LLVIP, VTHS, thermal equalization & 19 & 122 & 98--138 \\
LLVIP, VTHS, combined equalization & 19 & 117 & 93--135 \\
\hline
\end{tabular}
}
\captionsetup{justification=centering}
\caption{Training time per run. The 269 YOLOv8 runs took 620~h of GPU time in total.}
\label{tab:appendix:training_times}
\end{table*}

\end{document}